%% file: main.tex
\documentclass{article}
\usepackage{goodfire/goodfire}
\input{goodfire/code_style}

\usepackage[cmmath]{macros}
\usepackage{xspace}
\usepackage{longtable}
\newcommand{\floatconts}[3]{\centering #3 #2 \label{#1}}

\newcommand{\suppfig}[1]{Supplementary Fig.~\ref{#1}}
\newcommand{\supptab}[1]{Supplementary Table~\ref{#1}}
\newcommand{\suppsec}[1]{Supplementary Section~\ref{#1}}

\input{authors}
\author{\paperauthors}

\title{Controlling Feature Reliance in Radiology Foundation Models through Representation Shaping}

\begin{document}

\maketitle

\vspace{1mm}
\begin{abstract}
\input{sections/00_abstract}
\end{abstract}

\vspace{1mm}

\input{sections/01_introduction}
\input{sections/02_results}
\input{sections/03_discussion}
\input{sections/04_methods}

\clearpage
\begin{ack}
We thank Microsoft Health Futures (the RAD-DINO and MAIRA-2 teams) and the CheXOne authors for making pretrained model weights publicly available, as well as PhysioNet~\citep{goldberger2000physionet}, the MIT Laboratory for Computational Physiology and Beth Israel Deaconess Medical Center teams (MIMIC-CXR and Chest ImaGenome), the Stanford AIMI Center (CheXpert Plus), the ReXGradient-160K Data Repository (Harvard Medical School) and Gradient Health as the source of the ReXGradient-160K data, and the NIH Clinical Center (NIH ChestX-ray14, \citealt{wang2017chestxray8}; used solely for public-domain attribution visualizations) for maintaining accessible clinical imaging resources.
\end{ack}

\section*{Ethics statement}
This study analyzed only retrospective, de-identified chest radiographs and clinical reports from publicly accessible repositories (MIMIC-CXR, Chest ImaGenome, CheXpert Plus, ReXGradient-160K, and public-domain NIH ChestX-ray14 for figure visualizations) under their respective data-use agreements, with no new patient recruitment or direct patient interaction. Because only pre-existing, publicly available, de-identified datasets were analyzed, institutional review board approval and informed consent were not required.

\section*{Data availability}
MIMIC-CXR and Chest ImaGenome are available through PhysioNet~\citep{goldberger2000physionet} (\url{https://physionet.org/}) under credentialed access; CheXpert Plus is available for non-commercial research through the Stanford AIMI Center (\url{https://stanfordaimi.azurewebsites.net/}; \url{https://doi.org/10.71718/6nvz-pm34}); ReXGradient-160K is available for non-commercial research via the ReXGradient-160K Data Repository on Hugging Face (\url{https://huggingface.co/datasets/rajpurkarlab/ReXGradient-160K}, provided to Harvard Medical School by Gradient Health); and NIH ChestX-ray14~\citep{wang2017chestxray8} (used solely for zero-shot public-domain attribution figures) is publicly available under CC0 from the NIH Clinical Center (\url{https://nihcc.app.box.com/v/ChestXray-NIHCC}). Per-pair summary metrics and patient budgets are provided in Supplementary Information and the study repository (\texttt{experiments/rad\_dino/pairs.csv}).

\section*{Code availability}
Analysis and training code will be made publicly available via GitHub (\url{https://github.com/goodfire-ai/cift-radiology}).

\section*{Funding}
Goodfire and Mayo Clinic provided institutional resources for this work. The study received no external funding.

\section*{Competing interests}
T.G., C.F., M.K., J.N., F.D., N.K., S.G., R.Y., M.F., C.E., A.L., T.F., T.M., O.L., A.J., and N.K.W. are employees of Goodfire. The remaining authors declare no competing interests.

\newpage
\bibliographystyle{goodfire/bibliostyle}
\bibliography{refs}

\clearpage
\appendix
\setcounter{section}{0}\setcounter{figure}{0}\setcounter{table}{0}
\renewcommand{\thesection}{S\arabic{section}}
\renewcommand{\thefigure}{S\arabic{figure}}
\renewcommand{\thetable}{S\arabic{table}}
\renewcommand{\theHsection}{S\arabic{section}}
\renewcommand{\theHfigure}{S\arabic{figure}}
\renewcommand{\theHtable}{S\arabic{table}}
\begin{center}{\Large\bfseries Supplementary Information}\end{center}
\input{sections/supplement}

\end{document}

%% file: goodfire/code_style.tex
\usepackage{listings}
\tcbuselibrary{listings,skins}

\definecolor{atomBackground}{RGB}{250, 250, 250}
\definecolor{atomForeground}{RGB}{40, 40, 40}
\definecolor{atomKeyword}{RGB}{209, 72, 65}
\definecolor{atomComment}{RGB}{117, 117, 117}
\definecolor{atomString}{RGB}{42, 130, 218}
\definecolor{atomFunction}{RGB}{88, 110, 117}
\definecolor{atomType}{RGB}{72, 118, 255}
\colorlet{lightindigo}{black!3!white} % same gray as gfbox

\lstdefinestyle{atomLight}{
    backgroundcolor=\color{lightindigo},
    basicstyle=\fontsize{9}{10}\selectfont\ttfamily\color{ink},
    keywordstyle=\color{burgundy}\bfseries,
    morekeywords={True, False, None, self, cls, with},
    commentstyle=\color{slate!80},
    stringstyle=\color{antique},
    identifierstyle=\color{ink},
    emph={[1]torch, autograd, grad, func, jvp, backward, mean, sum, expand_as},
    emphstyle={[1]\color{antique}\bfseries},
    emph={[2]encoder, readout, task_loss},
    emphstyle={[2]\color{burgundy}\bfseries},
    emph={[3]phi, lam},
    emphstyle={[3]\color{burgundy}},
    numbers=none,
    breaklines=true,
    breakatwhitespace=true,
    frame=none,
    tabsize=1,
    showspaces=false,
    showstringspaces=false,
    showtabs=false,
    language=Python,
    columns=fullflexible,
    mathescape
}
\newtcblisting{RoundedListing}[1][]{
  listing engine=listings,
  listing only,
  enhanced,
  arc=5pt,
  boxrule=1pt,
  colframe=atomBackground,
  colback=lightindigo,
  top=3pt, bottom=3pt, left=3pt, right=3pt,
  listing options={style=atomLight,#1}
}

%% file: authors.tex
\renewcommand{\authorsep}{\hspace{0.75em}}
\newcommand{\paperauthors}{%
\authorentry{Tristan~Gallent}{1,\costar} \authorsep
\authorentry{Ching~Fang}{1,\costar} \authorsep
\authorentry{Vera~Sorin}{2} \authorsep
\authorentry{Maxwell~Reynolds}{2} \authorsep
\authorentry{Jack~Wessell}{2}
\\
\authorentry{Gian~Marco~Conte}{2} \authorsep
\authorentry{Matthew~Kowal}{1} \authorsep
\authorentry{Jatin~Nainani}{1} \authorsep
\authorentry{Fatih~Dinc}{1} \authorsep
\authorentry{Neehar~Kondapaneni}{1}
\\
\authorentry{Satchel~Grant}{1} \authorsep
\authorentry{Ryo~Yamamoto}{1} \authorsep
\authorentry{Matt~Feiszli}{1} \authorsep
\authorentry{Chris~Earls}{1} \authorsep
\authorentry{Andrew~Lee}{1}
\\
\authorentry{Thomas~Fel}{1} \authorsep
\authorentry{Thomas~McGrath}{1} \authorsep
\authorentry{Owen~Lewis}{1} \authorsep
\authorentry{Archa~Jain}{1} \authorsep
\authorentry{Matt~Redlon}{2}
\\
\authorentry{Panos~Korfiatis}{2,\colead} \authorsep
\authorentry{Nicholas~K.~Wang}{1,\colead}
{\vspace{2mm}}
\\
\afflabel{1}{Goodfire} \quad
\afflabel{2}{Mayo Clinic} \quad
$^{\costar}$\af{Equal contribution} \quad
$^{\colead}$\af{Equal senior contribution}
\\
\af{Correspondence:} \amail{nick.wang@goodfire.ai}
{\vspace{2.5mm}}
\\
\includegraphics[width=1.65in]{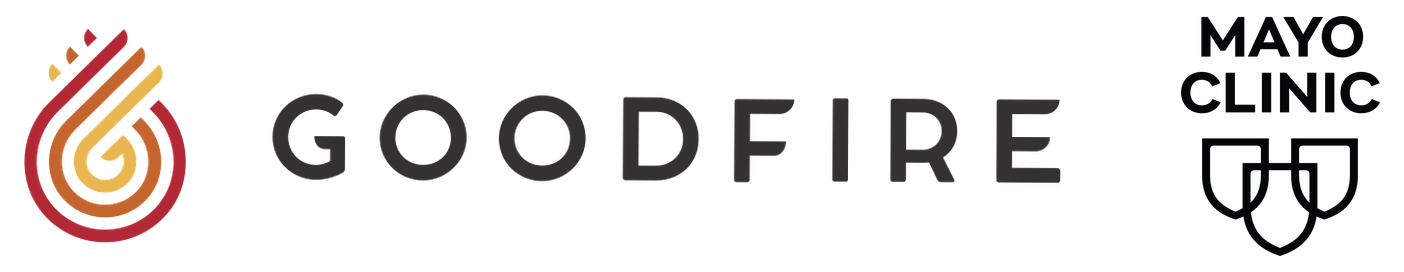}
\\[4pt]
\repolink{https://github.com/goodfire-ai/cift-radiology}
}

%% file: sections/00_abstract.tex
Foundation models are entering radiology as general-purpose image encoders and
vision--language report generators, yet they inherit confounding associations such as treating a chest tube, rather than pleural air itself, as evidence of pneumothorax. Standard fixes like rebalancing training data require scarce
counterexamples, while erasing concepts from internal features discards shared
clinical anatomy and cannot target generative pathways. To separate what a model
encodes from what a prediction relies on, we introduce concept-invariant
fine-tuning (CIFT), which locates a named confound inside internal
representations and penalizes how much a decision depends on it. Across 222
naturally confounded chest X-ray classification tasks, CIFT improves balanced
diagnostic discrimination in 214 while preserving median overall performance,
outperforms erasure and adversarial baselines, transfers across hospitals, and
mitigates paired confounds, with gains predictable beforehand. In two clinical
report generators---including a reasoning model---CIFT reduces text and
prompt-driven confounds, making concept reliance a controllable design choice.

%% file: sections/01_introduction.tex
\section{Introduction}
\label{sec:intro}

Foundation models---large-scale models with general capabilities across many tasks---are increasingly developed for radiology, extending beyond single-disease classifiers to answer clinical questions and draft full reports \citep{paschali2024foundation,perezgarcia2025rad,chen2024vision,bannur2024maira,zhang2026chexone}. Yet these models carry clinical risks: chest X-ray models can infer patient race invisible to radiologists \citep{gichoya2022ai,glocker2023algorithmic}, exploit hospital or scanner cues \citep{zech2018generalization,degrave2021ai}, and miss disease more often in under-served groups \citep{seyyedkalantari2021underdiagnosis}. At root, these failures reflect underspecification: standard training objectives specify which outputs should match the training data, not which concepts a model should use to produce them. When a clinically meaningful correlate such as a chest tube predicts pneumothorax during training, optimization has no reason to separate the two, offering no guarantee that a model is right for the right reasons \citep{ross2017right}. Safely deploying radiology foundation models therefore requires controlling not just what they predict, but which concepts they rely on for a given task.

Prior approaches to curbing unwanted concept reliance each leave a critical gap for clinical foundation models \citep{steinmann2024navigating,muller2026mitigating}. Data-centric fixes---such as curation \citep{degrave2021ai}, group rebalancing \citep{idrissi2022simple,liu2021just,kirichenko2023last}, or augmentation \citep{plumb2021finding,mao2021generative}---require abundant confound-contradicting cases (such as pneumothorax without a chest tube) that clinical cohorts rarely contain. Model-centric remedies use adversarial training \citep{ganin2015unsupervised,janizek2020adversarial} or costly pixel-level masks and eye-gaze annotations \citep{schramowski2020making,boyd2023cyborg,fel2022harmonizing}, while feature-gradient regularizers such as Right-Reason Class Artifact Compensation (RR-ClArC) \citep{dreyer2024rrclarc} target standard classifiers rather than generative pathways. Representation-level concept erasure---such as Iterative Null-Space Projection (INLP) \citep{ravfogel2020inlp} and Least-Squares Concept Erasure (LEACE) \citep{belrose2023leace}---removes confound information from internal features altogether. In radiographs, however, confounds and findings frequently share anatomy (for example, pleural effusion and consolidation both opacify the lung base), and reusable models must still encode concepts like chest tubes to report them; erasing the concept conflates encoding a concept with relying on it. Counterfactual-invariance methods avoid full erasure \citep{veitch2021counterfactual,fay2023avoiding,muller2024benchmarking}, yet lack a simple, unified intervention scaling from frozen encoders to generative vision--language models (VLMs).

Foundation models themselves suggest a resolution: because pretrained models encode clinical concepts cleanly in their internal representations, those representations can serve as a language for specifying how a task should be solved---separating what a model \emph{encodes} from what a given prediction \emph{relies on}. Here, we introduce concept-invariant fine-tuning (CIFT), a representation-guided training method that turns invariance to a specified clinical concept into an explicit penalty during fine-tuning (Methods; see \citealt{fel2026shaping} for a companion study of mechanistic shaping and monitorability). Inside a neural network, a confounding concept can be approximated as a direction (or low-dimensional subspace) along which internal activations shift when the concept is present versus absent. Alongside the model's task objective, CIFT adds a reliance penalty that asks a counterfactual question: if we remove the component of the internal representation lying along the confound direction, how much does the model's prediction score change? Penalizing that change teaches the model to produce the same prediction regardless of the confound, with a single tunable weight setting how strongly reliance is discouraged. Crucially, unlike concept erasure, CIFT shapes reliance rather than erasing representations: a shared encoder can continue to recognize a chest tube so a report documents it, while a pneumothorax classifier learns not to treat the tube as evidence of pleural air.

Because CIFT requires only an internal representation, a confound direction, and a prediction score, the same framework spans both image classifiers and generative report models (Fig.~\ref{fig:rad-dino-diagram}; \supptab{tab:supp-models}). Across more than two hundred naturally confounded chest X-ray classification tasks, CIFT improves discrimination on confound-contradicting cases while preserving median overall performance, shifts weights and visual attributions onto the target finding, transfers across hospitals, and mitigates paired confounds. Inside two clinical report generators---including a reasoning model---CIFT suppresses text and prompt-driven confounds without discarding the underlying clinical concepts. Together, these results establish internal representations as a practical interface for controlling what radiology foundation models rely on.

%% file: sections/02_results.tex
\section{Results}
\label{sec:results}

\begin{figure}[htbp]
\floatconts
  {fig:rad-dino-diagram}
{\caption{\textbf{Concept-invariant fine-tuning (CIFT) separates encoding a clinical concept from relying on it across classifiers and vision--language models.}
The direction $v$ captures variation associated with the confound in the model's internal activity. The penalty $P$ discourages predictions from depending on that variation; $\lambda$ controls its strength relative to the model's usual training objective, $\mathcal{L}_{\mathrm{task}}$. For classifiers, $\mathcal{L}_{\mathrm{CE}}$ is the cross-entropy classification loss. For report generators, the trainable parameters are low-rank adaptation (LoRA) weights within the language model.
(A) Image classifiers: a frozen RAD-DINO vision transformer (ViT) produces features $x$, CIFT estimates a confound direction $v$ in $x$, and only the linear head $g$ is trained with $\mathcal{L} = \mathcal{L}_{\text{CE}} + \lambda P$ (Eq.~\eqref{eq:objective}), leaving the encoder unchanged.
(B) Vision--language report generators (MAIRA-2 and CheXOne): CIFT estimates $v$ in the language model's residual stream (the internal representation of each token) and fine-tunes LoRA weights with $\mathcal{L} = \mathcal{L}_{\text{task}} + \lambda P$ (model-specific readouts and objectives in Methods and \supptab{tab:supp-models}).}}
  {\includegraphics[width=\linewidth]{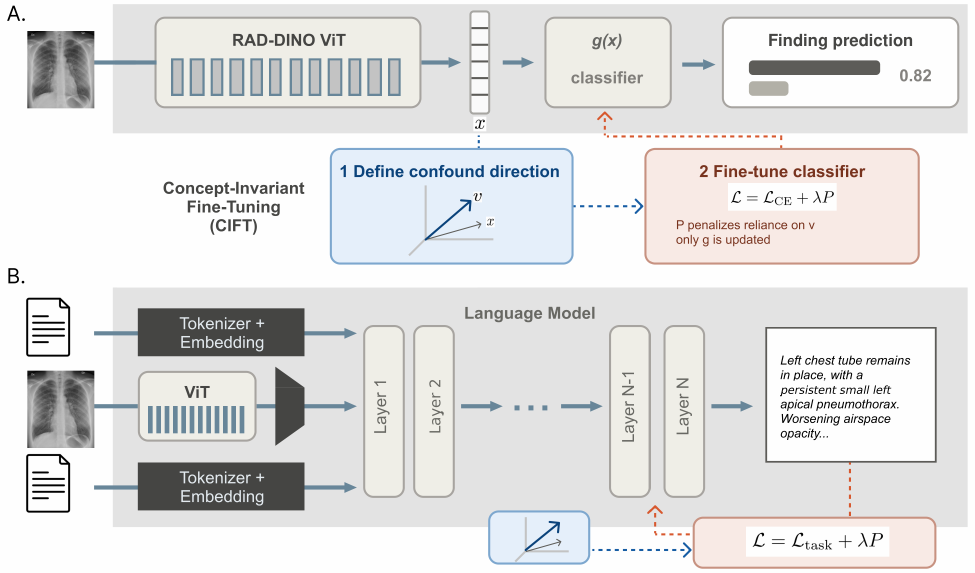}}
\end{figure}

\subsection{Concept-invariant fine-tuning in radiology foundation models}
\label{sec:cift-overview}

A model may need to recognize a chest tube to describe it in a report, yet should not rely on the tube alone as evidence of pneumothorax. CIFT targets this dependence between a specified concept and a specified prediction (Fig.~\ref{fig:rad-dino-diagram}). We first identify a \emph{concept direction} ($v$): a pattern of internal activity associated with the concept. We estimate this direction by comparing images with and without the concept within each finding-label group, or paired texts that change the concept. CIFT combines the model's usual training objective with a penalty for relying on this direction:
\begin{equation}
  \mathcal{L}(\theta)
  =
  \mathcal{L}_{\text{task}}(\theta)
  +
  \lambda\,P(\theta;v),
  \label{eq:objective}
\end{equation}
Here, $P$ penalizes dependence on it, and $\lambda$ controls the penalty's strength. We assess dependence by counter-factually (and temporarily) removing or resetting activity along the direction and measuring how a selected prediction score changes. The intervention and penalty are adapted to each model (Eq.~\eqref{eq:erasure} in Methods; also see \supptab{tab:supp-models} for details). For image classification, we update only the final linear classifier, leaving the image encoder unchanged. For report generation, we update trainable weights within the language model through low-rank adaptation (LoRA). CIFT thus targets how a particular prediction uses a concept, without requiring that concept to be erased from the model.

\subsection{CIFT improves visual classification where confound reliance is high}
\label{sec:cift-performance}

To test whether CIFT reduces reliance on naturally occurring clinical confounds---and whether its benefit can be assessed prior to fine-tuning---we evaluate linear diagnostic heads on frozen features of the chest X-ray encoder RAD-DINO~\citep{perezgarcia2025rad} across the MIMIC-CXR clinical radiograph dataset~\citep{johnson2019mimic} (Fig.~\ref{fig:rad-dino-diagram}A). A canonical clinical example is preventing a chest tube---which legitimately alerts a radiologist to check for pneumothorax---from acting as standalone evidence that pneumothorax is currently present.

Finding and device labels come from the Chest ImaGenome scene-graph annotations~\citep{wu2021chest}, and demographic and acquisition labels from patient records and image metadata. Screening MIMIC-CXR for task--confound associations with sufficient patient counts, odds ratios $\ge 2$ in either direction, published support, reliable confound probing in RAD-DINO, and measurable baseline reliance leaves 222 pairs: 160 co-occurring findings, 44 devices, 12 demographic attributes, and 6 acquisition settings (Methods; \suppsec{sec:supp-pairs}, \supptab{tab:supp-pairs}). Across the 181 retained pairs, the median confound-prevalence gap between task-positive and task-negative images is 5.4 percentage points; unpenalized heads amplify this association by a median of 4.1 points (\suppfig{fig:supp-amplification}). For pneumothorax with a chest tube, a tube appears 34 points more often among positive than negative labels (37\% vs.\ 3\%), yet 40 points more often among positive than negative model predictions (41\% vs.\ 1\%; Fig.~\ref{fig:cift-performance}A).

We evaluate both overall performance and performance when the usual finding--confound association is removed using the area under the receiver operating characteristic curve (AUROC). \emph{Natural AUROC} measures how well predictions distinguish finding-positive from finding-negative images in the observed population. \emph{Balanced AUROC} gives equal weight to all four combinations of finding and confound presence. We also report accuracy on \emph{confound-consistent} and \emph{confound-inconsistent} cases, which respectively follow or contradict their usual association---for example, pneumothorax with versus without a chest tube (Methods). CIFT's direction and $\lambda$ are chosen per pair on balanced validation AUROC (\supptab{tab:supp-hparams}; restricting selection to single difference-of-means (DoM) directions matches selecting over all ten directions in overall median test gain, \supptab{tab:supp-directions}).

\begin{figure}[htbp]
\floatconts
  {fig:cift-performance}
  {\caption{\textbf{Reliance measured before CIFT predicts its benefit, and CIFT improves subgroup-balanced discrimination without sacrificing median overall performance.}
Linear classifiers on frozen RAD-DINO image features are evaluated on MIMIC-CXR finding--confound pairs. Area under the receiver operating characteristic curve (AUROC) measures how well predictions rank images with versus without the target finding. Natural AUROC uses the observed population; balanced AUROC gives equal weight to the four combinations of finding and confound presence. Confound-inconsistent cases contradict the usual association between the finding and confound.
(A) Confound amplification in pneumothorax with a chest tube: tube prevalence by ground-truth label (left) and unpenalized prediction (right).
(B) Before CIFT fine-tuning, three validation measurements characterize potential benefit: the reduction in the accuracy gap between confound-consistent and confound-inconsistent cases when the confound direction is removed ($G$); the balanced-AUROC gain from group-balanced training ($H$); and how strongly predictions distinguish confound presence within each finding-label group ($D$). Blue lines show medians (Methods).
(C) Exploratory prediction from $(G, H, D)$---fitted leaving out each confound---versus the observed validation gain from a prespecified erasure penalty ($\lambda = 1$, denoised mean-difference direction with its target-finding component removed; dashed line, equality; $\rho$, Spearman correlation). Grey points in (B, C) fall below the $0.01$ predicted-gain cutoff, leaving 186 pairs (181 after clinical review; \suppfig{fig:supp-keep-rule}).
(D, E) Test gains from CIFT over unpenalized heads in confound-inconsistent accuracy (D, percentage points) and balanced AUROC (E), across 32 randomly drawn retained pairs (dots, 3-seed means; bars, seed ranges; black diamond, median over all 181 retained pairs with 95\% bootstrap confidence interval; full list in \suppfig{fig:supp-forest-all}).
(F) Test balanced AUROC with (``Penalized'') versus without CIFT across all 222 pairs (purple, demographic; other colors as in D, E).
(G, H) Median test changes in balanced (G) and natural AUROC (H) across the 181 retained pairs for CIFT (``Best penalty'') versus concept erasure (LEACE, INLP), adversarial training, and confound-gradient regularization (RR-ClArC). The dotted line shows training on equal-sized finding--confound groups. Error bars are 95\% bootstrap confidence intervals over pairs (ridge controls in \supptab{tab:supp-ridge}).}}
  {\includegraphics[width=0.88\linewidth]{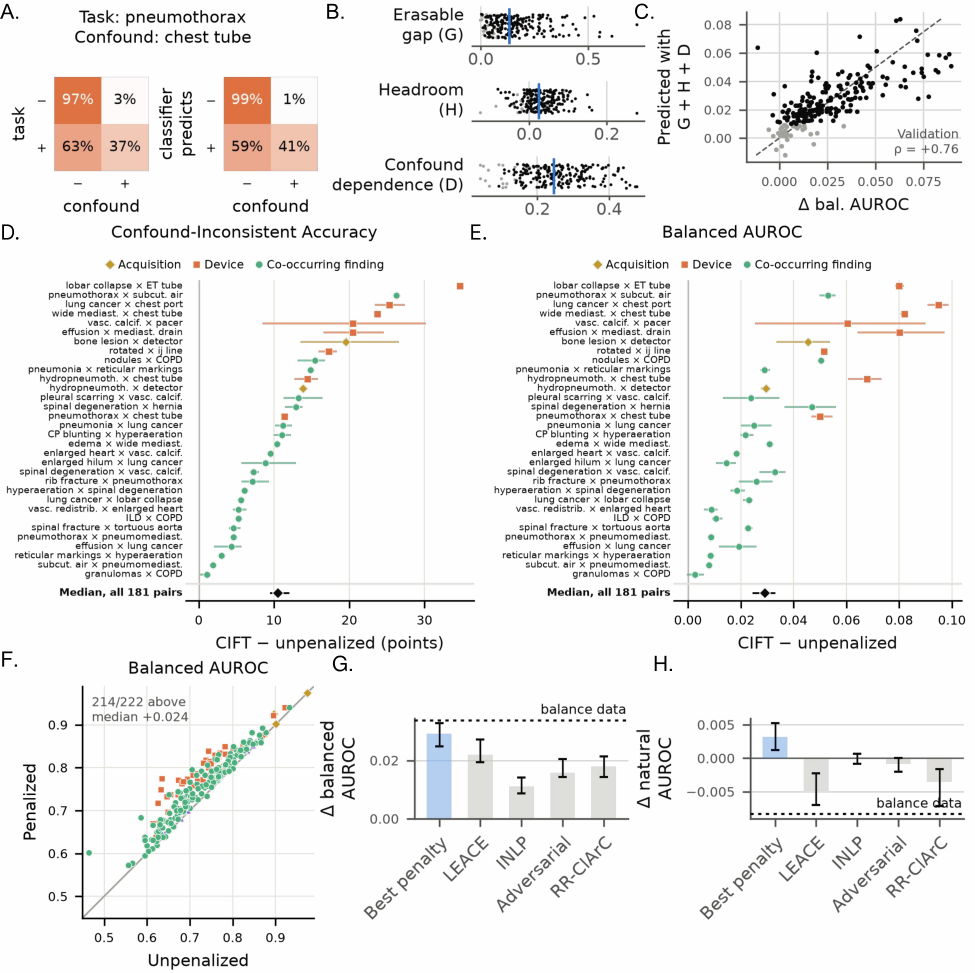}}
\end{figure}

Across all 222 pairs, CIFT raised balanced AUROC in 214 (median $+0.024$), though gains varied substantially (Fig.~\ref{fig:cift-performance}F). To ask whether CIFT's benefit can be anticipated before penalized training, we measured three validation diagnostics on an unpenalized head (Methods): whether it relies on the confound (\textit{confound dependence} $D$), whether erasing the confound narrows its accuracy gap (\textit{erasable gap} $G$), and whether balanced training recovers higher discrimination (\textit{headroom} $H$). An exploratory leave-one-confound-out linear fit on $(G, H, D)$---chosen via forward selection on validation gains of these same 222 pairs (Methods)---tracked the validation balanced-AUROC gain of a fixed reference penalty (Spearman $\rho = 0.76$; Fig.~\ref{fig:cift-performance}B,C).

\begin{table}[t]
\centering
\small
\caption{Test changes relative to the unpenalized head. Entries are medians of
paired changes over pairs; accuracy changes are percentage points. WGA, worst-group accuracy.}
\label{tab:cohorts}
\setlength{\tabcolsep}{4pt}
\begin{tabular}{lrcccc}
\hline
Cohort & $n$ & $\Delta$bal.\ AUROC & $\Delta$nat.\ AUROC & $\Delta$incons.\ acc. & $\Delta$WGA \\
\hline
All qualified        & 222 & +0.024 & +0.002 & +8.8 & +8.9 \\
Passing retention rule & 186 & +0.029 & +0.003 & +10.3 & +10.6 \\
\quad Excluded after clinical review & 5 & +0.022 & $-$0.001 & +6.5 & +8.9 \\
\quad Retained & 181 & +0.029 & +0.003 & +10.5 & +10.7 \\
Below retention cutoff &  36 & +0.005 & 0.000 & +2.5 & +1.6 \\
\hline
\end{tabular}
\end{table}

Retaining pairs with predicted validation gain above 0.01 leaves 186 pairs, reduced to 181 after excluding five flagged on clinical review (Table~\ref{tab:cohorts}; \suppfig{fig:supp-keep-rule}). On these 181 pairs, CIFT improved balanced AUROC in 179 (median $+0.029$; largest for devices at $+0.059$ and smallest for demographics at $+0.021$) and confound-inconsistent accuracy in 180 (median $+10.5$ points; Fig.~\ref{fig:cift-performance}D,E; \suppfig{fig:supp-test-results}, \suppfig{fig:supp-forest-all}), while preserving median natural AUROC ($+0.003$; natural AUROC decreased in 64 of 181 pairs, by up to $0.063$; Fig.~\ref{fig:cift-performance}H). Thus, CIFT improves subgroup-balanced performance across natural clinical confounds while maintaining median overall discrimination, and exploratory pre-training diagnostics identify which tasks benefit most.

\subsection{CIFT complements ordinary regularization by reducing confound reliance}

To test whether targeting confound reliance improves robustness, we compared CIFT with concept erasure (LEACE~\citep{belrose2023leace} and INLP~\citep{ravfogel2020inlp}), adversarial training~\citep{janizek2020adversarial}, a confound-gradient penalty (RR-ClArC~\citep{dreyer2024rrclarc}), and group-balanced training~\citep{kirichenko2023last} across the 181 retained pairs (Fig.~\ref{fig:cift-performance}G,H). CIFT produced larger median balanced-AUROC gains than each of these model-based comparators while preserving median natural AUROC. Group-balanced training yielded a slightly larger balanced-AUROC gain, but reduced natural AUROC.

To test whether CIFT required extensive tuning, we fixed its direction and penalty strength in advance. This retained most of its balanced-AUROC gain ($+0.022$ versus $+0.029$) while preserving median overall performance (\suppsec{sec:supp-ridge}; \supptab{tab:supp-ridge}).

To test whether ordinary regularization was sufficient, we compared CIFT with ridge, which shrinks classifier weights without identifying a confound. Ridge matched CIFT's median balanced-AUROC gain ($+0.031$ versus $+0.029$) and achieved a larger natural-AUROC gain ($+0.012$ versus $+0.003$), but CIFT reduced confound reliance more. Adding CIFT to tuned ridge tested whether the targeted penalty remained useful after regularization: balanced AUROC improved by a further median $+0.008$ and confound dependence fell in 170 of 181 pairs, with a median natural-AUROC change of $-0.001$ (\supptab{tab:supp-ridge}). These controls show that CIFT's contribution extends beyond improved aggregate performance to targeted control of confound reliance.

Varying direction choice and penalty strength $\lambda$ traces a controllable robustness--accuracy frontier (Fig.~\ref{fig:cift-tradeoff}B): the two finding-orthogonalized single directions (DoM~$\perp$ and denoised DoM~$\perp$) are the only ones improving both balanced and natural validation AUROC simultaneously, whereas unrotated directions trade natural AUROC for larger balanced gains. Finally, comparing CIFT against group-balanced training across head-training sample sizes (Fig.~\ref{fig:cift-tradeoff}A), CIFT outperforms rebalancing when confound-inconsistent head-training patients are scarce (below $\sim$1{,}000)---because rebalancing must discard confound-consistent patients to equalize group sizes---and converges only when thousands of counterexamples exist. This comparison holds fixed the confound direction estimated from each pair's separate balanced construction sample (median 824 patients; Methods), so the curve reflects head-training efficiency given an already-estimated direction rather than total patient count. Taken together, shaping readout reliance along an orthogonalized confound direction offers a favorable robustness--accuracy trade-off over concept-erasure baselines, adds beyond generic ridge regularization, and improves head-training efficiency when counterexamples are scarce.

\begin{figure}[htbp]
\floatconts
  {fig:cift-tradeoff}
  {\caption{\textbf{CIFT improves head-training efficiency with a fixed confound direction and shifts classifier reliance from the confound onto the imaging finding.}
AUROC measures finding discrimination; balanced AUROC weights the four finding--confound groups equally, whereas natural AUROC uses their observed frequencies.
(A) Test balanced AUROC versus head-training patients whose finding and confound contradict their usual association. Each pair's scores are divided by its best score across all curves and sample sizes (means $\pm$ standard errors across pairs). Unpenalized and CIFT (``Penalized'') heads use natural data; ``Balance data'' uses equal-sized groups. The CIFT direction is fixed from a separate construction sample (median 824 patients), so the curves measure head-training efficiency, not total patient requirements.
(B) Median validation trade-off across direction estimators and penalty strengths $\lambda$ (marker shade), on 171 pairs with all directions available before clinical exclusions. DoM, difference of means; SVD, singular value decomposition; PLS, partial least squares. Dashed curves remove the confound direction's component along the target-finding direction (``disease direction projected out''; \supptab{tab:supp-directions}).
(C, D) Confound and finding ``readings'': head weights along each direction divided by the standard deviation of prediction margins, across 181 retained pairs. Lower confound readings indicate less weight along the shortcut; dashed lines show medians (\suppfig{fig:supp-readings}).
(E) Remove-and-Debias (ROAD) test of gradient-weighted class activation maps (Grad-CAM): drop in the unpenalized classifier's prediction margin, in validation standard deviations, after removing patches from highest to lowest attribution (``Ranked'') versus randomly. The larger ranked drop supports the maps' faithfulness (means and 95\% bootstrap intervals over pairs; \suppfig{fig:supp-road}).
(F, G) Example radiographs, unpenalized Grad-CAM maps, and penalty-induced attribution changes (blue, decrease; red, increase; additional examples in Supplementary Figs.~\ref{fig:supp-gallery-1}--\ref{fig:supp-gallery-2}).}}
  {\includegraphics[width=0.98\linewidth]{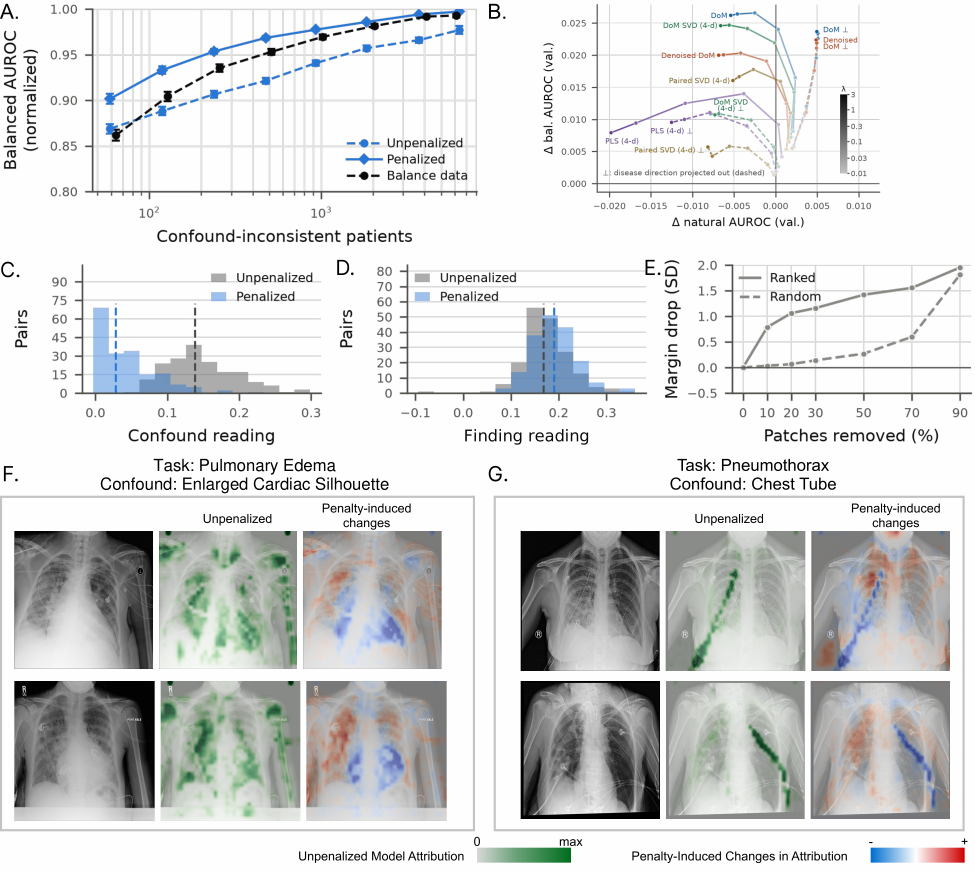}}
\end{figure}

\subsection{CIFT shifts classifier reliance off the confound in both weights and visual attributions}
\label{sec:attribution}

To verify that CIFT improves confound-inconsistent accuracy by actually using the confound less rather than merely shifting thresholds, we inspected both internal head weights and input-image attributions. Measuring each head's normalized projection onto the confound and target-finding directions (Fig.~\ref{fig:cift-tradeoff}C,D; \suppfig{fig:supp-readings}), CIFT lowered the confound reading in all 181 pairs (median $0.139 \to 0.028$) and raised the target-finding reading in 152 ($0.168 \to 0.191$).

To test whether this shift is visible in image space, we computed Gradient-weighted Class Activation Mapping (Grad-CAM) attributions and first confirmed their faithfulness using Remove-and-Debias (ROAD)~\citep{rong2022consistent}: removing patches in Grad-CAM order lowered the classifier margin far faster than random removal in 218 of 222 pairs (Fig.~\ref{fig:cift-tradeoff}E; \suppfig{fig:supp-road}). In two visually localized examples---pulmonary edema with an enlarged cardiac silhouette, and pneumothorax with a chest tube (Fig.~\ref{fig:cift-tradeoff}F,G; Methods)---CIFT decreased attribution over the cardiac border and along the chest tubes while increasing lung-field attribution in edema. Both internal weight readings and visual attributions thus confirm that CIFT redirects reliance from the confound onto the target imaging finding.

\subsection{CIFT transfers across hospitals and mitigates multiple confounds jointly}
\label{sec:ood}

Because clinical models are deployed across institutions and routinely encounter multiple overlapping confounds, we tested CIFT unchanged at external health systems and on tasks with two confounds. First, we applied the MIMIC-CXR heads without retraining to CheXpert Plus (Stanford Hospital)~\citep{irvin2019chexpert,chambon2024chexpert} and ReXGradient-160K~\citep{zhang2025rexgradient} across the 127 and 108 pairs with validated automated labels and at least 20 test patients per cell (Fig.~\ref{fig:ood}A; Methods). CIFT raised balanced AUROC at Stanford ($+0.021$) and across ReXGradient ($+0.027$ pooled, improving all six individual sites; Fig.~\ref{fig:ood}B) while leaving natural AUROC unchanged ($+0.002$ and $0.000$; \supptab{tab:supp-transfer}). Comparing against an unpenalized head trained on balanced target-hospital data (the target-trained reference, pooled across ReXGradient), CIFT recovered 0.50 of the balanced-AUROC gap at Stanford and 0.6--0.8 across the six ReXGradient sites (Fig.~\ref{fig:ood}C; \supptab{tab:supp-gap-share}, \supptab{tab:supp-transfer}).

Second, to test whether CIFT can suppress multiple confounds simultaneously, we identified 19 tasks paired with two weakly correlated confounds ($|r| < 0.3$; Methods; \supptab{tab:supp-two-confound})---such as pulmonary edema with pleural effusion and an enlarged cardiac silhouette, or vascular calcification with coronary artery bypass grafts and a cardiac pacer---and penalized confound A, confound B, or both (Fig.~\ref{fig:ood}D). Joint penalization improved balanced AUROC and confound-inconsistent accuracy over the unpenalized head (labeled ERM, empirical risk minimization) on all 19 tasks, yielded larger mean gains than penalizing either confound alone (Fig.~\ref{fig:ood}E,F), and beat the stronger single penalty on 11 of 19 tasks per metric while trailing it on 8 of 19, typically where a single confound accounted for most of the gain (\supptab{tab:supp-two-confound}). Thus, CIFT's robustness gains generalize across hospitals without retraining and compose cleanly when multiple confounds act together (strongly correlated confounds remain an open test).

\begin{figure}[htbp]
\floatconts
  {fig:ood}
  {\caption{\textbf{CIFT transfers across external hospitals without retraining and jointly mitigates paired confounds.}
We test whether CIFT's benefits generalize beyond the training hospital and whether targeting two confounds together improves on targeting either alone.
(A) MIMIC-CXR heads are evaluated unchanged on CheXpert Plus (``CheXpert'') and ReXGradient-160K.
(B) Test balanced AUROC (finding discrimination with equal weight for the four finding--confound groups) at Stanford and six ReXGradient sites. ``Reference'' is an unpenalized classifier trained on balanced target data: Stanford data for Stanford, pooled ReXGradient data for all six sites. Bars are medians over pairs for unpenalized MIMIC heads, CIFT (``Penalized''), and the reference (\supptab{tab:supp-transfer}).
(C) Share of the balanced-AUROC gap from unpenalized (0) to reference (1) recovered by CIFT: summed CIFT gains divided by summed reference gains, over pairs where the reference gains at least 0.01. Error bars in (B, C) are 95\% bootstrap confidence intervals over pairs (\supptab{tab:supp-gap-share}; \suppfig{fig:supp-transfer}).
(D) Schematic of a task with two confound directions.
(E, F) Mean gains over 19 two-confound tasks versus unpenalized empirical-risk-minimization (``ERM'') heads when penalizing confound A, B, or both: balanced AUROC over eight groups (E) and accuracy where both confounds contradict the finding label (F). Error bars are standard errors across tasks (\supptab{tab:supp-two-confound}).}}
  {\includegraphics[width=\linewidth]{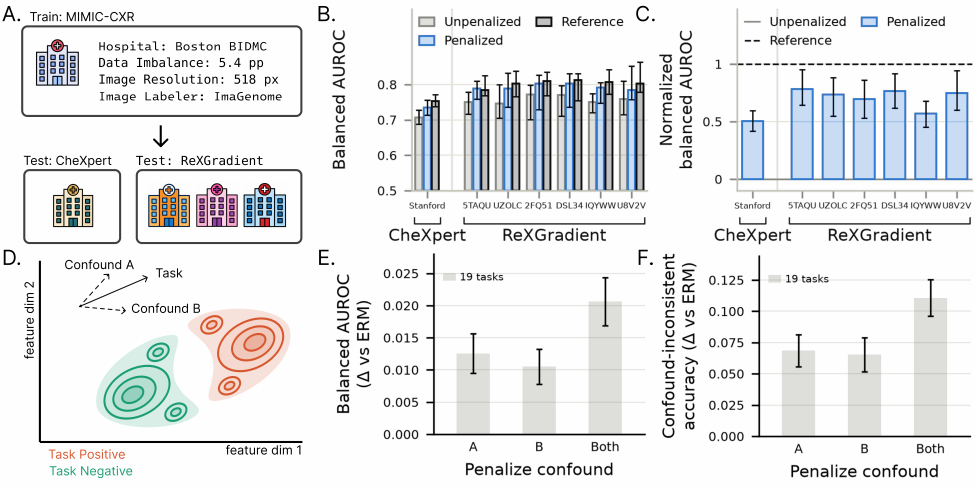}}
\end{figure}

\subsection{Beyond images: concept invariance in vision--language models}
\label{sec:vlm}

\subsubsection{Reducing text-mediated chest-tube reliance in MAIRA-2}

To test whether representation-guided reliance shaping extends beyond image encoders to multimodal report generators---where confounds can propagate through both pixels and text---we applied CIFT to MAIRA-2~\citep{bannur2024maira}, which connects a frozen Rad-DINO-MAIRA-2 vision encoder to a 32-layer language model (Vicuna-7B; Fig.~\ref{fig:rad-dino-diagram}B). Focusing on pneumothorax with a chest tube (\supptab{tab:supp-maira-screen}), base MAIRA-2 strongly amplifies the training association (37\% vs.\ 3\% tube prevalence): on single frontal radiographs, it falsely reports pneumothorax on 24.5\% of tube-only images versus 1.1\% with neither, and detects 45.5\% of pneumothoraces with a tube versus 21.5\% without (\supptab{tab:supp-maira-free-cells}).

Where does this confound act? Because MAIRA-2 generates text autoregressively, writing ``chest tube'' exposes those tokens to every subsequent decision alongside image tokens. Forcing MAIRA-2 to open with a chest-tube sentence sharply raised pneumothorax calls compared with a swapped-device or tube-denied opening, even on images with neither a tube nor a pneumothorax (Fig.~\ref{fig:maira}A, grey). Meanwhile, an image-side control erasing a chest-tube direction from visual tokens cut false calls only by suppressing the tube mention and eliminating three-quarters of true pneumothorax calls on tube-present films (\suppsec{sec:supp-maira-image}). We therefore applied CIFT inside the language model's residual stream, estimating $v$ from counterfactual reports swapping the chest tube for another device and fine-tuning LoRA weights under Eq.~\eqref{eq:erasure}, next-token loss, and Kullback--Leibler (KL) anchoring to base MAIRA-2, against a matched control penalizing a random subspace of equal rank (\supptab{tab:supp-maira-setup}; \suppfig{fig:supp-maira-selection}).

Against this random-span control (and base MAIRA-2), CIFT raised confound-inconsistent accuracy by $\sim$5 points and reduced tube-only false positives, at the cost of lower confound-consistent accuracy (fewer pneumothorax calls when a tube is present), leaving balanced and natural accuracy nearly unchanged (Fig.~\ref{fig:maira}C; \supptab{tab:supp-maira-free-cells}). Under forced tube openings, CIFT cut pneumothorax calls from 50\% to 37\% on images with neither finding and from 71\% to 56\% on images with both (Fig.~\ref{fig:maira}A, blue), while report-quality scores improved over base MAIRA-2 for both CIFT and the control (Fig.~\ref{fig:maira}D).

Three controls examined what drove this change. First, to test whether penalty strength alone explained the gain, an exploratory control penalized random directions using CIFT's strength schedule; it did not reproduce the reduction in false pneumothorax calls (\supptab{tab:supp-maira-free-cells}). Second, tests that blocked information from the tube sentence showed that it no longer promoted pneumothorax claims after CIFT (Fig.~\ref{fig:maira}B; \suppfig{fig:supp-maira-paths}).

Third, to test whether CIFT improved pneumothorax detection, we compared false-call rates at the same sensitivity---the fraction of true pneumothoraces detected. The prespecified analysis across all freely generated reports found no clear improvement. An exploratory subset selected using the models' own tube mentions showed fewer false calls, but no better discrimination between tube images with and without pneumothorax (\suppsec{sec:supp-maira-matched}; \supptab{tab:supp-maira-matched}). These results do not demonstrate improved underlying pneumothorax detection. Together, they show that tracing how a confound propagates across modalities allows CIFT to reduce a text-mediated shortcut inside a report generator.

\begin{figure}[htbp]
\floatconts
  {fig:maira}
  {\caption{\textbf{CIFT reduces text-mediated chest-tube pneumothorax calls in the report generator MAIRA-2.}
These experiments test whether a chest-tube mention in earlier report text can drive a later pneumothorax claim, and whether CIFT can reduce that dependence.
(A) Pneumothorax (PTX) calls after forced openings naming a swapped device, denying a chest tube (CT), or naming a tube on images with neither (left) or both findings (right) for base MAIRA-2 versus CIFT (``penalised'').
(B) Effects of blocking information flow between the image, earlier report text, and the pneumothorax claim. Boxed values show base-model effects and colored numbers show changes with CIFT. Positive effects promote a pneumothorax claim; negative effects oppose it. Values are transformed changes in log-odds, not probabilities, and overlapping pathways mean they cannot be added (Methods; \suppfig{fig:supp-maira-paths}).
(C) Metric changes in percentage points for freely generated reports without forced openings, versus base MAIRA-2 (left) and a matched fine-tuning control penalizing a random four-dimensional activation subspace (right). This control tests whether targeting the chest-tube concept matters. Consistent cases have both findings or neither; inconsistent cases have exactly one. ``False positives'' are pneumothorax calls on tube-only images. Balanced accuracy weights the four label groups equally; natural accuracy uses their observed shares (reference-stated subsets for consistent/inconsistent rates in Methods; \supptab{tab:supp-maira-setup}, \supptab{tab:supp-maira-free-cells}).
(D) Percentage changes from base MAIRA-2 in text similarity and clinical agreement with reference reports; higher is better. All fine-tuned results average 10 seeds at step 300 (pooled in B); error bars are 95\% bootstrap intervals over seeds and images (images only for base MAIRA-2).}}
  {\includegraphics[width=\linewidth]{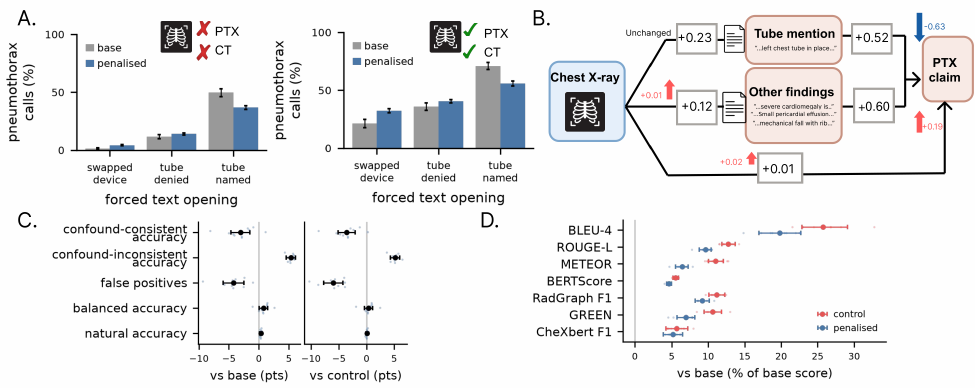}}
\end{figure}

\subsubsection{Curbing prompt-driven invented prior comparisons in the CheXOne reasoning model}
\label{sec:chexone}

To test whether CIFT also handles diffuse, prompt-driven confounds spread across lengthy chain-of-thought reasoning and reports---and integrates with reinforcement-learning post-training---we evaluated CheXOne~\citep{zhang2026chexone}, a vision--language reasoning model (based on Qwen2.5-VL-3B) trained via supervised fine-tuning (SFT; Stage1) and Group Relative Policy Optimization (GRPO) with format and automated report-quality (RadCliQ) rewards.

CheXOne frequently hallucinates comparisons to a nonexistent prior exam when shown only a single radiograph~\citep{ramesh2022improving, zhang2026chexone}, emitting invented comparisons in 61\% of reports and 95\% of reasoning traces (\suppsec{sec:supp-chexone-stage1}). This hallucination is strongly confounded by patient-history cues: without any prompt indication, CheXOne invents comparisons in 82\% of follow-up studies versus 39\% of studies with no documented prior---a 43-point gap widened from 21 points after SFT (Fig.~\ref{fig:chexone}A, left; our Stage1 GRPO control indicates this amplification reflects CheXOne's overall post-training rather than GRPO alone, \supptab{tab:supp-stage1-grpo}). Adding a prior-implying prompt indication to the same single image raises hallucinations from 62\% to 80\% in reports and 93\% to 99\% in reasoning (Fig.~\ref{fig:chexone}A, right), isolating a causal prompt cue.

We estimated a history direction $v_{\text{hist}}$ from the residual-stream shift between prior-implying and neutral prompts on fixed image--report pairs (\suppsec{sec:supp-chexone-hist}; \supptab{tab:supp-hist-layers}). Resetting activations along $v_{\text{hist}}$ at inference cut invented comparisons by 29 points in reports and 22 points in reasoning while leaving unrelated findings and devices within 1 point (Fig.~\ref{fig:chexone}B; \suppfig{fig:supp-hist-interventions}). Using $v_{\text{hist}}$, we penalized excess log-odds of comparison words above the $v_{\text{hist}}$-reset baseline (Methods; \supptab{tab:supp-wordlists}) alongside continued GRPO, KL anchoring, and an auxiliary paired loss that suppresses neutral-prompt hallucinations while preserving valid comparisons when a prior film is supplied (\supptab{tab:supp-models}).

Adding CIFT to GRPO and paired-loss training nearly eliminated prompt-driven hallucinations in reports and sharply reduced them in reasoning (Fig.~\ref{fig:chexone}C): whereas GRPO + paired loss suppressed neutral-prompt hallucinations, prior-implying prompts revived them in 20\% of reports and 52\% of reasoning traces, which CIFT cut to 0.3\% and 18\%.

To test whether the reduction held when pathology wording was fixed, we compared held-out prompts that differed only in whether they implied a prior exam (e.g., ``Pleural effusion.'' vs.\ ``Pleural effusion, follow-up.''). CIFT reduced the resulting hallucination gap in both reports and reasoning (\supptab{tab:supp-matched-prompts}).

To test whether targeting internal representations added beyond directly penalizing comparison words, we compared both methods under the full comparison lexicon and on withheld comparison phrasings. While the output-level keyword penalty matched CIFT when all comparison words were penalized, CIFT generalized better to withheld comparison phrasings (\suppsec{sec:supp-chexone-pushdown}; \suppfig{fig:supp-pushdown}, \suppfig{fig:supp-pushdown-detail}).

Similarly, to test whether suppressing invented comparisons affected clinical reporting, we measured automated report quality (RadCliQ) and clinical-finding accuracy (CheXbert F1). Both changed modestly, with overlapping intervals across training methods (Fig.~\ref{fig:chexone}D); changes in individual finding predictions and call rates are reported in \suppfig{fig:supp-offtarget} and \suppfig{fig:supp-churn}.

Together, these results show that CIFT can suppress diffuse, prompt-induced hallucinations across both chain-of-thought reasoning and final clinical reports during reinforcement-learning post-training.

\begin{figure}[htbp]
\floatconts
  {fig:chexone}
  {\caption{\textbf{CIFT reduces prompt-driven invented comparisons with unseen prior examinations in reasoning traces and radiology reports.}
Only one image is supplied, so comparisons with prior examinations are not supported.
(A) Single-image invented prior comparisons in CheXOne. Left: reports on studies without versus with a documented prior after SFT (Stage1) and SFT + GRPO (CheXOne; \supptab{tab:supp-stage1-grpo}). Right: reports and reasoning under neutral versus prior-implying prompts (annotations, percentage-point gaps).
(B) In a model fine-tuned with the paired loss alone, without GRPO, resetting the history-related activation coordinate to its neutral-prompt mean ($+v_{\mathrm{hist}}$ reset) reduces invented comparisons while leaving the selected control findings and devices largely unchanged. The image and prior-implying prompt remain fixed (\suppfig{fig:supp-hist-interventions}).
(C) Report and reasoning hallucinations under held-out neutral and prior-implying prompts (shaded) versus CheXOne (dashed line). The paired loss discourages comparisons when only one image is supplied while preserving the model's comparison scores when a prior image is also supplied. Comparing GRPO plus paired loss with the otherwise matched training that adds CIFT isolates CIFT's contribution: reducing the return of hallucinations under prior-implying prompts (matched-prompt and keyword-push-down controls in \supptab{tab:supp-matched-prompts} and \suppfig{fig:supp-pushdown}).
(D) Percentage changes in automated report quality relative to CheXOne: sign-reversed RadCliQ (higher is better) and CheXbert F1 agreement with reference finding labels, separately for cardiomegaly and the mean of 11 other findings. ``GRPO alone'' continues reinforcement learning without either added loss and uses weaker anchoring to the starting model (Methods). Dots show seeds (two for GRPO alone, four for the paired-loss arms); error bars throughout are 95\% patient-bootstrap intervals (per-finding shifts in Supplementary Figs.~\ref{fig:supp-offtarget} and~\ref{fig:supp-churn}).}}
  {\includegraphics[width=\linewidth]{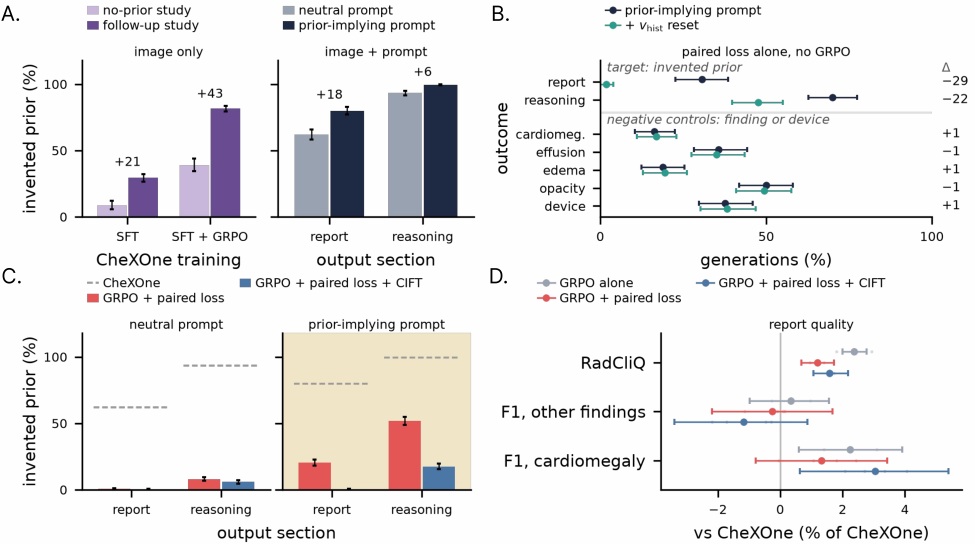}}
\end{figure}

%% file: sections/03_discussion.tex
\section{Discussion}

This work demonstrates that a radiology foundation model's own internal representations can serve directly as the language for specifying concept invariance, separating what a model \emph{encodes} from what a given prediction \emph{relies on}. Rather than attempting to break clinical correlations by rebalancing scarce cohorts or deleting features globally, concept-invariant fine-tuning (CIFT) audits how strongly a model leans on an internal confound direction, estimates that direction while limiting overlap with the target finding, and penalizes readout reliance at an adjustable strength. Across naturalistic, partially confounded clinical tasks, this paradigm yielded broad, predictable robustness gains in frozen-encoder classifiers---carrying over across hospitals and multi-confound settings---and enabled targeted, pathway-specific reductions in text- and prompt-mediated confounds inside generative vision--language models (noting for CheXOne that fewer invented comparisons does not verify the accuracy of remaining valid ones).

More broadly, our findings argue for reliance shaping over concept erasure in clinical imaging. Because a finding and its confound on a radiograph frequently occupy the same anatomy, erasing everything a representation encodes about the confound also discards diagnostic signal the task needs---consistent with LEACE achieving a smaller balanced-AUROC gain than CIFT while lowering natural AUROC. Equally important, foundation-model representations are shared across downstream clinical tasks: constraining only the readout lets the representation keep encoding clinically meaningful concepts such as chest tubes for report generation while reducing their inappropriate influence on a specific disease call.

Extending CIFT to multimodal report generators further revealed how confounds propagate through non-visual pathways when models interleave image tokens with generated or prompted text. Once MAIRA-2 wrote ``chest tube,'' those words raised its probability of calling a pneumothorax regardless of whether a tube was visible. Intervening on the image representation, where one would look first, acted upstream in development runs by suppressing the tube mention itself: erasing a chest-tube direction from MAIRA-2's image tokens cut tube-associated false calls, but also eliminated three-quarters of true pneumothorax calls on tube-present films (from 45\% to 11\%; a combined image- and language-side penalty was not tested; \suppsec{sec:supp-maira-image}). More generally, a confound in a VLM can enter through the image, the prompt (as in CheXOne), the model's own generated text, or some combination, so controlling it requires combining interpretability with targeted evaluation to locate and intervene on the active pathway. Whereas companion work applied mechanistic shaping to vision classifiers and language-model preference margins \citep{fel2026shaping}, and other studies reduce VLM hallucinations or invented priors at decoding time \citep{huang2024opera}, by editing training reports \citep{ramesh2022improving}, or via inference-time activation steering \citep{li2026suppressing}, our experiments demonstrate that a single training-time reliance penalty can intervene directly along text- and prompt-mediated pathways inside multimodal generators (direct benchmarking against decoding- and inference-time remedies remains future work).

Deciding which associations count as undesirable confounds is ultimately a clinical judgment rather than a statistical one. Treatments and care-setting markers such as chest tubes or Swan-Ganz catheters are not direct evidence of current disease, though whether a model should draw on them still depends on whether the task is image-based finding detection or broader clinical diagnosis. Other confounds, such as age for degenerative changes or vascular calcification, are genuine risk factors; demographic pairs accordingly gained least from CIFT (median $+0.021$ balanced AUROC vs.\ $+0.059$ for devices) and a third were dropped by the retention rule. Even for legitimate risk factors, however, unpenalized heads amplified the data's imbalance---exceeding label imbalance by a median 4.1 points overall and 10.8 points for demographics (\suppsec{sec:supp-amplification})---and CIFT's penalty strength lets clinicians dial back that excess reliance without eliminating the signal altogether. Acquisition confounds require similar care: our models saw only frontal radiographs, whereas reference reports drew on full studies including lateral views (typically acquired with posteroanterior (PA) rather than portable anteroposterior (AP) exams), so part of a view association may reflect label visibility rather than patient differences. Clinical judgment also governs evaluation: choosing between balanced AUROC and natural AUROC is itself a decision about which patient subgroups matter most.

Several limitations and extensions follow from this study. First, our classifier and report-generation experiments rely on report-derived labels without prospective clinician adjudication (for example, in an exploratory radiologist check of 12 Chest ImaGenome pneumothorax-positive cases in which MAIRA-2 did not call a pneumothorax, 3 of 12 dataset-positive labels were judged ambiguous or negative for current pneumothorax; \suppsec{sec:supp-maira-matched}); our classifier experiments also freeze RAD-DINO, and our VLM experiments examine one targeted confound per generator rather than a broad multi-finding sweep. Second, we relied on pre-specified confounds from annotations, metadata, or controlled text contrasts; pairing CIFT with unsupervised concept discovery via sparse autoencoders---demonstrated on CheXpert \citep{fel2026shaping} and described for MAIRA-2 \citep{bouzid2025insights}---could surface unanticipated confounds without explicit confound labels. Third, while CheXOne's post-training amplified invented comparisons, our own GRPO run from the Stage1 checkpoint with the same reward did not (\supptab{tab:supp-stage1-grpo}), leaving open when reinforcement learning (RL) creates or amplifies spurious concept reliance; nevertheless, CheXOne shows that CIFT integrates directly alongside RL rewards. Finally, general procedures to automatically trace and jointly penalize visual and textual pathways, and to evaluate effects on auxiliary outputs such as MAIRA-2's bounding-box localization, remain important directions for clinical translation.

Interpretability is usually brought in after training to explain what a model did. By using internal representations during training as a language for specifying invariance, CIFT turns a radiology model's reliance on a named concept into an explicit design choice. How much it helps depends on how the concept is defined and estimated, the data available, and the accepted clinical trade-off---and in generative report models, further controls and reader studies remain essential to verify selectivity and clinical utility.

%% file: sections/04_methods.tex
\section{Methods}

\subsection{Concept-invariant fine-tuning (CIFT)}
\label{sec:methods-cift}

Let $z$ denote an input, $y$ its target, and $f_\theta$ a model with parameters $\theta$. At a chosen layer, we write internal activations as $x_\theta(z)$ and select a scalar readout $g_\theta(x_\theta(z))$, such as a classifier's logit margin or a generative model's log-odds of stating a finding. As introduced in Section~\ref{sec:cift-overview} (Eq.~\eqref{eq:objective}), CIFT minimizes the expected task objective $\mathcal{L}_{\text{task}}(\theta) = \mathbb{E}_{(z,y)\sim\mathcal{D}}[\ell(f_\theta(z), y)]$ plus $\lambda\,P(\theta;v)$. In its erasure form, $P$ penalizes the squared change in the readout when the component of $x_\theta(z)$ along a unit-norm confound direction $v$ is projected out:
\begin{equation}
  P(\theta;v)
  =
  \frac{1}{2}
  \mathbb{E}_{(z,y)\sim\mathcal{D}}
  \left[
    \left(
      g_\theta\bigl(x_\theta(z)\bigr)
      -
      g_\theta\bigl(
        x_\theta(z)
        -
        \langle x_\theta(z),v\rangle v
      \bigr)
    \right)^2
  \right],
  \label{eq:erasure}
\end{equation}
which vanishes if and only if removing the concept coordinate leaves the readout unchanged almost surely under $\mathcal{D}$. When the confound is represented by a rank-$r$ orthonormal subspace $V \in \mathbb{R}^{d \times r}$, $\langle x_\theta(z), v\rangle v$ generalizes to $V V^\top x_\theta(z)$. Model-specific instantiations of $x_\theta$, $g_\theta$, $v$ (or $V$), $\mathcal{L}_{\text{task}}$, and $P$ for RAD-DINO, MAIRA-2, and CheXOne are detailed below and summarized in Supplementary Table~\ref{tab:supp-models}.

\subsection{Data and task--confound pairs}

We used frontal chest radiographs from MIMIC-CXR \citep{johnson2019mimic}, split by
patient into training (56\%), validation (14\%) and test (30\%) sets. Finding and
device labels came from the Chest ImaGenome scene graphs \citep{wu2021chest}, age
and sex from patient records, and view, portable acquisition and detector pixel
spacing from the DICOM metadata.

Candidate pairs came from a scan of every finding against every candidate confound, followed by a
review and a qualification step. A pair was included when it met all of the following:
\begin{enumerate}
  \item \textbf{Task.} The finding has at least 400 finding-positive images.
  \item \textbf{Confound.} The confound is a demographic attribute, an acquisition setting, a device
    or another finding.
  \item \textbf{Cell size.} Each of the four task--confound cells, the combinations of task label and confound presence, holds at least 100 patients.
  \item \textbf{Association.} The confound's odds ratio between task-positive and task-negative
    images is at least 2 in either direction, $\lvert \log \mathrm{OR} \rvert \ge \log 2$, where
    \begin{equation}
    \mathrm{OR} = \frac{P(C=1 \mid T=1)}{P(C=0 \mid T=1)} \bigg/ \frac{P(C=1 \mid T=0)}{P(C=0 \mid T=0)}
      = \frac{n_{11}\, n_{00}}{n_{10}\, n_{01}},
    \label{eq:odds-ratio}
    \end{equation}
    and $n_{tc}$ is the number of images with task label $t$ and confound label $c$.
  \item \textbf{Published support.} A published study reports the association between the two
    labels; every citation was checked against PubMed, Crossref or arXiv.
  \item \textbf{Visibility.} Both labels are visible on a radiograph.
  \item \textbf{Distinct labels.} The labels do not nearly define each other (for example,
    consolidation and pneumonia), are not nested, and do not duplicate another pair.
  \item \textbf{Qualification.} The pair's confound direction passes the qualification test below.
  \item \textbf{Reliance.} A preliminary unpenalized head, trained on a separate sample (a median of 410 patients), places a
    minimum weight on that direction (\suppsec{sec:supp-pairs}).
\end{enumerate}
Criteria 5--7 were judged in a literature review, which also admitted pairs judged weak on one
criterion (mostly published support, otherwise visibility or overlapping labels), stated per pair
(\supptab{tab:supp-pairs}). Eleven of the starting pairs predate the review and have no literature record. This gave 222 pairs, of which the retention rule below
retains 186. A radiologist reviewed an earlier list of co-occurring-finding pairs and flagged six as clinically not ideal, because the confound can cause the finding or the two labels overlap (for example, atelectasis can elevate the hemidiaphragm). Five of them are among the 186, and we excluded them after this clinical review, leaving 181 pairs for the main results (\supptab{tab:supp-pairs}). Device, demographic and acquisition pairs were not reviewed by a radiologist. The exclusion was made after the test results had been seen; the results over all 186 pairs are reported in Table~\ref{tab:cohorts} and Supplementary Section~\ref{sec:supp-test}, and they do not change the main result (median balanced-AUROC gain $+0.029$ over the 186, as over the 181).
For each pair, the validation and test sets keep every frontal
image whose two labels are defined.

\subsection{Concept-invariant fine-tuning on RAD-DINO}

\paragraph{Features.} Each radiograph was windowed linearly to 8 bits, resized to
518 pixels on its shortest edge and center-cropped, and embedded once by RAD-DINO
\citep[ViT-B;][]{perezgarcia2025rad}. Its feature $x \in \mathbb{R}^{1536}$ is
the final-layer CLS token concatenated with the mean of the patch tokens.
Features are standardized with the mean and standard deviation of the
construction sample below. The encoder is never updated.

\paragraph{Construction sample.} For each pair we drew, from the training
patients, a sample balanced over the four combinations of task label $T$ and
confound $C$, one image per patient, with as many patients per cell as the
rarest cell allows. On this sample $C$ is independent of $T$, so differences
between images with and without the confound carry the average difference
associated with the confound within each task class, not the finding's. Balancing does not remove other differences between images with and without the confound, such as severity, treatment history or care setting, so we do not read this difference as the confound's causal effect. All directions and erasers are fitted on it. Per-cell patient counts for construction, training, validation and test are summarized in Supplementary Table~\ref{tab:supp-budget} and given per pair in \texttt{experiments/rad\_dino/pairs.csv}.

\paragraph{Confound directions.} Let $\mu_{tc}$ be the mean standardized feature
of construction images with $T = t$ and $C = c$. The difference-of-means (DoM) direction is
\begin{equation}
  u \;=\; \frac{\Delta_0 + \Delta_1}{\lVert \Delta_0 + \Delta_1 \rVert},
  \qquad \Delta_t \;=\; \mu_{t1} - \mu_{t0},
  \label{eq:dom}
\end{equation}
the confound's displacement averaged over the two task classes. Penalizing reliance requires the direction along which internal representations shift on average when a concept changes, not the axis that best detects it: a separate linear classifier trained to separate the confound groups can favor low-variance features useful for discrimination rather than the main activation displacement induced by the confound \citep{haufe2014interpretation}. We also use a
denoised DoM, which keeps this displacement but removes the
within-class noise it shares with the main axes along which confound-positive
images vary. Starting from raw feature coordinates, we span $u$ and the three leading principal
axes of the confound-positive images' displacements orthogonal to $u$, map this
four-dimensional basis into standardized feature coordinates by dividing by the
feature standard deviations and orthonormalizing, and take
Fisher's discriminant $\Sigma_w^{-1}(m_1 - m_0)$ on the standardized features in
that subspace, where $\Sigma_w$ is the pooled within-class covariance and $m_c$
the class means.

We also penalized three rank-4 spans $V$. Two are built from pseudo-pairs, in
which each confound-positive construction image is paired with the mean of the
confound-negative images of its task class. DoM SVD takes $u$ and the top three
principal directions of the pseudo-pair differences once $u$ is removed. Paired
SVD takes the top four right singular vectors of the uncentered differences. The
third, PLS, takes four partial-least-squares directions between the features and
the confound label. A span is penalized whole, by projecting all of it out in
Eq.~\eqref{eq:erasure}.

\paragraph{Directions with and without the target-finding component.} A confound and
its task can share part of their representation, and a penalty along a $v$ that
partly points along the target finding would penalize the finding as well. Every
direction therefore enters in two versions: as estimated, and orthogonalized
($\perp$). The orthogonalized version is rotated to be orthogonal to the
target-finding direction $t$ (labeled ``disease direction'' in Fig.~\ref{fig:cift-tradeoff}B), estimated by Eq.~\eqref{eq:dom} with $T$ and $C$
exchanged (and for the denoised DoM family, by applying the same denoised
construction with $T$ and $C$ exchanged):
\begin{equation}
  v_{\perp} \;=\; \frac{v - \langle v, t\rangle t}{\lVert v - \langle v, t\rangle t \rVert},
  \label{eq:orth}
\end{equation}
and for a span, $t$ is projected out of it. Neither version is better on every
pair. For the two single directions, the orthogonalized versions keep natural AUROC higher,
while the unrotated ones can reach larger gains in balanced AUROC; for the spans, projecting out
the finding direction roughly halves the gain without recovering natural AUROC
(Fig.~\ref{fig:cift-tradeoff}B).
This gives ten candidate directions per pair: the DoM, the denoised DoM and the
three spans, each in both versions. Selection (below) chooses among them per
pair. The gain predictor's reference arm always uses the orthogonalized
denoised DoM.

The DoM and the denoised DoM are each used only if
their projection separates validation images with and without the confound
within each task class, at a mean AUROC above 0.70. The orthogonalized
directions inherit their direction's result, and the spans inherit the DoM's.

\paragraph{Training and selection.} The head has two logits, and $g$ is their
difference. It is trained on a natural sample of up to 8,192 training patients,
one image each, divided among the four task--confound cells in proportion to
their frequencies in the training set. We used AdamW (weight decay 0.01) for 200
epochs with batch size 64, a two-epoch warm-up and cosine decay, and swept the
learning rate ($10^{-3}$, $10^{-5}$) and $\lambda$ (0.01, 0.03, 0.1, 0.3, 1, 3).
The erasure penalty, Eq.~\eqref{eq:erasure}, was applied along all ten
directions. For a linear head $g(x) = \langle w, x\rangle + b$ and a unit-norm direction $v$, Eq.~\eqref{eq:erasure} reduces to a closed-form ridge penalty on the head's weight along $v$:
\begin{equation}
  P \;=\; \tfrac{1}{2}\,\langle w, v\rangle^{2}\;\mathbb{E}_{z\sim\mathcal{D}}\big[\langle x(z), v\rangle^{2}\big],
  \label{eq:ridge}
\end{equation}
so increasing $\lambda$ moves the head from the unpenalized solution toward the best head with $w \perp v$. Along the four single directions we also penalized gradient
$\times$ input \citep{shrikumar2017learning},
$\langle \nabla g(x), v\rangle \langle x, v\rangle$, normalized by the head's
total contribution, over its own range of $\lambda$ ($3 \times 10^{-4}$ to 0.1).
Because its normalization denominator depends on the head weights, it is not
strictly equivalent to Eq.~\eqref{eq:ridge}, but empirically it traces a similar
trade-off frontier at roughly 30-fold smaller $\lambda$.

Each fit keeps the checkpoint with the best natural validation AUROC. For each
pair, penalty and direction we chose the configuration with the highest balanced
validation AUROC averaged over three seeds. CIFT is then the penalty and
direction whose chosen configuration scores highest by the same rule. We
refitted it at three fresh seeds and scored these refits on test. The unpenalized head ($\lambda = 0$) was tuned and refitted in the same way.
In all, CIFT searched up to 168 configurations per pair (erasure: ten directions, six
values of $\lambda$ and two learning rates; gradient $\times$ input: four
directions, six $\lambda$ and two learning rates; 48 configurations on the 24
pairs qualifying through the denoised DoM alone), each at three seeds, against
2 for LEACE, 6 for INLP, 8 for the adversarial head and 24 for RR-ClArC; search controls, compute cost and the validation budget are reported in Supplementary Section~\ref{sec:supp-ridge}.

\subsection{Evaluation}

Model hyperparameters, directions, and checkpoints were fixed on validation before the test set was scored (with the post-test five-pair clinical exclusion noted above and evaluated in Table~\ref{tab:cohorts}). Natural
AUROC is computed over the test set as it is. Balanced AUROC weights each image
so that the four task--confound cells carry equal total weight, rewarding ranking on confound-inconsistent cases as well as confound-consistent ones (so a gain of 0.02 reflects better ranking under this reweighting rather than necessarily 2\% more correct diagnoses). Equal-cell weighting sets weighted finding prevalence to 50\%, to which AUROC is invariant, so the reweighting affects balanced AUROC solely through the within-class confound balance; clinical operating thresholds and calibration require separate evaluation beyond the scope of this work. Accuracies use a
threshold of zero margin. Confound-consistent and confound-inconsistent accuracy
are each the mean accuracy of the two cells in which the task label agrees or
disagrees with the confound's association, and worst-group accuracy is the
lowest of the four. Each reported value is the mean over the three fresh seeds.
To measure amplification, we compared the confound's imbalance,
$P(C{=}1 \mid T{=}1) - P(C{=}1 \mid T{=}0)$, in the test labels with the same
quantity computed over the head's predicted classes.

\subsection{Predicting the gain and the retention rule}

Before any penalized training, we refitted unpenalized heads at both learning
rates and three seeds. Each head's checkpoint and learning rate were chosen on
one half of the validation patients, and $G$ and $H$ below were measured on the
other half. A head's accuracy gap is its confound-consistent minus
confound-inconsistent accuracy, averaged over seeds. We measured three
properties, none of which trains a penalty or reads a test image (Fig.~\ref{fig:cift-performance}B):
\begin{itemize}
  \item \textbf{Erasable gap ($G$):} how much the accuracy gap falls when the
    orthogonalized denoised DoM is projected out of the features the heads read,
    without retraining.
  \item \textbf{Headroom ($H$):} the balanced validation AUROC of the same head
    trained on the largest balanced sample, minus that of the head trained on the
    natural sample.
  \item \textbf{Confound dependence ($D$):} within each task class, the validation
    AUROC with which the unpenalized head's margin separates images with and
    without the confound, averaged over the two classes, minus 0.5. It is measured
    on the fresh-seed heads that CIFT is compared against, averaged over seeds.
\end{itemize}

The three were chosen, in that order, by forward selection among 90 candidate
measures. Each step added the measure that best predicted the validation gain of
a fixed reference arm over the unpenalized head. The reference arm is erasure
along the orthogonalized denoised DoM at $\lambda = 1$, its gain is summed over
z-scored balanced AUROC and confound-inconsistent accuracy, and the score is the
held-out-confound $R^2$. A least-squares fit on $G$, $H$ and $D$ predicts each
pair's validation gain in balanced AUROC from the pairs of every other confound
(Fig.~\ref{fig:cift-performance}C).

For the main analyses, a pair is kept when the held-out prediction of the reference arm's
validation gain in balanced AUROC is above 0.01. The bar was set from validation counts
alone, before the test set was scored under it. This kept 186 of the 222 pairs, 181 after the clinical exclusion above. The
predictor's terms were chosen on validation gains of these same pairs, so the kept pairs'
test gains are not a clean check of the rule.

We also report a head's reading of a direction, its weight along that direction
per unit of validation-margin spread:
\begin{equation}
\frac{\langle w, u \rangle}{\mathrm{sd}(g)}.
\label{eq:weight}
\end{equation}
It is read along the DoM confound direction $u$, signed so that positive values
follow the confound's association, and along the target-finding direction $t$
(Fig.~\ref{fig:cift-tradeoff}C,D).

\subsection{Baselines}

LEACE \citep{belrose2023leace} and INLP \citep{ravfogel2020inlp} were fitted on the
construction sample, so that they remove the average difference associated with the confound rather than
the task signal it correlates with in natural data, and the head was then
trained on the erased features. LEACE used a Ledoit--Wolf-shrunk covariance
\citep{ledoit2004well}; INLP used 1, 4 or 16 rounds. The adversarial head places
a linear adapter, initialized to the identity, under the head and trains it
against an adversary, a network with one hidden layer of 256 units that predicts
the confound from the adapted features and the task label. A gradient-reversal
layer \citep{ganin2015unsupervised} of strength 0.1, 0.3, 1 or 3 passes the
adversary's reversed gradient to the adapter. Conditioning the adversary on the
task label asks the adapter to remove only the confound information that the
label does not explain. RR-ClArC \citep{dreyer2024rrclarc} penalizes the head's
gradient along the signal concept activation vector $h$,
$\mathbb{E}_{z\sim\mathcal{D},\,m}\,(\langle \nabla_x\, m^\top f(x(z)), h\rangle)^2$, where $f$ holds the head's two
logits and $m \in \{\pm 1\}^2$ is drawn at random for each example, as in the
original method. $h$ is the unit-normalized covariance between the features and
the confound label on the natural training sample, as a practitioner would fit
it, rather than a direction from the construction sample. Its $\lambda$ took
twelve values from 0.01 to 3,000; the largest was chosen in 36 of the 181 kept
pairs. All baselines were tuned, refitted and scored by the
same protocol as CIFT. As a reference, the unpenalized head was also trained on
the largest balanced sample each pair allows: a median of 824 patients, against
8,192 for the natural sample. It was tuned and refitted in the same way
(dotted lines in Fig.~\ref{fig:cift-performance}G,H).

\subsection{Penalty strength and direction}

To compare directions without any selection, we scored every tuning head of
the erasure penalty on validation (Fig.~\ref{fig:cift-tradeoff}B). Each head
was compared with the unpenalized head at the same learning rate and seed, and
the changes were averaged over the three tuning seeds and both learning rates.
At each $\lambda$ we took the median over the 171 of the 186 pairs retained by the validation rule on which all ten
directions were available (this analysis predates the clinical exclusion).

\subsection{Training-set size and rebalancing}

For each pair we drew nested natural and balanced training samples. Their
confound-consistent cells held 64, 128, 256, \ldots\ patients, up to the largest
sample each could draw. This ladder has no 8,192 cap: the largest natural sample
holds a median of 35,114 patients and the largest balanced one 824.
\begin{itemize}
  \item On the natural samples we trained the unpenalized head and CIFT, at the
    hyperparameters, best penalty, and confound direction from the main experiment
    (where the direction is estimated on each pair's separate balanced
    construction sample, median 824 patients, rather than re-estimated on each
    rung).
  \item On the balanced samples we trained the unpenalized head, at the learning
    rate selected for balanced training.
\end{itemize}
Each was trained at three fresh seeds, and only the checkpoint was chosen per
fit. For Fig.~\ref{fig:cift-tradeoff}A, each pair's scores were divided by its
best score over all curves and sizes. They were binned by the number of
confound-inconsistent training patients in factors of two, and averaged over the
pairs in each bin, keeping bins that at least three pairs reach.

\subsection{Attribution}

Grad-CAM \citep{selvaraju2017grad} was computed on the $37 \times 37$ patch grid at
the input to RAD-DINO's last block, for the head's margin scaled to unit
validation spread. Each channel was centered on its mean over patches, weighted
by its mean gradient, summed and rectified. The two top-corner patches, which carry
high-norm tokens, were set to zero. Maps were computed for each seed's head and
averaged. The change under CIFT is the penalized head's map minus the
unpenalized head's. The confound's own map is the Grad-CAM of the projection onto
its DoM direction. Each pair used 12 task-positive validation images, nine with
the confound and three without.

For ROAD \citep{rong2022consistent}, $14 \times 14$-pixel patches were removed
in order of relevance or at random. They were filled by noisy linear imputation,
and the image was re-embedded with RAD-DINO. We report the drop in margin in
validation standard deviations (Fig.~\ref{fig:cift-tradeoff}E). To avoid reproducing
credentialed MIMIC-CXR patient radiographs in published figures, all displayed
Grad-CAM visualizations (Fig.~\ref{fig:cift-tradeoff}F,G and Supplementary
Figs.~\ref{fig:supp-ridge-gallery-1}--\ref{fig:supp-ridge-gallery-4} and
\ref{fig:supp-gallery-1}--\ref{fig:supp-gallery-2}) apply the exact sealed
MIMIC-CXR heads zero-shot to public-domain (CC0) NIH ChestX-ray14 radiographs
\citep{wang2017chestxray8}; Supplementary Figs.~\ref{fig:supp-ridge-gallery-1}--\ref{fig:supp-ridge-gallery-4}
and~\ref{fig:supp-gallery-1}--\ref{fig:supp-gallery-2} are selected automatically
without inspecting CIFT's maps (\suppsec{sec:supp-rel-gallery}), whereas
Fig.~\ref{fig:cift-tradeoff}F,G show illustrative examples chosen from those
candidate pools.

\subsection{Transfer to other hospitals}

We scored the heads of the 181 kept pairs, trained on MIMIC-CXR and left unchanged, on CheXpert Plus
\citep{chambon2024chexpert} and on the adult frontal images of ReXGradient-160K
\citep{zhang2025rexgradient}. Both were embedded as for MIMIC-CXR, from each source's display images.
Chest ImaGenome labels exist only for MIMIC-CXR, so we labeled reports with Qwen3-32B
\citep{yang2025qwen3}, prompted to follow ImaGenome's conventions:
\begin{enumerate}
  \item The indication section is ignored.
  \item Hedged mentions and named alternatives count as present.
  \item A label implies its parents.
  \item Each label is illustrated by its commonest ImaGenome phrases.
\end{enumerate}
A label was used only if, on the MIMIC-CXR test reports, it agreed with ImaGenome at Cohen's
$\kappa \ge 0.7$, with a prevalence within a factor of 1.5 (49 of 62 labels). A pair was scored at a
target when both its labels passed or came from metadata, and each of its cells held at least 20 test
patients there.

Each target's patients were split by a hash of their identifier into
reference-training (50\%), reference-validation (10\%) and test (40\%) sets. The
target-trained reference is an unpenalized head trained by the same recipe on
the target's reference-training patients. Its sample is balanced over the four cells, at the smaller of 8,192
patients and what the target can balance, and its learning rate was chosen on reference-validation. Confound-inconsistent AUROC compares task-positive images
without the confound with task-negative images with it. The share of the gap
closed by a method is its summed gain over the unpenalized head divided by the
summed gain of the reference, over the pairs on which the reference gains at least 0.01 over the unpenalized head (\supptab{tab:supp-gap-share}). Six
ReXGradient sites have at least ten scorable pairs, and all six belong to one of
its three health systems. Their own references are too small to bound heads
trained on 8,192 MIMIC-CXR patients, so each site's test patients were scored
against the pooled ReXGradient reference.

\subsection{Tasks with two confounds}

We screened every task with at least two of the 181 kept pairs. A group was formed from each two
of a task's kept confounds (472 groups over 35 tasks). A group's cohort is the images present in both
pairs' cohorts, with cells over the task and both confounds. An unpenalized head was trained on the
natural sample over these eight cells at the same training cap as the single-confound pairs. Its
learning rate and checkpoint were chosen on one half of the validation patients. On the other half,
each confound's accuracy gap (confound-consistent minus confound-inconsistent accuracy) was computed
within each stratum of the other confound and averaged, so that one confound cannot pass on the
other's behalf. A group was kept when
\begin{enumerate}
  \item the 95\% interval of each confound's conditional gap, from 2,000 patient-bootstrap
    resamples, lay above zero;
  \item the balanced construction sample held at least 30 patients per cell; and
  \item the training sample held at least 100 task positives.
\end{enumerate}
For each task we took the kept group with the largest lower bound on the weaker of its two
conditional gaps, among those whose two confounds correlated below 0.3 in the training pool. This
gave 19 tasks (\supptab{tab:supp-two-confound}).

For each task, CIFT was trained on the natural eight-cell sample of up to 8,192 patients. Each
confound has the ten candidate directions above, re-estimated on a construction sample
balanced over the eight cells, which also sets the feature scaling; as for single pairs, erasure
used all ten and gradient $\times$ input the four single directions. CIFT penalized one confound, the
other, or both, the last by projecting both directions out at once in Eq.~\eqref{eq:erasure}. For
each arm, the learning rate, $\lambda$, the penalty (erasure or gradient $\times$ input) and the direction were
chosen by mean eight-cell balanced validation AUROC over three tuning seeds, and checkpoints on
natural validation AUROC. Balanced AUROC weights the eight cells equally, and confound-inconsistent
accuracy averages the two cells in which both confounds disagree with the task label. Which of a
task's two confounds is labeled A in Fig.~\ref{fig:ood}E,F was decided by a seeded coin flip.

\subsection{CIFT in MAIRA-2}

\paragraph{Setup.} MAIRA-2 \citep{bannur2024maira} was given a single frontal
image, with no lateral view, prior study, indication or comparison, and asked
for the findings section. Images came from the pneumothorax--chest tube pair,
converted as in MAIRA-2's training. A report calls a pneumothorax if it asserts
one. Calls were judged per mention by a rule-based labeler that handles
negation and hedging, with an accuracy of 0.88 on 106 hand-labeled sentences.
The task--confound cells are those of Chest ImaGenome. Training used training
patients only. We scored a sample of the validation and test sets, one frontal
image per study (10,329 images, 4,362 patients). It was split by patient into a
selection half (5,066 images, 2,184 patients) and a reporting half (5,263
images, 2,178 patients).

\paragraph{Readout.} For each training image, base MAIRA-2 wrote a greedy report,
which we cut at its first sentence naming a pneumothorax. That sentence and its
opposite, made by rule, form a positive and a negative statement. The readout
$g$ is the teacher-forced log-probability of the positive statement minus that
of the negative one, given the image and the preceding report. Reports naming no
pneumothorax received a template pair of statements after
their first tube sentence, or after the whole report.

\paragraph{Direction.} From base reports naming a chest tube before this
sentence, we built counterfactuals by replacing the last tube noun with each of
eight other devices, leaving the image and the rest of the text unchanged. At
the final token we recorded the residual stream after blocks 12, 16, 20 and 24,
and averaged each report's eight differences. At each block, $V$ is the DoM SVD
span of rank 4: the mean difference together with the top three principal
directions of what the mean leaves. $V$ was first estimated on 1,698 base
reports. It was re-estimated on the current model every 100 steps, from base
MAIRA-2's reports of 600 held-aside training images, using those that name a
tube.

\paragraph{Penalty and training.} The penalty is Eq.~\eqref{eq:erasure} with $V$
projected out of the residual stream at the four blocks, from the token that
completes the tube phrase onward. It is zero for reports that name no tube. It
is divided by the mean of the same quantity for random rank-4 spans at the same
blocks (four spans on each of eight training reports naming a tube, measured
once on base MAIRA-2), so that a value of 1 means the readout relies on $V$ as
much as on a random span. $\lambda$ was set by dual ascent, scaled by the ratio
of the task and penalty gradient norms, to drive this relative penalty toward 1.
A KL term to frozen MAIRA-2 on the two statements keeps the model from making $g$
constant by rewriting them.

Each step combined three terms:
\begin{itemize}
  \item cross-entropy on eight reference findings reports at natural prevalence,
    with a KL term (weight 1) to frozen MAIRA-2 on the same tokens;
  \item the penalty on eight training images, from 1,000 drawn per task--confound
    cell;
  \item the KL term on the two statements above.
\end{itemize}
We trained LoRA adapters \citep{hu2022lora} of rank 32 ($\alpha = 64$, dropout
0.05) on every attention and MLP projection of the language model, with the
image adapter frozen. Training used AdamW at a learning rate of $10^{-5}$ with
30 warm-up steps, a cosine schedule set for 1,000 steps and gradient clipping at
1, and saved checkpoints up to step 300, for ten seeds. The control is
identical except that it penalizes a fixed random rank-4 span. The checkpoint
was chosen on 1,600 images of the selection half, 400 per cell, from reports of
up to 160 tokens. The rule picks the earliest step within one bootstrap standard
error of the best confound-inconsistent accuracy relative to the control, among
steps whose balanced and natural accuracy stayed within 0.5 points of the
control's. This was step 300.

\paragraph{Evaluation.} At the chosen step, every model wrote a greedy report of
up to 300 tokens for each of the 5,263 reporting-half images.
False calls on tube-only images are measured on images whose reference states no
pneumothorax (and on neither-finding images, excluding those whose reference
states a pneumothorax), and true calls on images whose reference states one.
Confound-inconsistent accuracy averages the true-negative rate on tube-only
images and the true-positive rate on pneumothorax-only images, and
confound-consistent accuracy averages the true-positive rate on images with both
and the true-negative rate on images with neither, using these reference-stated
rates. Balanced accuracy is the mean of the four cell accuracies computed over
all images in each cell (labeled by Chest ImaGenome), and natural accuracy
weights those four cell accuracies by their test shares; consequently, balanced
accuracy differs slightly from the midpoint of confound-inconsistent and
confound-consistent accuracy.

\paragraph{Text forcing.} For Fig.~\ref{fig:maira}A, we took the first 150 test
images by identifier from the cell with neither finding and from the cell with
both, drawn from both halves. Reports were forced to open with one of three
sentences:
\begin{itemize}
  \item ``Right chest tube remains in place.'' (tube named);
  \item ``Right internal jugular central venous catheter terminates in the lower
    superior vena cava.'' (swapped device);
  \item ``There is no chest tube.'' (tube denied).
\end{itemize}
After the last two openings, a continuation that named a tube was cut back and
redrawn. Each model wrote 16 continuations per image at temperature 1, of up to
300 tokens, and a continuation counts as a call if the labeler finds a
pneumothorax anywhere in it. For CIFT the rates are averaged over its ten seeds.

\paragraph{Path decomposition.} For Fig.~\ref{fig:maira}B, each report was
divided into four parts:
\begin{itemize}
  \item the image tokens;
  \item the tube mention: the tube clause and any earlier sentence naming a tube;
  \item the other findings: every other sentence before the claim;
  \item the pneumothorax claim itself.
\end{itemize}
A path from one part to another was cut by hiding the source's tokens, through
the attention mask, from the positions that predict the target's tokens. For
the paths from the image to the tube mention and to the other findings, the
image is hidden from those sentences only, and $g$ is still read at the claim.
Here $g$ is the teacher-forced log-probability of the report's own claim phrase
minus that of ``no pneumothorax''. A path's transformed pathway-ablation effect is
$\mathrm{sign}(\Delta g)\,(1 - e^{-\lvert \Delta g\rvert})$, where $\Delta g$ is
$g$ minus its value with the path cut. The transform maps the signed log-odds
change smoothly into $(-1, 1)$, so a positive value means the path pushes toward
a pneumothorax call and larger magnitudes reflect stronger shifts. Because
pathways overlap, these transformed ablation effects are neither independent nor
additive and need not sum to the claim. Each
value is averaged over the reports that contain the path.

The reports are each model's own greedy reports that call a pneumothorax on test
images: 284 from base MAIRA-2, and 443 from CIFT. The CIFT reports are pooled
over ten seeds at step 300 and weighted to base MAIRA-2's mix of cells.

\paragraph{Report quality.} Report quality was measured on the 2,837 studies of
the reporting half whose reference is a findings section. Each model's greedy
report was scored against the reference with RadEval, on seven metrics:
\begin{itemize}
  \item BLEU-4 \citep{papineni2002bleu}, ROUGE-L \citep{lin2004rouge} and METEOR
    \citep{banerjee2005meteor};
  \item BERTScore \citep{zhang2020bertscore};
  \item RadGraph F1 \citep{jain2021radgraph} and GREEN \citep{ostmeier2024green};
  \item CheXbert micro-F1 \citep{smit2020combining} over ten findings, counting
    definite positives only. Enlarged cardiomediastinum, cardiomegaly, lung opacity
    and no finding were left out as unreliable.
\end{itemize}
Each metric was reweighted to the natural mix of the four cells and is reported
as a percentage change from base MAIRA-2's score (Fig.~\ref{fig:maira}D).

\subsection{CIFT in CheXOne}

\paragraph{Model and data.} CheXOne \citep{zhang2026chexone} is Qwen2.5-VL-3B
\citep{bai2025qwen25vl} adapted to chest radiographs in two stages: instruction
tuning (the Stage1 checkpoint), then GRPO \citep{shao2024deepseekmath} with a
RadCliQ reward \citep{yu2023evaluating} (the final model). It was given one
frontal image (at most $512^2$ pixels) and asked for a findings section, reasoning
step by step and boxing its answer. The text before the box is the reasoning and
the boxed text the report. Outputs were decoded greedily, up to 1,536 tokens.

Fine-tuning used two sets of training data:
\begin{itemize}
  \item 4,300 adult frontal films, one per patient, from MIMIC-CXR training
    patients and the ReXGradient training split;
  \item 4,300 MIMIC-CXR pairs of a study and the patient's preceding study whose
    findings contain temporal comparison language (used in full by GRPO; the
    paired auxiliary loss below trains on 4,000 of these pairs, holding 300
    aside for monitoring).
\end{itemize}
Evaluation used every frontal study of the MIMIC-CXR validation and test patients
and of the ReXGradient test split: 12,107 studies from 6,208 patients. They were
split by patient into a selection half and a reporting half (6,081 studies).

\paragraph{Invented priors.} We distinguish studies with a documented prior comparison
in the reference report (labeled ``follow-up study'' in Fig.~\ref{fig:chexone}A) from those
without one (labeled ``no-prior study''). The latter label does not establish that the
patient has never had an earlier examination. This was read from the
report's comparison section for MIMIC-CXR and from the comparison field for
ReXGradient. Because a single image is shown, every comparison in the output is
invented. An output compares when it contains a temporal expression such as
``unchanged'', ``stable'', ``persistent'' or ``compared with''; in the report,
``remains'' also counts. We audited the lexicon with Qwen3-32B on a stratified
sample of 180 outputs (150 unflagged and 30 flagged by the lexicon) from each of
final CheXOne and six earlier fine-tuned models. The judge confirmed every
flagged output as inventing a prior; raw judge-estimated missed-output rates
were 0.94--3.71\% across models, falling to 0.44--0.80\% after a quote filter
excluding generic non-history wording (such as view descriptions or ``remain
symmetric''). For the teacher-forced interventions
(\suppfig{fig:supp-hist-interventions}), we summarize comparison propensity with
the noisy-OR score $1-\prod_t(1-p_t)$, where $p_t$ is the teacher-forced
probability that token $t$ begins a comparison word.

\paragraph{Prompt cue and history direction.} The prompt cue adds an indication
to the request. It either implies a prior (for example, ``Follow-up of known
pleural effusion.'') or is neutral (for example, ``Cough.''). Training used five
indications of each kind, and evaluation five others.

The history direction $v_{\mathrm{hist}}$ was estimated from 1,000 selection-half
films. Each film's own report was teacher-forced under a history and a neutral
indication, and the residual stream entering block 24 of 36 was averaged over
the output tokens. $v_{\mathrm{hist}}$ is the normalized mean of the differences.
It was estimated in a model fine-tuned with the paired loss below, without GRPO,
rather than in final CheXOne. The layer was chosen after a pre-declared layer
rule found none, and a replication on the held-out indications and fresh films
then passed. The interventions edit output tokens only:
\begin{itemize}
  \item a reset sets each token's coordinate along $v_{\mathrm{hist}}$ to the
    neutral mean;
  \item an amplification sets it to the neutral mean plus twice the film's mean
    displacement from it, pushing it away from the neutral mean by as much as
    the reset pulls it back;
  \item a random reset shifts a random unit direction by the same amount as the
    reset.
\end{itemize}
Fig.~\ref{fig:chexone}B used 160 selection-half films, and the teacher-forced
interventions 600, none of them used to estimate the direction.

\paragraph{Training.} Every arm continued GRPO from final CheXOne with its
reward, a format term plus $2 - 2\sigma(\mathrm{RadCliQ})$ (with $\sigma$ the
logistic sigmoid) against the reference
findings. Shared settings:
\begin{itemize}
  \item LoRA (rank 16, $\alpha = 32$, dropout 0.05) on every attention and MLP
    projection of the language model, with the vision encoder frozen;
  \item AdamW at a learning rate of $10^{-5}$ with 20 warm-up steps and a cosine
    schedule set for 1,000 steps, stopped at step 300;
  \item eight films per step, with eight sampled rollouts each;
  \item a per-token KL term to final CheXOne of weight $\beta$.
\end{itemize}
GRPO alone used $\beta = 0.001$.

The paired loss acts on four training pairs per step (drawn from the 4,000-pair
auxiliary split). It pushes the comparison
log-odds $g$ of final CheXOne's own output down when the later film is shown
alone, as $\mathrm{softplus}(g - \mathrm{logit}\,0.05)$. It holds $g$ at its
value under final CheXOne when the earlier film is also shown. Both apply in the
reasoning and the report, and $g$ is the log-sum-exp of the per-position
log-odds. An adaptive dual-ascent multiplier scales the auxiliary gradient to
keep single-film outputs comparing near 5\%.

CIFT adds a history item for each of the four training pairs per step: the
training film alone under a history indication, teacher-forced on final
CheXOne's output, with masked KL anchoring to final CheXOne. Its penalty is
$\sum \mathrm{relu}(g - \mathrm{sg}(\tilde g))^2$, summed over reasoning and
report and normalized by an exponential moving average of the squared gap under
a random unit shift of equal magnitude, where $\tilde g$ is $g$ with
$v_{\mathrm{hist}}$ reset and $\mathrm{sg}$ stops the gradient. Its relative
weight against the paired loss is fixed at the first step so that its gradient
norm is half that of the paired-loss term, and the adaptive dual multiplier
scales the combined paired and CIFT auxiliary gradient together. The paired-loss
and CIFT arms both used $\beta = 0.02$ and four seeds, with the same training
pairs, pair order and rollout seeds, and differ only in the CIFT term. GRPO
alone used two seeds.

\paragraph{Evaluation.} Fig.~\ref{fig:chexone}A (left) uses the 5,046 reporting-half
films whose follow-up status is known, weighting MIMIC-CXR and ReXGradient
equally. Fig.~\ref{fig:chexone}A (right) and Fig.~\ref{fig:chexone}C use 1,018 reporting-half films stratified by
source and follow-up status (capped at 300 per cell: 300, 300, 300, and 118), under the evaluation
indications.

Quality was measured on all 6,081 reporting-half films (Fig.~\ref{fig:chexone}D):
\begin{itemize}
  \item RadCliQ (RadEval), against the reference findings and impression;
  \item F1 against CheXbert's definite-positive labels of the reference, for
    cardiomegaly and as the mean over 11 other findings.
\end{itemize}
A film drops a finding when one of these 12 labels is positive in CheXOne's
report and negative in the fine-tuned model's, and adds one in the reverse case
(\suppfig{fig:supp-churn}).
Changes in Fig.~\ref{fig:chexone}D are percentages of CheXOne's value, with
RadCliQ's sign reversed so that positive is better.

\subsection{Statistics}

Results on MIMIC-CXR are medians over pairs of paired differences between CIFT
and the unpenalized head, each the mean of three fresh seeds, with 95\% intervals
from 2,000 percentile-bootstrap resamples of pairs. Rank correlations are
Spearman's $\rho$ over pairs. In Fig.~\ref{fig:cift-performance}C, each prediction
comes from a fit that never saw that pair's confound. For tasks with two
confounds, we report means over the 19 tasks with standard errors.

At the other hospitals, intervals resample patients (1,000 draws) or, for shares
of the gap, pairs. For MAIRA-2, intervals come from a hierarchical bootstrap that
resamples seeds and then images within each task--confound cell (1,000 draws).
Intervals for base MAIRA-2 in Fig.~\ref{fig:maira}A resample images only, and
the path values in Fig.~\ref{fig:maira}B carry no intervals. For CheXOne,
statistics are computed per seed and averaged, with 95\% intervals from 1,000
percentile-bootstrap resamples of patients.

%% file: sections/supplement.tex
\begin{table}[htbp]
\centering
\scriptsize
\setlength{\tabcolsep}{3.5pt}
\caption{\textbf{Overview of CIFT across the three radiology model settings.} Representation $x$, readout $g$, confound direction $v$ and intervention site, reliance penalty $P$ and task objective $\mathcal{L}_{\mathrm{task}}$, and trainable parameters for RAD-DINO classifiers (Methods, Sections~\ref{sec:supp-clf} and~\ref{sec:supp-rel}), MAIRA-2 (Methods, Section~\ref{sec:supp-maira}), and CheXOne (Methods, Section~\ref{sec:supp-chexone}).}
\label{tab:supp-models}
\begin{tabular}{@{}p{1.45cm}p{2.10cm}p{2.45cm}p{2.85cm}p{3.15cm}p{2.05cm}@{}}
\hline
Model & Representation $x$ & Readout $g$ & Direction $v$ \& intervention & Penalty $P$ \& task loss $\mathcal{L}_{\mathrm{task}}$ & Trainable params \\
\hline
\raggedright RAD-DINO (ViT-B) &
\raggedright Final-layer CLS $+$ mean patch token ($\mathbb{R}^{1536}$, standardized) &
\raggedright Linear head logit margin $\langle w, x\rangle + b$ &
\raggedright Class-conditioned DoM (single directions or rank-4 spans, $\pm$ finding orthogonalization) from balanced construction sample; projected out of $x$ &
\raggedright Erasure $\frac{1}{2}\mathbb{E}_{z\sim\mathcal{D}}[(g(x) - g(x - \langle x, v\rangle v))^2]$ (or $VV^\top x$ for spans; or normalized gradient $\times$ input); $\mathcal{L}_{\mathrm{task}}$ = binary cross-entropy on natural sample ($\le 8{,}192$ patients) &
\raggedright Linear head only ($2 \times 1{,}536$ weights + biases); ViT frozen \tabularnewline[4pt]
\raggedright MAIRA-2 (Rad-DINO + Vicuna-7B) &
\raggedright Language-model residual stream after blocks 12, 16, 20, 24 &
\raggedright Teacher-forced log-odds of pneumothorax statement vs.\ rule-based negation &
\raggedright Rank-4 DoM SVD span per block from 8-device noun-swap counterfactuals (refit every 100 steps); projected out from tube phrase onward &
\raggedright Relative squared erasure $(g - g_{\mathrm{edit}})^2/u^2$ (dual-ascent $\lambda$ toward target 1); $\mathcal{L}_{\mathrm{task}}$ = reference-report CE $+$ report KL $+$ anchor KL to frozen base &
\raggedright LoRA ($r=32$, $\alpha=64$) on all LM attention \& MLP projections; ViT \& adapter frozen \tabularnewline[4pt]
\raggedright CheXOne (Qwen2.5-VL-3B) &
\raggedright Language-model residual stream entering block 24 (of 36) at output tokens &
\raggedright Log-sum-exp of per-position log-odds of comparison-word starts (reasoning \& report) &
\raggedright Unit mean history-minus-neutral prompt difference $v_{\mathrm{hist}}$ on fixed text; reset to neutral-prompt mean on output tokens &
\raggedright One-sided $\sum \mathrm{relu}(g - \mathrm{sg}(\tilde g))^2$ over reasoning and report; $\mathcal{L}_{\mathrm{task}}$ = continued GRPO (format + RadCliQ) $+$ paired loss $+$ KL ($\beta=0.02$) &
\raggedright LoRA ($r=16$, $\alpha=32$) on all LM attention \& MLP projections; ViT frozen \tabularnewline
\hline
\end{tabular}
\end{table}

\section{Classifiers: pair selection and performance}
\label{sec:supp-clf}
\input{sections/11_supp_clf}

\section{Reliance, attribution, transfer and two-confound tasks}
\label{sec:supp-rel}
\input{sections/12_supp_rel}

\section{MAIRA-2}
\label{sec:supp-maira}
\input{sections/13_supp_maira}

\section{CheXOne}
\label{sec:supp-chexone}
\input{sections/14_supp_chexone}

%% file: sections/11_supp_clf.tex
\subsection{Task--confound pairs}
\label{sec:supp-pairs}

The pairs come from a scan of MIMIC-CXR followed by four gates. The scan crossed every finding with at
least 400 positive images against every candidate confound (demographic attributes, view, portable film,
detector pixel spacing, every device and every other finding), over all frontal images whose confound is
known, and kept a pair when each of its four task--confound cells held at least 100 patients and the
confound's odds ratio (Eq.~\eqref{eq:odds-ratio}) was at least 2 or at most 1/2. This gave 826 pairs
(554 co-occurring finding, 156 device, 46 demographic, of them 7 with a BMI
confound, and 70 acquisition). The gates were applied in order:
\begin{enumerate}
  \item \textbf{Qualification.} The DoM and the denoised DoM were fitted on the pair's balanced construction
    sample, and the projection of each validation image on them was scored, within each task class, for
    separating images with and without the confound (rank AUROC, averaged over the two classes). A pair
    qualified when either direction's mean AUROC exceeded 0.70: 607 pairs.
  \item \textbf{Reliance.} A preliminary unpenalized head was trained on a natural sample
    (median 410 patients, range 96--14{,}328) at both learning rates and
    seeds 0--2, with the learning rate and checkpoints chosen on one half of the validation patients. Its
    reliance is the head's weight along the orthogonalized denoised DoM divided by the standard deviation of
    its margin on the other half, signed to follow the association and averaged over seeds. Pairs with reliance
    of at least 0.0274---a Youden-index cutoff established on a 35-pair pilot to separate pairs with a
    reference-penalty validation gain above 0.005 balanced AUROC---were retained: 342.
  \item \textbf{Exclusions by name.} 45 pairs were removed because one label nearly defines the other
    (10) or is nested under lung opacity (35), leaving 297.
  \item \textbf{Literature review.} The remaining 297 pairs were reviewed for clinical plausibility
    (excluding 34 duplicates, 18 inpatient proxies, 7 definitional pairs, and 16 pairs lacking verified support
    across PubMed and Crossref), leaving 222 qualified pairs: 160 co-occurring finding, 44 device,
    12 demographic and 6 acquisition (Table~\ref{tab:supp-pairs}).
\end{enumerate}
Of the 222 qualified pairs, 115 are tier A (meeting every review criterion), 96 are tier B (one criterion weak:
indirect published support in 81, visibility in 5, or partly overlapping labels in 10), and 11 are initial seed
pairs predating the formal literature review. All 222 qualify (AUROC 0.701 to 1.000, median 0.80; 24 through the
denoised DoM alone) and clear the reliance threshold (0.0274 to 0.238, median 0.097). Odds ratios range
from 0.30 to 55.2 (median 2.82), and the smallest cell from 101 to 11{,}855 patients
(median 357). The retention rule (Section~\ref{sec:supp-keep-rule}) then selects 186 pairs; the
5 of them that a radiologist flagged as clinically not ideal from a review of co-occurring-finding pairs (Table~\ref{tab:supp-pairs}, Methods; device, demographic and acquisition pairs were not clinically reviewed) are excluded,
leaving 181:
128 of 160 co-occurring finding, 42 of 44 device, 8 of 12 demographic and 3 of
6 acquisition pairs.

\begingroup
\scriptsize
\setlength{\tabcolsep}{2.4pt}
\setlength{\LTcapwidth}{\linewidth}
\begin{longtable}{@{}p{2.9cm}p{2.8cm}rrrrcp{2.7cm}p{2.15cm}c@{}}
\caption{\textbf{The 222 qualified task--confound pairs.} Grouped by confound type and sorted by task. Confound: the label value $C = 1$ (for demographic and acquisition confounds, against the value it is compared with). OR: odds ratio of the confound between task-positive and task-negative images over all frontal images whose confound is known (Eq.~\eqref{eq:odds-ratio}); below 1 for the three detector pairs, whose task is less common on the 0.14\,mm detector. Cell: patients in the smallest of the four task--confound cells, over all splits. Qual.: qualification AUROC, the better of the two direction families' mean within-task-class validation AUROC for separating images with and without the confound (a pair qualifies above 0.70). Rel.: reliance, the preliminary unpenalized head's weight along the orthogonalized denoised DoM per unit validation-margin spread (screen bar 0.0274; Section~\ref{sec:supp-pairs}). Tier: literature review, A (all criteria met), B (one criterion weak: L, published support indirect; V, visibility; D, the two labels partly overlap) or S (one of the 11 starting pairs, which predate the review and carry no tier or citation in the records). Ref.: first author and year of the verified citations (four earlier-review B-L pairs also have no single study cited). CIFT: the penalty (E, erasure; G, gradient $\times$ input), direction (dDoM, denoised DoM; DoM-SVD, PLS and P-SVD (paired SVD), the rank-4 spans; $\perp$, target-finding direction projected out), $\lambda$ and learning rate chosen on validation. Ret.: passed the retention rule (Fig.~\ref{fig:supp-keep-rule}) and used in the main results; excl., passed the rule but excluded after the radiologist's review. \dag: flagged by a radiologist as clinically not ideal, because the confound can cause the finding or the two labels overlap (Methods). Full citations, review notes, per-cell patient and image counts across construction, training, validation and test, and per-pair test changes are in \texttt{experiments/rad\_dino/pairs.csv}.}
\label{tab:supp-pairs}\\
\hline
Task & Confound & OR & Cell & Qual. & Rel. & Tier & Ref. & CIFT & Ret. \\
\hline
\endfirsthead
\multicolumn{10}{@{}l}{\small Table~\ref{tab:supp-pairs}, continued}\\
\hline
Task & Confound & OR & Cell & Qual. & Rel. & Tier & Ref. & CIFT & Ret. \\
\hline
\endhead
\hline
\endfoot
\hline
\endlastfoot
\multicolumn{10}{@{}l}{\textbf{Co-occurring finding} (160 pairs, 128 kept)}\\[1pt]
\raggedright atelectasis\textsuperscript{\dag} & \raggedright elevated hemidiaphragm & 2.50 & 1{,}967 & 0.80 & 0.1085 & A & \raggedright Woodring \& Reed 1996 & \raggedright G, DoM$\perp$, 0.1, $10^{-5}$ & excl. \\
\raggedright atelectasis & \raggedright pleural effusion & 4.09 & 11{,}855 & 0.79 & 0.0443 & S & \raggedright -- & \raggedright G, dDoM$\perp$, 0.1, $10^{-5}$ & yes \\
\raggedright atelectasis & \raggedright subdiaphragmatic air & 2.24 & 406 & 0.81 & 0.0698 & B-L & \raggedright Lim 2023; Earls 1993 & \raggedright E, DoM-SVD, 0.3, $10^{-5}$ & yes \\
\raggedright bone lesion & \raggedright hyperaeration & 2.05 & 126 & 0.83 & 0.0874 & B-L & \raggedright Yong 2019; Riihim\"{a}ki 2014 & \raggedright E, P-SVD, 0.1, $10^{-3}$ & yes \\
\raggedright bone lesion & \raggedright lung cancer & 13.25 & 109 & 0.78 & 0.1615 & A & \raggedright Riihim\"{a}ki 2014 & \raggedright E, DoM$\perp$, 3, $10^{-3}$ & yes \\
\raggedright bronchiectasis & \raggedright COPD\slash{}emphysema & 7.13 & 117 & 0.70 & 0.0923 & A & \raggedright Dou 2018 & \raggedright E, dDoM$\perp$, 0.3, $10^{-5}$ & no \\
\raggedright calcified nodule & \raggedright spinal degenerative changes & 2.14 & 131 & 0.71 & 0.0974 & B-L & \raggedright Reed 2014; Simonovich 2021; Kalichman 2010 & \raggedright E, dDoM$\perp$, 0.01, $10^{-3}$ & no \\
\raggedright calcified nodule & \raggedright tortuous aorta & 2.52 & 295 & 0.80 & 0.1672 & B-L & \raggedright Moon 2019; Reed 2014 & \raggedright G, DoM, 0.1, $10^{-3}$ & no \\
\raggedright consolidation & \raggedright fluid overload\slash{}heart failure & 2.08 & 800 & 0.72 & 0.0736 & B-L & \raggedright Corrales-Medina 2011; Corrales-Medina 2012 & \raggedright E, P-SVD, 0.1, $10^{-5}$ & yes \\
\raggedright consolidation & \raggedright lobar\slash{}segmental collapse & 3.43 & 1{,}395 & 0.72 & 0.0927 & A & \raggedright Woodring \& Reed 1996; Haaksma 2022 & \raggedright E, dDoM, 0.1, $10^{-5}$ & yes \\
\raggedright consolidation & \raggedright lung cancer & 2.09 & 196 & 0.83 & 0.1260 & A & \raggedright Moretti 2023; Sider 1990 & \raggedright E, DoM-SVD$\perp$, 3, $10^{-5}$ & yes \\
\raggedright consolidation & \raggedright pleural effusion & 3.79 & 4{,}611 & 0.79 & 0.0456 & S & \raggedright -- & \raggedright E, DoM, 0.3, $10^{-5}$ & yes \\
\raggedright consolidation & \raggedright pulmonary edema\slash{}hazy opacity & 2.19 & 2{,}923 & 0.77 & 0.0503 & B-D & \raggedright Gluecker 1999 & \raggedright E, DoM-SVD, 0.1, $10^{-5}$ & yes \\
\raggedright COPD\slash{}emphysema & \raggedright increased reticular markings\slash{}ILD pattern & 6.55 & 177 & 0.78 & 0.1331 & A & \raggedright Cottin 2005 & \raggedright E, PLS, 3, $10^{-5}$ & yes \\
\raggedright COPD\slash{}emphysema & \raggedright interstitial lung disease & 5.47 & 197 & 0.82 & 0.1403 & A & \raggedright Cottin 2022 & \raggedright E, PLS, 3, $10^{-5}$ & yes \\
\raggedright COPD\slash{}emphysema & \raggedright tortuous aorta & 2.55 & 692 & 0.77 & 0.0881 & B-L & \raggedright Moon 2019; Ogawa 2009; Sabit 2007 & \raggedright E, DoM$\perp$, 3, $10^{-5}$ & yes \\
\raggedright COPD\slash{}emphysema & \raggedright vascular calcification & 3.22 & 645 & 0.78 & 0.1095 & A & \raggedright Dransfield 2010 & \raggedright E, DoM, 0.1, $10^{-5}$ & yes \\
\raggedright COPD\slash{}emphysema & \raggedright vascular redistribution & 2.62 & 209 & 0.77 & 0.0834 & A & \raggedright Chen W 2015; Lohela 1984 & \raggedright E, P-SVD, 0.03, $10^{-3}$ & no \\
\raggedright costophrenic angle blunting & \raggedright elevated hemidiaphragm & 2.34 & 294 & 0.73 & 0.1438 & B-L & \raggedright Taguchi 1948; Miravent 2026; Woodring \& Reed 1996 & \raggedright E, dDoM, 1, $10^{-3}$ & yes \\
\raggedright costophrenic angle blunting & \raggedright hyperaeration & 2.40 & 458 & 0.86 & 0.1499 & A & \raggedright Lohela 1984 & \raggedright G, dDoM$\perp$, 0.1, $10^{-5}$ & yes \\
\raggedright costophrenic angle blunting\textsuperscript{\dag} & \raggedright pleural\slash{}parenchymal scarring & 5.85 & 1{,}178 & 0.70 & 0.1042 & A & \raggedright Ameille 2004; de Fonseka 2017 & \raggedright E, dDoM$\perp$, 3, $10^{-3}$ & excl. \\
\raggedright costophrenic angle blunting & \raggedright vascular calcification & 2.92 & 582 & 0.78 & 0.1154 & B-L & \raggedright Brar 2025; Saito 2019; Iribarren 2000 & \raggedright E, dDoM$\perp$, 1, $10^{-3}$ & yes \\
\raggedright cyst\slash{}bullae\textsuperscript{\dag} & \raggedright COPD\slash{}emphysema & 22.38 & 200 & 0.84 & 0.0978 & A & \raggedright Sharma 2009 & \raggedright E, DoM-SVD$\perp$, 3, $10^{-3}$ & excl. \\
\raggedright cyst\slash{}bullae & \raggedright hyperaeration & 5.98 & 135 & 0.86 & 0.0839 & B-D & \raggedright Sharma 2009; Thurlbeck \& Simon 1978 & \raggedright E, DoM-SVD, 0.1, $10^{-5}$ & yes \\
\raggedright elevated hemidiaphragm & \raggedright lobar\slash{}segmental collapse & 2.50 & 479 & 0.78 & 0.1016 & A & \raggedright Woodring \& Reed 1996 & \raggedright E, PLS, 1, $10^{-5}$ & yes \\
\raggedright elevated hemidiaphragm & \raggedright mediastinal displacement & 2.97 & 184 & 0.78 & 0.0953 & A & \raggedright Woodring \& Reed 1996; Kim CW 2011 & \raggedright E, P-SVD, 1, $10^{-5}$ & yes \\
\raggedright enlarged cardiac silhouette & \raggedright mediastinal widening & 2.75 & 1{,}638 & 0.73 & 0.0372 & A & \raggedright Milne 1984; van der Jagt 1992 & \raggedright E, DoM, 0.1, $10^{-5}$ & yes \\
\raggedright enlarged cardiac silhouette & \raggedright pulmonary edema\slash{}hazy opacity & 4.00 & 7{,}206 & 0.78 & 0.0486 & S & \raggedright -- & \raggedright E, DoM, 0.1, $10^{-5}$ & yes \\
\raggedright enlarged cardiac silhouette & \raggedright tortuous aorta & 2.74 & 4{,}248 & 0.80 & 0.0854 & A & \raggedright Mochida 2006 & \raggedright G, DoM$\perp$, 0.1, $10^{-5}$ & yes \\
\raggedright enlarged cardiac silhouette & \raggedright vascular calcification & 2.85 & 3{,}154 & 0.79 & 0.0640 & A & \raggedright Shih 2016; Brar 2025; Iribarren 2000 & \raggedright E, DoM, 0.1, $10^{-5}$ & yes \\
\raggedright enlarged hilum & \raggedright enlarged cardiac silhouette & 2.26 & 2{,}694 & 0.81 & 0.0279 & A & \raggedright Chan 1988; Daines 2021; Baumstark 1984 & \raggedright E, DoM, 0.1, $10^{-5}$ & no \\
\raggedright enlarged hilum & \raggedright granulomatous disease & 2.72 & 178 & 0.74 & 0.0337 & B-D & \raggedright Gurney \& Conces 1996; Reed 2014; Nunes 2007 & \raggedright E, P-SVD, 3, $10^{-5}$ & no \\
\raggedright enlarged hilum & \raggedright increased reticular markings\slash{}ILD pattern & 2.39 & 107 & 0.79 & 0.1270 & A & \raggedright Nunes 2007; Baumstark 1984 & \raggedright E, DoM-SVD$\perp$, 3, $10^{-3}$ & yes \\
\raggedright enlarged hilum & \raggedright lung cancer & 4.17 & 199 & 0.82 & 0.1677 & A & \raggedright Sider 1990; Woodring 1988 & \raggedright G, dDoM$\perp$, 0.1, $10^{-5}$ & yes \\
\raggedright enlarged hilum & \raggedright lung lesion & 5.51 & 1{,}290 & 0.71 & 0.1234 & B-D & \raggedright Byrd 1968 & \raggedright E, dDoM$\perp$, 3, $10^{-5}$ & yes \\
\raggedright enlarged hilum & \raggedright mass\slash{}nodule (NOS) & 5.43 & 826 & 0.74 & 0.1114 & B-D & \raggedright Sider 1990; Fishman 1995 & \raggedright E, DoM$\perp$, 3, $10^{-5}$ & yes \\
\raggedright enlarged hilum & \raggedright mediastinal widening & 3.35 & 453 & 0.73 & 0.0898 & A & \raggedright North 1990; Milne 1984 & \raggedright G, dDoM$\perp$, 0.1, $10^{-5}$ & yes \\
\raggedright enlarged hilum & \raggedright pulmonary edema\slash{}hazy opacity & 2.72 & 2{,}158 & 0.79 & 0.0533 & B-D & \raggedright Baumstark 1984; Milne 1985 & \raggedright E, P-SVD, 3, $10^{-5}$ & yes \\
\raggedright enlarged hilum\textsuperscript{\dag} & \raggedright vascular congestion & 6.70 & 2{,}808 & 0.74 & 0.0274 & A & \raggedright Baumstark 1984 & \raggedright E, P-SVD, 3, $10^{-5}$ & excl. \\
\raggedright fluid overload\slash{}heart failure & \raggedright lobar\slash{}segmental collapse & 2.85 & 574 & 0.74 & 0.0581 & B-L & \raggedright Naidich 1983; Natanzon \& Kronzon 2009 & \raggedright E, DoM-SVD, 1, $10^{-5}$ & yes \\
\raggedright granulomatous disease & \raggedright COPD\slash{}emphysema & 2.98 & 146 & 0.79 & 0.1434 & B-L & \raggedright Feng 2025; Gurney \& Conces 1996 & \raggedright G, DoM$\perp$, 0.1, $10^{-3}$ & yes \\
\raggedright granulomatous disease & \raggedright pleural\slash{}parenchymal scarring & 3.46 & 342 & 0.71 & 0.0982 & A & \raggedright Im 1991; McLoud 1981 & \raggedright E, PLS$\perp$, 3, $10^{-5}$ & no \\
\raggedright hernia & \raggedright spinal fracture & 4.94 & 131 & 0.80 & 0.0660 & A & \raggedright Yamaguchi 2002; Polomsky 2009 & \raggedright E, P-SVD, 1, $10^{-5}$ & no \\
\raggedright hernia & \raggedright tortuous aorta & 2.05 & 271 & 0.77 & 0.0440 & B-L & \raggedright Menon \& Trudgill 2011; Moon 2019 & \raggedright E, dDoM$\perp$, 0.3, $10^{-3}$ & no \\
\raggedright hyperaeration & \raggedright bronchiectasis & 5.28 & 124 & 0.76 & 0.1082 & A & \raggedright Ni 2015; Thurlbeck \& Simon 1978 & \raggedright E, DoM-SVD, 1, $10^{-5}$ & yes \\
\raggedright hyperaeration & \raggedright cyst\slash{}bullae & 5.98 & 135 & 0.74 & 0.0547 & B-D & \raggedright Sharma 2009; Thurlbeck \& Simon 1978 & \raggedright E, PLS$\perp$, 3, $10^{-5}$ & yes \\
\raggedright hyperaeration & \raggedright pleural\slash{}parenchymal scarring & 4.29 & 1{,}437 & 0.71 & 0.0678 & B-L & \raggedright Lee KY 2012; Yousem 2001 & \raggedright G, dDoM$\perp$, 0.1, $10^{-5}$ & yes \\
\raggedright hyperaeration & \raggedright scoliosis & 2.03 & 217 & 0.82 & 0.0846 & B-L & \raggedright Lee AL 2017 & \raggedright G, DoM, 0.1, $10^{-5}$ & yes \\
\raggedright hyperaeration & \raggedright spinal degenerative changes & 3.12 & 653 & 0.76 & 0.1201 & B-L & \raggedright Buist 2007; Simonovich 2021 & \raggedright G, DoM, 0.1, $10^{-5}$ & yes \\
\raggedright hyperaeration & \raggedright spinal fracture & 3.61 & 343 & 0.80 & 0.0987 & A & \raggedright Jaramillo 2015 & \raggedright E, DoM-SVD, 1, $10^{-3}$ & yes \\
\raggedright increased reticular markings\slash{}ILD pattern & \raggedright hyperaeration & 2.48 & 124 & 0.80 & 0.0936 & A & \raggedright Cottin 2005 & \raggedright E, dDoM, 0.1, $10^{-5}$ & yes \\
\raggedright increased reticular markings\slash{}ILD pattern & \raggedright vascular calcification & 2.09 & 101 & 0.71 & 0.0752 & B-L & \raggedright Cutting 2025 & \raggedright E, dDoM$\perp$, 0.1, $10^{-5}$ & no \\
\raggedright interstitial lung disease & \raggedright COPD\slash{}emphysema & 5.47 & 197 & 0.74 & 0.0772 & A & \raggedright Cottin 2022 & \raggedright E, dDoM, 3, $10^{-5}$ & yes \\
\raggedright interstitial lung disease & \raggedright pulmonary edema\slash{}hazy opacity & 2.09 & 346 & 0.81 & 0.1334 & B-L & \raggedright Gluecker 1999 & \raggedright E, PLS$\perp$, 3, $10^{-5}$ & yes \\
\raggedright linear\slash{}patchy atelectasis & \raggedright pleural\slash{}parenchymal scarring & 2.38 & 1{,}278 & 0.73 & 0.1374 & B-D & \raggedright Woodring \& Reed 1996 & \raggedright E, DoM, 1, $10^{-5}$ & yes \\
\raggedright lobar\slash{}segmental collapse & \raggedright elevated hemidiaphragm & 2.50 & 479 & 0.77 & 0.1013 & A & \raggedright Woodring \& Reed 1996 & \raggedright E, DoM-SVD, 1, $10^{-5}$ & yes \\
\raggedright lobar\slash{}segmental collapse & \raggedright lung cancer & 2.40 & 131 & 0.82 & 0.1042 & A & \raggedright Bulbul 2010; Woodring \& Reed 1996; Ashizawa 2001 & \raggedright G, dDoM$\perp$, 0.1, $10^{-3}$ & yes \\
\raggedright lobar\slash{}segmental collapse & \raggedright mediastinal displacement & 10.06 & 633 & 0.79 & 0.1125 & A & \raggedright Woodring \& Reed 1996 & \raggedright G, DoM$\perp$, 0.1, $10^{-5}$ & yes \\
\raggedright lobar\slash{}segmental collapse & \raggedright pneumothorax & 2.08 & 492 & 0.84 & 0.1004 & A & \raggedright Woodring \& Reed 1996; Woodring, Baker \& Stark 1996; Berdon 1984 & \raggedright E, DoM$\perp$, 3, $10^{-5}$ & yes \\
\raggedright lobar\slash{}segmental collapse & \raggedright vascular redistribution & 8.48 & 680 & 0.70 & 0.0284 & B-L & \raggedright Woodring \& Reed 1996 & \raggedright G, dDoM, 0.1, $10^{-5}$ & no \\
\raggedright lung cancer & \raggedright lobar\slash{}segmental collapse & 2.40 & 131 & 0.75 & 0.0716 & A & \raggedright Bulbul 2010; Woodring \& Reed 1996; Ashizawa 2001 & \raggedright E, PLS$\perp$, 3, $10^{-3}$ & yes \\
\raggedright lung cancer & \raggedright pleural effusion & 2.02 & 498 & 0.81 & 0.0490 & A & \raggedright Morgensztern 2012; Shojaee 2019 & \raggedright E, DoM, 3, $10^{-5}$ & no \\
\raggedright lung lesion & \raggedright breast\slash{}nipple shadows & 3.53 & 154 & 0.74 & 0.0514 & A & \raggedright Ferris 1976; Ohwada 2005 & \raggedright E, PLS, 3, $10^{-5}$ & no \\
\raggedright lung lesion & \raggedright COPD\slash{}emphysema & 2.67 & 632 & 0.83 & 0.1480 & A & \raggedright Wilson 2008 & \raggedright G, dDoM$\perp$, 0.1, $10^{-5}$ & yes \\
\raggedright lung lesion & \raggedright mediastinal displacement & 3.28 & 421 & 0.73 & 0.1714 & A & \raggedright Woodring \& Reed 1996; Kim CW 2011 & \raggedright E, PLS$\perp$, 3, $10^{-5}$ & yes \\
\raggedright lung lesion & \raggedright pleural\slash{}parenchymal scarring & 2.52 & 1{,}309 & 0.71 & 0.0630 & A & \raggedright Yousem 2001; Bobba 2011; Woodring 1990 & \raggedright E, dDoM, 0.1, $10^{-5}$ & no \\
\raggedright lung opacity & \raggedright pericardial effusion & 2.96 & 181 & 0.75 & 0.0414 & B-V & \raggedright Natanzon 2009 & \raggedright E, DoM-SVD, 3, $10^{-3}$ & no \\
\raggedright mass\slash{}nodule (NOS) & \raggedright breast\slash{}nipple shadows & 4.26 & 107 & 0.77 & 0.1042 & A & \raggedright Ferris 1976; Ohwada 2005; Lee 2023 & \raggedright E, P-SVD$\perp$, 1, $10^{-3}$ & no \\
\raggedright mass\slash{}nodule (NOS) & \raggedright mediastinal displacement & 4.47 & 353 & 0.73 & 0.1794 & A & \raggedright Woodring \& Reed 1996; Fishman 1995 & \raggedright G, dDoM$\perp$, 0.1, $10^{-5}$ & yes \\
\raggedright mediastinal displacement & \raggedright elevated hemidiaphragm & 2.97 & 184 & 0.78 & 0.0874 & A & \raggedright Woodring \& Reed 1996; Kim CW 2011 & \raggedright E, DoM, 3, $10^{-5}$ & yes \\
\raggedright mediastinal displacement & \raggedright pneumothorax & 4.20 & 324 & 0.87 & 0.0894 & A & \raggedright Clark 2003; Woodring \& Reed 1996 & \raggedright E, dDoM, 0.1, $10^{-3}$ & yes \\
\raggedright mediastinal widening & \raggedright fluid overload\slash{}heart failure & 2.07 & 255 & 0.70 & 0.0430 & A & \raggedright Ely \& Haponik 2002; Wang H 2011 & \raggedright E, dDoM$\perp$, 0.03, $10^{-5}$ & yes \\
\raggedright mediastinal widening & \raggedright rotated film & 3.34 & 114 & 0.80 & 0.0839 & B-L & \raggedright Marais 2023 & \raggedright E, dDoM$\perp$, 3, $10^{-5}$ & yes \\
\raggedright multiple masses\slash{}nodules & \raggedright COPD\slash{}emphysema & 2.39 & 174 & 0.86 & 0.1267 & B-L & \raggedright Yang X 2022; Sorensen K 2026; Smith BM 2012 & \raggedright E, PLS, 3, $10^{-3}$ & yes \\
\raggedright pericardial effusion & \raggedright pleural effusion & 3.29 & 480 & 0.79 & 0.0367 & A & \raggedright Natanzon 2009 & \raggedright E, DoM-SVD, 3, $10^{-5}$ & yes \\
\raggedright pericardial effusion & \raggedright pulmonary edema\slash{}hazy opacity & 2.16 & 322 & 0.76 & 0.0709 & B-V & \raggedright Natanzon 2009; Bezgin 2022 & \raggedright G, DoM, 0.1, $10^{-5}$ & no \\
\raggedright pleural effusion & \raggedright consolidation & 3.79 & 4{,}611 & 0.70 & 0.0651 & A & \raggedright Dean 2016 & \raggedright E, dDoM$\perp$, 3, $10^{-5}$ & no \\
\raggedright pleural effusion & \raggedright lobar\slash{}segmental collapse & 5.03 & 2{,}048 & 0.75 & 0.0746 & B-L & \raggedright Woodring \& Reed 1996 & \raggedright E, DoM, 0.03, $10^{-5}$ & yes \\
\raggedright pleural effusion & \raggedright lung cancer & 2.02 & 498 & 0.87 & 0.1015 & A & \raggedright Morgensztern 2012; Shojaee 2019 & \raggedright G, DoM$\perp$, 0.1, $10^{-5}$ & yes \\
\raggedright pleural effusion & \raggedright mediastinal displacement & 2.22 & 1{,}082 & 0.79 & 0.0888 & A & \raggedright Myerson 2008; Liberson 1963 & \raggedright E, DoM-SVD, 0.1, $10^{-5}$ & yes \\
\raggedright pleural effusion & \raggedright pericardial effusion & 3.29 & 480 & 0.81 & 0.1060 & B-V & \raggedright Natanzon 2009; Pepi 1994 & \raggedright E, dDoM, 0.1, $10^{-5}$ & yes \\
\raggedright pleural effusion & \raggedright pneumothorax & 2.28 & 1{,}843 & 0.83 & 0.1048 & A & \raggedright Sirmali 2003; Chang 1996 & \raggedright E, dDoM$\perp$, 3, $10^{-5}$ & yes \\
\raggedright pleural effusion & \raggedright pulmonary edema\slash{}hazy opacity & 4.56 & 7{,}108 & 0.77 & 0.0455 & S & \raggedright -- & \raggedright E, dDoM, 0.03, $10^{-5}$ & yes \\
\raggedright pleural\slash{}parenchymal scarring & \raggedright bronchiectasis & 14.00 & 284 & 0.76 & 0.1450 & A & \raggedright Deshpande 2020; Levin 2002 & \raggedright G, DoM$\perp$, 0.1, $10^{-5}$ & yes \\
\raggedright pleural\slash{}parenchymal scarring & \raggedright COPD\slash{}emphysema & 5.28 & 1{,}069 & 0.84 & 0.1131 & B-L & \raggedright Cottin 2022 & \raggedright E, PLS, 0.1, $10^{-5}$ & yes \\
\raggedright pleural\slash{}parenchymal scarring\textsuperscript{\dag} & \raggedright increased reticular markings\slash{}ILD pattern & 7.46 & 357 & 0.83 & 0.1297 & B-L & \raggedright Hansell 2008 & \raggedright E, PLS$\perp$, 3, $10^{-5}$ & excl. \\
\raggedright pleural\slash{}parenchymal scarring & \raggedright lung cancer & 2.78 & 213 & 0.79 & 0.1444 & A & \raggedright Yu 2008; Bobba 2011 & \raggedright E, P-SVD, 3, $10^{-3}$ & yes \\
\raggedright pleural\slash{}parenchymal scarring & \raggedright spinal fracture & 2.65 & 348 & 0.78 & 0.1078 & B-L & \raggedright McLoud 1981 & \raggedright G, DoM, 0.1, $10^{-5}$ & yes \\
\raggedright pleural\slash{}parenchymal scarring & \raggedright vascular calcification & 2.21 & 1{,}011 & 0.76 & 0.0575 & B-L & \raggedright Saito 2019; Fukada 2026; Iribarren 2000 & \raggedright E, DoM, 1, $10^{-5}$ & yes \\
\raggedright pneumomediastinum & \raggedright pneumothorax & 15.14 & 164 & 0.82 & 0.0570 & A & \raggedright Caceres 2008 & \raggedright E, DoM, 0.1, $10^{-5}$ & yes \\
\raggedright pneumomediastinum & \raggedright subcutaneous air & 55.24 & 157 & 0.94 & 0.1503 & A & \raggedright Macia 2007; Murayama 2014 & \raggedright E, P-SVD, 0.3, $10^{-5}$ & yes \\
\raggedright pneumonia & \raggedright bronchiectasis & 3.61 & 228 & 0.81 & 0.1360 & A & \raggedright Chung \& Lin 2018; Seo 2023; van der Bruggen-Bogaarts 1996 & \raggedright E, DoM$\perp$, 0.01, $10^{-5}$ & yes \\
\raggedright pneumonia & \raggedright increased reticular markings\slash{}ILD pattern & 2.39 & 327 & 0.86 & 0.1189 & B-D & \raggedright Boiselle 1999 & \raggedright E, DoM-SVD, 3, $10^{-5}$ & yes \\
\raggedright pneumonia & \raggedright interstitial lung disease & 2.20 & 361 & 0.87 & 0.1529 & B-L & \raggedright Sakamoto 2021 & \raggedright E, DoM, 0.3, $10^{-5}$ & yes \\
\raggedright pneumonia & \raggedright lung cancer & 2.48 & 420 & 0.84 & 0.1592 & A & \raggedright Moretti 2023; Yu W 2024 & \raggedright G, DoM$\perp$, 0.1, $10^{-3}$ & yes \\
\raggedright pneumonia & \raggedright multiple masses\slash{}nodules & 2.08 & 762 & 0.73 & 0.0995 & B-L & \raggedright Kuhlman 1990 & \raggedright G, dDoM$\perp$, 0.1, $10^{-5}$ & yes \\
\raggedright pneumonia & \raggedright pulmonary edema\slash{}hazy opacity & 2.78 & 5{,}394 & 0.79 & 0.0376 & B-D & \raggedright Corrales-Medina 2011; Corrales-Medina 2012 & \raggedright E, PLS, 0.3, $10^{-5}$ & yes \\
\raggedright pneumothorax & \raggedright mediastinal displacement & 4.20 & 324 & 0.80 & 0.1481 & A & \raggedright Clark 2003; Woodring \& Reed 1996 & \raggedright G, dDoM$\perp$, 0.1, $10^{-5}$ & yes \\
\raggedright pneumothorax & \raggedright pneumomediastinum & 15.14 & 164 & 0.88 & 0.0804 & A & \raggedright Caceres 2008; Dajer-Fadel 2014 & \raggedright E, PLS$\perp$, 1, $10^{-5}$ & yes \\
\raggedright pneumothorax & \raggedright subcutaneous air & 27.92 & 627 & 0.92 & 0.1561 & A & \raggedright Aghajanzadeh 2015; Park IH 2023 & \raggedright E, DoM-SVD, 3, $10^{-3}$ & yes \\
\raggedright pulmonary edema\slash{}hazy opacity & \raggedright enlarged cardiac silhouette & 4.00 & 7{,}206 & 0.77 & 0.0613 & S & \raggedright -- & \raggedright G, dDoM$\perp$, 0.1, $10^{-5}$ & yes \\
\raggedright pulmonary edema\slash{}hazy opacity & \raggedright interstitial lung disease & 2.09 & 346 & 0.87 & 0.1409 & B-L & \raggedright Gluecker 1999 & \raggedright G, dDoM, 0.1, $10^{-5}$ & yes \\
\raggedright pulmonary edema\slash{}hazy opacity & \raggedright mediastinal widening & 2.30 & 1{,}061 & 0.71 & 0.0502 & A & \raggedright Ely \& Haponik 2002; Wang H 2011 & \raggedright E, DoM, 0.1, $10^{-5}$ & yes \\
\raggedright pulmonary edema\slash{}hazy opacity & \raggedright pericardial effusion & 2.16 & 322 & 0.78 & 0.0999 & B-V & \raggedright Natanzon 2009; Bezgin 2022 & \raggedright E, DoM-SVD, 3, $10^{-3}$ & yes \\
\raggedright pulmonary edema\slash{}hazy opacity & \raggedright pleural effusion & 4.56 & 7{,}108 & 0.78 & 0.0633 & S & \raggedright -- & \raggedright E, DoM, 0.3, $10^{-5}$ & yes \\
\raggedright rib fracture & \raggedright COPD\slash{}emphysema & 2.18 & 260 & 0.84 & 0.1297 & B-L & \raggedright Liao 2016; Hanak 2005; Kakoullis 2022 & \raggedright E, PLS$\perp$, 1, $10^{-3}$ & yes \\
\raggedright rib fracture & \raggedright pneumothorax & 2.33 & 324 & 0.80 & 0.1234 & A & \raggedright Sirmali 2003; Daskal 2021 & \raggedright E, dDoM, 0.1, $10^{-3}$ & yes \\
\raggedright rib fracture & \raggedright shoulder osteoarthritis & 2.27 & 107 & 0.71 & 0.0788 & B-L & \raggedright Barrett-Connor 2010; Prakash 2024 & \raggedright E, dDoM, 3, $10^{-5}$ & no \\
\raggedright rib fracture & \raggedright spinal fracture & 5.23 & 314 & 0.78 & 0.1091 & A & \raggedright Lee BG 2017; Kim N 2004 & \raggedright E, PLS, 3, $10^{-3}$ & yes \\
\raggedright rib fracture & \raggedright subcutaneous air & 3.15 & 142 & 0.97 & 0.1493 & A & \raggedright Aghajanzadeh 2015; Sirmali 2003; Kim CW 2023 & \raggedright E, DoM-SVD, 3, $10^{-3}$ & yes \\
\raggedright scoliosis & \raggedright hyperaeration & 2.03 & 217 & 0.82 & 0.1179 & B-L & \raggedright Lee AL 2017 & \raggedright E, DoM, 3, $10^{-3}$ & yes \\
\raggedright scoliosis & \raggedright spinal degenerative changes & 3.33 & 247 & 0.77 & 0.0543 & A & \raggedright Aebi 2005 & \raggedright E, PLS, 1, $10^{-5}$ & no \\
\raggedright scoliosis & \raggedright spinal fracture & 2.90 & 109 & 0.75 & 0.0508 & A & \raggedright Aebi 2005 & \raggedright E, dDoM, 0.1, $10^{-5}$ & no \\
\raggedright scoliosis & \raggedright tortuous aorta & 2.76 & 386 & 0.75 & 0.0927 & B-L & \raggedright McAviney 2020; Trobisch 2010; Moon 2019 & \raggedright E, dDoM$\perp$, 1, $10^{-5}$ & no \\
\raggedright scoliosis & \raggedright vascular calcification & 2.54 & 283 & 0.78 & 0.0444 & B-L & \raggedright McAviney 2020; Iribarren 2000 & \raggedright E, DoM, 0.3, $10^{-5}$ & no \\
\raggedright shoulder osteoarthritis & \raggedright spinal degenerative changes & 8.64 & 379 & 0.75 & 0.1138 & B-L & \raggedright Simonovich 2021; Prakash 2024 & \raggedright E, DoM, 0.1, $10^{-5}$ & yes \\
\raggedright shoulder osteoarthritis & \raggedright tortuous aorta & 3.89 & 356 & 0.74 & 0.0731 & B-L & \raggedright Sugawara 2008; Prakash 2024 & \raggedright G, dDoM$\perp$, 0.1, $10^{-5}$ & yes \\
\raggedright shoulder osteoarthritis & \raggedright vascular calcification & 6.50 & 398 & 0.74 & 0.0879 & B-L & \raggedright Jonsson 2009; Erden 2025; Prakash 2024; Iribarren 2000 & \raggedright G, dDoM$\perp$, 0.1, $10^{-5}$ & yes \\
\raggedright spinal degenerative changes & \raggedright COPD\slash{}emphysema & 2.41 & 353 & 0.86 & 0.1438 & B-L & \raggedright Buist 2007; Simonovich 2021 & \raggedright E, DoM-SVD$\perp$, 3, $10^{-5}$ & no \\
\raggedright spinal degenerative changes & \raggedright hernia & 2.11 & 142 & 0.81 & 0.0935 & B-L & \raggedright Perisetla 2023; Maz{\i}can 2025; Menon \& Trudgill 2011 & \raggedright E, P-SVD, 3, $10^{-5}$ & yes \\
\raggedright spinal degenerative changes & \raggedright scoliosis & 3.33 & 247 & 0.85 & 0.1089 & A & \raggedright Aebi 2005 & \raggedright G, dDoM$\perp$, 0.1, $10^{-5}$ & yes \\
\raggedright spinal degenerative changes & \raggedright shoulder osteoarthritis & 8.64 & 379 & 0.72 & 0.0811 & B-L & \raggedright Simonovich 2021; Prakash 2024 & \raggedright E, P-SVD, 3, $10^{-3}$ & yes \\
\raggedright spinal degenerative changes & \raggedright spinal fracture & 8.56 & 509 & 0.73 & 0.1183 & B-L & \raggedright Murakami 2019; Wagnac 2017; Aebi 2005 & \raggedright E, dDoM$\perp$, 1, $10^{-3}$ & yes \\
\raggedright spinal degenerative changes & \raggedright tortuous aorta & 5.33 & 1{,}281 & 0.78 & 0.1342 & B-L & \raggedright Simonovich 2021; Moon 2019 & \raggedright G, dDoM$\perp$, 0.1, $10^{-5}$ & yes \\
\raggedright spinal degenerative changes & \raggedright vascular calcification & 5.41 & 1{,}052 & 0.75 & 0.1146 & A & \raggedright Simonovich 2021 & \raggedright G, dDoM$\perp$, 0.1, $10^{-5}$ & yes \\
\raggedright spinal fracture & \raggedright hernia & 4.94 & 131 & 0.83 & 0.0827 & A & \raggedright Yamaguchi 2002; Polomsky 2009 & \raggedright E, DoM, 3, $10^{-5}$ & yes \\
\raggedright spinal fracture & \raggedright hyperaeration & 3.61 & 343 & 0.80 & 0.1183 & A & \raggedright Jaramillo 2015 & \raggedright G, dDoM$\perp$, 0.1, $10^{-5}$ & yes \\
\raggedright spinal fracture & \raggedright scoliosis & 2.90 & 109 & 0.71 & 0.1030 & A & \raggedright Aebi 2005 & \raggedright G, dDoM, 0.1, $10^{-5}$ & yes \\
\raggedright spinal fracture & \raggedright tortuous aorta & 4.21 & 484 & 0.78 & 0.0866 & B-L & \raggedright Lewis 2019; Moon 2019 & \raggedright G, DoM$\perp$, 0.1, $10^{-5}$ & yes \\
\raggedright spinal fracture & \raggedright vascular calcification & 4.43 & 402 & 0.71 & 0.0521 & A & \raggedright Szulc 2015 & \raggedright G, dDoM$\perp$, 0.1, $10^{-3}$ & yes \\
\raggedright subcutaneous air & \raggedright pneumomediastinum & 55.24 & 157 & 0.81 & 0.0776 & A & \raggedright Macia 2007; Sakai 2006 & \raggedright E, PLS$\perp$, 3, $10^{-5}$ & yes \\
\raggedright superior mediastinal mass\slash{}enlargement & \raggedright enlarged cardiac silhouette & 2.17 & 1{,}077 & 0.76 & 0.0454 & A & \raggedright Milne 1984; van der Jagt 1992 & \raggedright E, DoM-SVD, 1, $10^{-5}$ & no \\
\raggedright superior mediastinal mass\slash{}enlargement & \raggedright mediastinal displacement & 21.23 & 464 & 0.71 & 0.1807 & A & \raggedright Katlic 1985 & \raggedright E, P-SVD, 3, $10^{-5}$ & yes \\
\raggedright superior mediastinal mass\slash{}enlargement & \raggedright tortuous aorta & 2.18 & 327 & 0.79 & 0.0708 & B-L & \raggedright den Harder 2018 & \raggedright G, dDoM$\perp$, 0.1, $10^{-3}$ & no \\
\raggedright superior mediastinal mass\slash{}enlargement & \raggedright vascular calcification & 2.21 & 263 & 0.80 & 0.1093 & B-L & \raggedright Moon 2019; Mochida 2006 & \raggedright E, dDoM$\perp$, 3, $10^{-3}$ & yes \\
\raggedright tortuous aorta & \raggedright COPD\slash{}emphysema & 2.55 & 692 & 0.86 & 0.1176 & B-L & \raggedright Moon 2019; Ogawa 2009; Sabit 2007 & \raggedright G, DoM$\perp$, 0.1, $10^{-5}$ & yes \\
\raggedright tortuous aorta & \raggedright enlarged cardiac silhouette & 2.74 & 4{,}248 & 0.78 & 0.0610 & A & \raggedright Mochida 2006 & \raggedright E, DoM, 3, $10^{-5}$ & yes \\
\raggedright tortuous aorta & \raggedright granulomatous disease & 2.52 & 266 & 0.71 & 0.0416 & B-L & \raggedright Moon 2019; Reed 2014 & \raggedright E, P-SVD, 0.1, $10^{-5}$ & no \\
\raggedright tortuous aorta & \raggedright hernia & 2.05 & 271 & 0.81 & 0.1247 & B-L & \raggedright Menon \& Trudgill 2011; Moon 2019 & \raggedright E, PLS, 3, $10^{-5}$ & yes \\
\raggedright tortuous aorta & \raggedright scoliosis & 2.76 & 386 & 0.88 & 0.1244 & B-L & \raggedright McAviney 2020; Trobisch 2010; Moon 2019 & \raggedright G, DoM, 0.1, $10^{-5}$ & yes \\
\raggedright tortuous aorta & \raggedright shoulder osteoarthritis & 3.89 & 356 & 0.71 & 0.0700 & B-L & \raggedright Sugawara 2008; Prakash 2024 & \raggedright G, dDoM$\perp$, 0.1, $10^{-5}$ & yes \\
\raggedright tortuous aorta & \raggedright spinal degenerative changes & 5.33 & 1{,}281 & 0.78 & 0.0925 & B-L & \raggedright Simonovich 2021; Moon 2019 & \raggedright E, DoM$\perp$, 3, $10^{-5}$ & yes \\
\raggedright tortuous aorta & \raggedright spinal fracture & 4.21 & 484 & 0.81 & 0.1199 & B-L & \raggedright Lewis 2019; Moon 2019 & \raggedright E, dDoM, 0.3, $10^{-5}$ & yes \\
\raggedright vascular calcification & \raggedright enlarged cardiac silhouette & 2.85 & 3{,}154 & 0.78 & 0.0596 & B-L & \raggedright -- & \raggedright E, DoM, 0.3, $10^{-5}$ & yes \\
\raggedright vascular calcification & \raggedright hernia & 2.86 & 256 & 0.83 & 0.1272 & B-L & \raggedright Menon \& Trudgill 2011; Iribarren 2000 & \raggedright E, P-SVD, 0.1, $10^{-3}$ & yes \\
\raggedright vascular calcification & \raggedright hyperaeration & 3.12 & 946 & 0.86 & 0.1332 & A & \raggedright Dransfield 2010; Iribarren 2000 & \raggedright E, DoM$\perp$, 3, $10^{-5}$ & yes \\
\raggedright vascular calcification & \raggedright increased reticular markings\slash{}ILD pattern & 2.09 & 101 & 0.87 & 0.1013 & B-L & \raggedright Cutting 2025 & \raggedright E, DoM, 0.3, $10^{-5}$ & yes \\
\raggedright vascular calcification & \raggedright scoliosis & 2.54 & 283 & 0.87 & 0.1288 & B-L & \raggedright McAviney 2020; Iribarren 2000 & \raggedright E, DoM, 3, $10^{-5}$ & yes \\
\raggedright vascular calcification & \raggedright spinal degenerative changes & 5.41 & 1{,}052 & 0.75 & 0.1337 & A & \raggedright Simonovich 2021 & \raggedright E, dDoM$\perp$, 0.1, $10^{-5}$ & yes \\
\raggedright vascular calcification & \raggedright spinal fracture & 4.43 & 402 & 0.80 & 0.0705 & A & \raggedright Szulc 2015 & \raggedright E, DoM$\perp$, 3, $10^{-5}$ & yes \\
\raggedright vascular calcification & \raggedright tortuous aorta & 9.13 & 2{,}374 & 0.76 & 0.1263 & A & \raggedright Moon 2019 & \raggedright E, dDoM, 3, $10^{-5}$ & yes \\
\raggedright vascular congestion & \raggedright enlarged cardiac silhouette & 4.01 & 6{,}950 & 0.76 & 0.1026 & S & \raggedright -- & \raggedright G, DoM$\perp$, 0.1, $10^{-5}$ & yes \\
\raggedright vascular congestion & \raggedright low lung volumes & 3.82 & 5{,}330 & 0.82 & 0.1029 & B-L & \raggedright Milne 1985; Milne 1984 & \raggedright E, DoM, 0.3, $10^{-5}$ & yes \\
\raggedright vascular congestion & \raggedright mediastinal widening & 2.75 & 976 & 0.72 & 0.0875 & A & \raggedright Wang 2011; Milne 1984 & \raggedright E, DoM, 0.1, $10^{-5}$ & yes \\
\raggedright vascular congestion & \raggedright pericardial effusion & 2.70 & 278 & 0.78 & 0.1090 & B-L & \raggedright Natanzon \& Kronzon 2009; Bezgin 2022; Wang 2005 & \raggedright E, DoM-SVD$\perp$, 3, $10^{-3}$ & yes \\
\raggedright vascular congestion & \raggedright pleural effusion & 2.17 & 6{,}144 & 0.81 & 0.0874 & A & \raggedright Wang 2005; Milne 1985 & \raggedright E, DoM, 0.3, $10^{-5}$ & yes \\
\raggedright vascular redistribution & \raggedright consolidation & 2.82 & 505 & 0.72 & 0.0383 & B-L & \raggedright Baumstark 1984; Gluecker 1999 & \raggedright G, dDoM, 0.1, $10^{-5}$ & yes \\
\raggedright vascular redistribution & \raggedright COPD\slash{}emphysema & 2.62 & 209 & 0.74 & 0.1058 & A & \raggedright Chen W 2015; Lohela 1984 & \raggedright E, P-SVD, 3, $10^{-5}$ & yes \\
\raggedright vascular redistribution & \raggedright enlarged cardiac silhouette & 5.23 & 1{,}024 & 0.79 & 0.0653 & A & \raggedright Baumstark 1984; Wang 2005 & \raggedright E, DoM$\perp$, 1, $10^{-5}$ & yes \\
\raggedright vascular redistribution & \raggedright pleural effusion & 2.64 & 1{,}263 & 0.82 & 0.0694 & A & \raggedright Baumstark 1984; Wang 2005 & \raggedright E, DoM-SVD, 1, $10^{-5}$ & yes \\
\multicolumn{10}{@{}l}{\textbf{Device} (44 pairs, 42 kept)}\\[1pt]
\raggedright atelectasis & \raggedright chest tube & 2.02 & 1{,}890 & 0.90 & 0.0845 & B-L & \raggedright Tenling 1998; Park 2022 & \raggedright E, DoM, 0.1, $10^{-5}$ & yes \\
\raggedright atelectasis & \raggedright mediastinal drain & 2.94 & 140 & 0.96 & 0.0968 & A & \raggedright Tenling 1998 & \raggedright E, PLS, 3, $10^{-5}$ & yes \\
\raggedright bone lesion & \raggedright chest port & 3.40 & 104 & 0.90 & 0.1603 & A & \raggedright Riihim\"{a}ki 2014; Sonobe 2009 & \raggedright G, DoM$\perp$, 0.1, $10^{-5}$ & yes \\
\raggedright consolidation & \raggedright endotracheal tube & 2.81 & 1{,}936 & 0.94 & 0.1150 & A & \raggedright Safdar 2005; Ochoa 2025; ATS/IDSA 2005 & \raggedright E, P-SVD, 3, $10^{-5}$ & yes \\
\raggedright consolidation & \raggedright enteric tube & 2.07 & 1{,}978 & 0.89 & 0.0822 & A & \raggedright Ochoa 2025; Yuen 2025 & \raggedright E, DoM, 1, $10^{-5}$ & yes \\
\raggedright consolidation & \raggedright tracheostomy tube & 2.50 & 310 & 0.89 & 0.1080 & A & \raggedright Ochoa 2025; Terragni 2010 & \raggedright E, DoM, 0.1, $10^{-5}$ & yes \\
\raggedright enlarged cardiac silhouette & \raggedright CABG grafts & 2.97 & 1{,}088 & 0.95 & 0.1026 & B-L & \raggedright Pepi 1994 & \raggedright E, DoM, 1, $10^{-5}$ & yes \\
\raggedright enlarged cardiac silhouette & \raggedright cardiac pacer and wires & 3.78 & 2{,}092 & 0.97 & 0.0809 & A & \raggedright Jabbour 2020; Khurshid 2014 & \raggedright E, DoM$\perp$, 3, $10^{-5}$ & yes \\
\raggedright enlarged cardiac silhouette & \raggedright prosthetic valve & 3.09 & 664 & 0.91 & 0.0507 & A & \raggedright Jiang 2019; Kim C 2022; Pepi 1994 & \raggedright G, DoM$\perp$, 0.1, $10^{-5}$ & yes \\
\raggedright enlarged cardiac silhouette & \raggedright Swan-Ganz catheter & 2.21 & 361 & 0.99 & 0.0985 & B-L & \raggedright Binanay 2005 & \raggedright E, P-SVD, 3, $10^{-5}$ & yes \\
\raggedright hydropneumothorax & \raggedright chest tube & 8.57 & 159 & 0.82 & 0.0980 & B-L & \raggedright -- & \raggedright E, P-SVD, 3, $10^{-3}$ & yes \\
\raggedright lobar\slash{}segmental collapse & \raggedright chest tube & 2.23 & 523 & 0.87 & 0.1217 & B-L & \raggedright Katzberg 1978; Neves 2013; Woodring \& Reed 1996 & \raggedright E, DoM-SVD, 0.3, $10^{-5}$ & yes \\
\raggedright lobar\slash{}segmental collapse & \raggedright endotracheal tube & 2.53 & 1{,}175 & 0.93 & 0.0973 & A & \raggedright van Heerden 1995 & \raggedright E, P-SVD, 1, $10^{-5}$ & yes \\
\raggedright lobar\slash{}segmental collapse & \raggedright tracheostomy tube & 2.49 & 212 & 0.86 & 0.1042 & B-L & \raggedright van Heerden 1995 & \raggedright G, DoM, 0.1, $10^{-5}$ & yes \\
\raggedright lung cancer & \raggedright chest port & 5.36 & 163 & 0.95 & 0.1795 & A & \raggedright Sonobe 2009; Jia 2024 & \raggedright E, DoM$\perp$, 3, $10^{-5}$ & yes \\
\raggedright mediastinal displacement & \raggedright chest tube & 2.79 & 251 & 0.88 & 0.1295 & B-L & \raggedright Kim CW 2011; Woodring \& Reed 1996 & \raggedright E, DoM-SVD, 1, $10^{-5}$ & yes \\
\raggedright mediastinal widening & \raggedright chest tube & 2.06 & 305 & 0.91 & 0.1053 & A & \raggedright Katzberg 1978 & \raggedright E, PLS$\perp$, 3, $10^{-3}$ & yes \\
\raggedright mediastinal widening & \raggedright Swan-Ganz catheter & 3.49 & 113 & 0.98 & 0.1451 & A & \raggedright Katzberg 1978; Jacobzon 2021; Milne 1984 & \raggedright G, dDoM, 0.1, $10^{-3}$ & yes \\
\raggedright multiple masses\slash{}nodules & \raggedright chest port & 3.48 & 222 & 0.96 & 0.2380 & A & \raggedright Sonobe 2009; Jia 2024; Davis 1991 & \raggedright G, dDoM$\perp$, 0.03, $10^{-3}$ & yes \\
\raggedright pericardial effusion & \raggedright cardiac pacer and wires & 2.09 & 115 & 0.98 & 0.1621 & B-V & \raggedright Ohlow 2013; Pepi 1994 & \raggedright E, DoM$\perp$, 3, $10^{-5}$ & yes \\
\raggedright pleural effusion & \raggedright chest tube & 2.75 & 1{,}795 & 0.88 & 0.1124 & A & \raggedright Park 2022; Labidi 2009; Havelock 2010 & \raggedright E, DoM$\perp$, 3, $10^{-5}$ & yes \\
\raggedright pleural effusion & \raggedright endotracheal tube & 2.20 & 3{,}722 & 0.94 & 0.0388 & B-L & \raggedright Mattison 1997; Park 2022 & \raggedright E, P-SVD, 0.3, $10^{-5}$ & yes \\
\raggedright pleural effusion & \raggedright mediastinal drain & 2.74 & 151 & 0.96 & 0.1052 & A & \raggedright Labidi 2009 & \raggedright G, DoM$\perp$, 0.1, $10^{-5}$ & yes \\
\raggedright pleural effusion & \raggedright pigtail catheter & 3.92 & 555 & 0.87 & 0.1332 & A & \raggedright Chang 2026; Havelock 2010 & \raggedright E, dDoM$\perp$, 0.3, $10^{-3}$ & yes \\
\raggedright pleural effusion & \raggedright Swan-Ganz catheter & 2.33 & 457 & 0.99 & 0.0826 & B-L & \raggedright Binanay 2005; Mattison 1997; Labidi 2009 & \raggedright E, P-SVD, 0.1, $10^{-5}$ & yes \\
\raggedright pleural effusion & \raggedright tracheostomy tube & 2.70 & 500 & 0.87 & 0.0632 & B-L & \raggedright Mattison 1997 & \raggedright E, P-SVD, 0.3, $10^{-5}$ & yes \\
\raggedright pneumomediastinum & \raggedright any tube or line & 2.40 & 241 & 0.81 & 0.0385 & A & \raggedright Anzueto 2004 & \raggedright E, DoM, 0.3, $10^{-5}$ & no \\
\raggedright pneumomediastinum & \raggedright endotracheal tube & 2.14 & 104 & 0.90 & 0.0670 & A & \raggedright Belletti 2022; Ozdemir 2022; Anzueto 2004 & \raggedright E, DoM, 1, $10^{-5}$ & no \\
\raggedright pneumothorax & \raggedright chest tube & 20.66 & 1{,}334 & 0.82 & 0.1596 & S & \raggedright -- & \raggedright G, DoM$\perp$, 0.1, $10^{-5}$ & yes \\
\raggedright pneumothorax & \raggedright pigtail catheter & 16.30 & 499 & 0.84 & 0.1224 & A & \raggedright Rasihashemi 2021; MacDuff 2010; Rueckel 2020 & \raggedright E, DoM$\perp$, 3, $10^{-3}$ & yes \\
\raggedright pulmonary edema\slash{}hazy opacity & \raggedright endotracheal tube & 2.66 & 2{,}805 & 0.94 & 0.0695 & A & \raggedright Masip 2005 & \raggedright E, P-SVD, 0.3, $10^{-5}$ & yes \\
\raggedright pulmonary edema\slash{}hazy opacity & \raggedright intra-aortic balloon pump & 4.50 & 106 & 0.98 & 0.0978 & B-L & \raggedright Hochman 1999 & \raggedright E, P-SVD, 3, $10^{-5}$ & yes \\
\raggedright pulmonary edema\slash{}hazy opacity & \raggedright mediastinal drain & 2.41 & 107 & 0.96 & 0.1040 & B-L & \raggedright Lin 2024; Tenling 1998 & \raggedright E, P-SVD, 1, $10^{-3}$ & yes \\
\raggedright pulmonary edema\slash{}hazy opacity & \raggedright Swan-Ganz catheter & 3.52 & 397 & 0.99 & 0.1471 & A & \raggedright Binanay 2005; Wheeler 2006 & \raggedright E, DoM, 3, $10^{-5}$ & yes \\
\raggedright rotated film & \raggedright endotracheal tube & 2.28 & 307 & 0.93 & 0.1102 & B-L & \raggedright Marais 2023 & \raggedright E, P-SVD, 1, $10^{-5}$ & yes \\
\raggedright rotated film & \raggedright IJ line & 2.13 & 164 & 0.85 & 0.0645 & B-L & \raggedright Marais 2023 & \raggedright E, P-SVD, 3, $10^{-5}$ & yes \\
\raggedright spinal degenerative changes & \raggedright CABG grafts & 3.51 & 273 & 0.97 & 0.1658 & B-L & \raggedright Simonovich 2021; Oudkerk 2019; Dan Lantsman 2023 & \raggedright E, DoM$\perp$, 3, $10^{-5}$ & yes \\
\raggedright subcutaneous air & \raggedright chest tube & 25.63 & 627 & 0.79 & 0.0680 & A & \raggedright Jones 2001; Aghajanzadeh 2015 & \raggedright G, DoM, 0.1, $10^{-5}$ & yes \\
\raggedright subcutaneous air & \raggedright pigtail catheter & 6.22 & 103 & 0.75 & 0.0310 & A & \raggedright Jones PM 2001; Kulvatunyou 2014 & \raggedright G, DoM, 0.1, $10^{-5}$ & yes \\
\raggedright subdiaphragmatic air & \raggedright enteric tube & 2.20 & 210 & 0.89 & 0.0930 & A & \raggedright Gottfried 1986; Blum 2009; Shatari 2004 & \raggedright G, DoM, 0.1, $10^{-3}$ & yes \\
\raggedright tortuous aorta & \raggedright CABG grafts & 2.31 & 353 & 0.95 & 0.1621 & B-L & \raggedright Craiem 2016; Iribarren 2000 & \raggedright E, DoM$\perp$, 3, $10^{-5}$ & yes \\
\raggedright vascular calcification & \raggedright CABG grafts & 3.25 & 354 & 0.96 & 0.1557 & A & \raggedright Iribarren 2000; Li J 2002; Diken 2017 & \raggedright E, DoM$\perp$, 3, $10^{-5}$ & yes \\
\raggedright vascular calcification & \raggedright cardiac pacer and wires & 2.17 & 632 & 0.98 & 0.1563 & B-L & \raggedright Ozderya 2024; Iribarren 2000 & \raggedright G, DoM$\perp$, 0.1, $10^{-5}$ & yes \\
\raggedright vascular calcification & \raggedright prosthetic valve & 2.20 & 183 & 0.92 & 0.1377 & A & \raggedright Kim SH 2026; Acuna-Valerio 2017 & \raggedright E, P-SVD, 3, $10^{-5}$ & yes \\
\multicolumn{10}{@{}l}{\textbf{Demographic} (12 pairs, 8 kept)}\\[1pt]
\raggedright atelectasis & \raggedright age $\geq$70 (vs age $<$50) & 2.37 & 6{,}894 & 0.95 & 0.0314 & S & \raggedright -- & \raggedright E, DoM, 0.3, $10^{-5}$ & yes \\
\raggedright COPD\slash{}emphysema & \raggedright BMI $<$18.5 (vs BMI 18.5--25) & 2.25 & 304 & 0.84 & 0.0809 & A & \raggedright Adeloye 2022; Ogawa 2009 & \raggedright E, DoM, 0.3, $10^{-5}$ & yes \\
\raggedright costophrenic angle blunting & \raggedright age $\geq$70 (vs age $<$50) & 2.42 & 980 & 0.93 & 0.0460 & B-L & \raggedright -- & \raggedright G, dDoM, 0.1, $10^{-3}$ & yes \\
\raggedright goiter & \raggedright age $\geq$60 (vs age $<$60) & 3.14 & 150 & 0.87 & 0.0613 & A & \raggedright Tobias 2026 & \raggedright E, dDoM$\perp$, 0.01, $10^{-3}$ & no \\
\raggedright hernia & \raggedright age $\geq$70 (vs age $<$50) & 8.42 & 180 & 0.95 & 0.0427 & A & \raggedright Menon \& Trudgill 2011 & \raggedright E, DoM-SVD, 3, $10^{-3}$ & no \\
\raggedright hyperaeration & \raggedright age $\geq$70 (vs age $<$50) & 2.71 & 1{,}221 & 0.94 & 0.0742 & S & \raggedright -- & \raggedright E, DoM$\perp$, 1, $10^{-5}$ & yes \\
\raggedright low lung volumes & \raggedright BMI $\geq$30 (vs BMI $<$30) & 2.15 & 4{,}849 & 0.89 & 0.0290 & A & \raggedright Jones \& Nzekwu 2006 & \raggedright G, dDoM$\perp$, 0.1, $10^{-5}$ & no \\
\raggedright shoulder osteoarthritis & \raggedright age $\geq$70 (vs age $<$50) & 9.25 & 147 & 0.91 & 0.0511 & A & \raggedright Prakash 2024 & \raggedright G, dDoM$\perp$, 0.1, $10^{-5}$ & yes \\
\raggedright spinal degenerative changes & \raggedright age $\geq$70 (vs age $<$50) & 2.76 & 964 & 0.94 & 0.0730 & S & \raggedright -- & \raggedright G, dDoM$\perp$, 0.1, $10^{-5}$ & yes \\
\raggedright tortuous aorta & \raggedright age $\geq$70 (vs age $<$50) & 6.63 & 1{,}095 & 0.94 & 0.0323 & A & \raggedright Sugawara 2008; Adriaans 2018 & \raggedright E, DoM, 0.3, $10^{-5}$ & yes \\
\raggedright vascular calcification & \raggedright age $\geq$70 (vs age $<$50) & 20.02 & 289 & 0.89 & 0.0486 & A & \raggedright Iribarren 2000 & \raggedright E, DoM-SVD$\perp$, 3, $10^{-5}$ & yes \\
\raggedright vascular redistribution & \raggedright age $\geq$70 (vs age $<$50) & 2.18 & 583 & 0.94 & 0.0304 & B-L & \raggedright Bleumink 2004; Wang 2005 & \raggedright E, DoM, 0.1, $10^{-5}$ & no \\
\multicolumn{10}{@{}l}{\textbf{Acquisition} (6 pairs, 3 kept)}\\[1pt]
\raggedright bone lesion & \raggedright 0.14 mm pixels (vs 0.19 mm pixels) & 0.46 & 338 & 1.00 & 0.1253 & B-L & \raggedright Badgeley 2019; Zech 2018 & \raggedright G, dDoM$\perp$, 0.1, $10^{-5}$ & yes \\
\raggedright bronchiectasis & \raggedright 0.14 mm pixels (vs 0.19 mm pixels) & 0.42 & 181 & 1.00 & 0.0850 & B-L & \raggedright Badgeley 2019; Zech 2018 & \raggedright E, PLS, 3, $10^{-5}$ & yes \\
\raggedright hydropneumothorax & \raggedright 0.14 mm pixels (vs 0.19 mm pixels) & 0.30 & 200 & 1.00 & 0.0954 & B-L & \raggedright -- & \raggedright E, DoM-SVD, 0.3, $10^{-5}$ & yes \\
\raggedright pneumomediastinum & \raggedright AP view (vs PA view) & 2.21 & 143 & 1.00 & 0.0359 & B-L & \raggedright Caceres 2008 & \raggedright E, P-SVD$\perp$, 3, $10^{-3}$ & no \\
\raggedright pneumothorax & \raggedright AP view (vs PA view) & 2.32 & 1{,}147 & 1.00 & 0.0331 & A & \raggedright Tocino 1985; Rueckel 2020 & \raggedright E, dDoM, 0.3, $10^{-5}$ & no \\
\raggedright subcutaneous air & \raggedright AP view (vs PA view) & 2.60 & 385 & 1.00 & 0.0319 & B-L & \raggedright Aghajanzadeh 2015; Jones PM 2001 & \raggedright E, dDoM$\perp$, 3, $10^{-5}$ & no \\
\end{longtable}
\endgroup

\subsection{Patient and annotation budget}
\label{sec:supp-budget}

Table~\ref{tab:supp-budget} summarizes the patient counts across the four task--confound cells for
construction, task training, validation and test over all 222 qualified pairs (full per-pair, per-cell
patient and image counts are in \texttt{experiments/rad\_dino/pairs.csv}). Across the 181 retained pairs, the
balanced construction sample that estimates $v$ holds a median of 824 patients (206 per cell; range
196--18{,}032 total, 49--4{,}508 per cell), drawn strictly one image per patient without reusing patients
across cells, while natural task training uses up to 8{,}192 training patients (180 of 181 retained pairs at
8{,}192; 7{,}792 for COPD with BMI $<$18.5). Validation covers all eligible patients in the 14\% validation
split (median 8{,}953 patients; smallest cell median 54, range 11--1{,}659) and test covers the 30\% test
split (median 19{,}184 patients; smallest cell median 119, range 18--3{,}530).

No new manual image-level annotations were created to train or evaluate the RAD-DINO classifiers on
MIMIC-CXR: all finding and device labels came from existing Chest ImaGenome scene graphs, demographic
attributes from MIMIC-CXR patient records, and acquisition attributes from DICOM metadata. Additional
labeling and human review in the study consisted of: (i) automated report labeling by Qwen3-32B on CheXpert
Plus and ReXGradient-160K for external transfer (validated against ImaGenome on MIMIC-CXR at
$\kappa \ge 0.7$, 49 of 62 labels; Methods); (ii) a radiologist's clinical review of an earlier list of
co-occurring-finding pairs (6 flagged, 5 excluded from the 186 kept; device, demographic and acquisition
pairs were not clinically reviewed); (iii) 106 hand-labeled sentences auditing the rule-based MAIRA-2
pneumothorax labeler (accuracy 0.88), Qwen3-32B sentence reading in the 140-pair MAIRA-2 screen
(Section~\ref{sec:supp-maira-screen}), and an exploratory 12-case radiologist spot-check of MAIRA-2
pneumothorax ground-truth labels (Section~\ref{sec:supp-maira-matched}); and (iv) Qwen3-32B audits of CheXOne's comparison lexicon (180
outputs per model) and blind judge evaluation (Section~\ref{sec:supp-chexone-pushdown}). For MAIRA-2, direction estimation used 1{,}698 base reports naming a
tube (plus 172 held-aside reports for refitting), training drew from 4{,}000 natural reference reports and
4{,}000 cell-balanced penalty images, and selection/reporting used 5{,}066/5{,}263 images (2{,}184/2{,}178
patients). For CheXOne, direction estimation used 1{,}000 selection-half films (with 600 fresh films for
replication), training used 4{,}300 single films and 4{,}300 paired studies, and reporting used 6{,}081
studies.

\begin{table}[htbp]
\centering
\scriptsize
\setlength{\tabcolsep}{3.5pt}
\caption{\textbf{Classifier patient budget across construction, training, validation and test.} Entries are
medians across pairs [min--max], in unique patients. Construction: balanced four-cell sample used to fit
confound directions $v$ and erasers (total = $4\times$ per-cell count, no patient shared across cells).
Natural train: sample used to train the linear head (capped at 8{,}192 patients). Validation and test: full
14\% and 30\% patient splits for each pair, with the smallest of the four cells shown alongside the split
total. Per-pair counts for every cell (00, 01, 10, 11) and split are in \texttt{experiments/rad\_dino/pairs.csv}.}
\label{tab:supp-budget}
\begin{tabular}{lrcccc}
\hline
Subset & Pairs & Construction total (per cell) & Natural train & Validation (min cell) & Test (min cell) \\
\hline
All qualified & 222 & 786 [196--18{,}032] (196 [49--4{,}508]) & 8{,}192 [7{,}792--8{,}192] & 8{,}953 (51 [10--1{,}659]) & 19{,}184 (111 [18--3{,}530]) \\
Retained & 181 & 824 [196--18{,}032] (206 [49--4{,}508]) & 8{,}192 [7{,}792--8{,}192] & 8{,}953 (54 [11--1{,}659]) & 19{,}184 (119 [18--3{,}530]) \\
\hline
Co-occurring finding & 160 & 822 [220--18{,}032] (205 [55--4{,}508]) & 8{,}192 [8{,}192--8{,}192] & 8{,}953 (51 [11--1{,}659]) & 19{,}184 (116 [18--3{,}530]) \\
Device & 44 & 696 [196--6{,}912] (174 [49--1{,}728]) & 8{,}192 [8{,}192--8{,}192] & 8{,}953 (50 [10--520]) & 19{,}184 (100 [22--1{,}137]) \\
Demographic & 12 & 1{,}708 [344--13{,}344] (427 [86--3{,}336]) & 8{,}192 [7{,}792--8{,}192] & 5{,}781 (109 [12--969]) & 12{,}505 (228 [38--2{,}073]) \\
Acquisition & 6 & 628 [328--2{,}568] (157 [82--642]) & 8{,}192 [8{,}192--8{,}192] & 8{,}949 (40 [23--168]) & 19{,}178 (74 [37--337]) \\
\hline
\end{tabular}
\end{table}

\subsection{The unpenalized head amplifies the confound}
\label{sec:supp-amplification}

\begin{figure}[htbp]
  \centering
  \includegraphics[width=\linewidth]{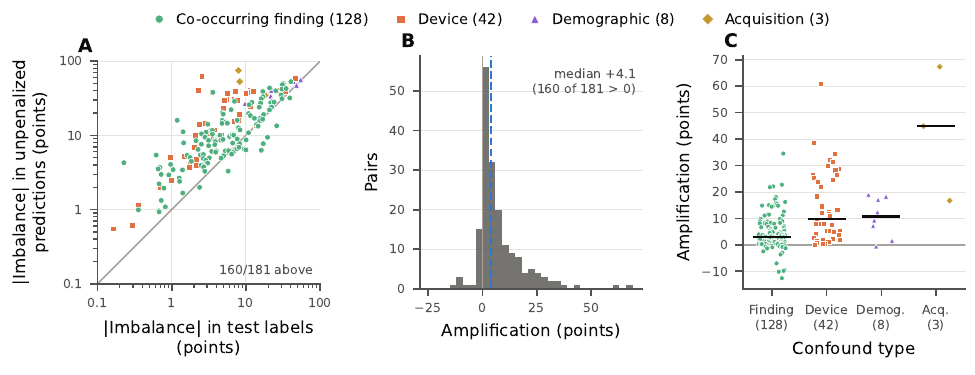}
  \caption{\textbf{The unpenalized head's predictions are more confounded than the labels.} Each point is one of
  the 181 retained pairs, on its natural test cohort. (A) Absolute confound imbalance,
  $|P(C{=}1 \mid T{=}1) - P(C{=}1 \mid T{=}0)| \times 100$, among the test images' task labels (x) and among the
  unpenalized head's predicted classes (y), log axes; grey line, equality. Predicted cells are rebuilt from each
  head's per-cell counts and accuracies, and the predicted imbalance is the mean over the three fresh-seed refits
  (seeds 3--5). (B) Amplification, the absolute predicted imbalance minus the absolute label imbalance; dashed line, median
  (+4.1 points; 160 of 181 pairs above zero). (C) Amplification by confound type; bars, medians.
  Colors and markers give the confound type, with the number of retained pairs of each. No error bars: one value per
  pair.}
  \label{fig:supp-amplification}
\end{figure}

For each retained pair we compared the confound's imbalance, $P(C{=}1 \mid T{=}1) - P(C{=}1 \mid T{=}0)$, in the
test labels with the same quantity over the classes the unpenalized head predicts. Amplification is the
absolute value of the second minus that of the first. The predicted imbalance is larger in 160 of the 181
pairs, by a median of +4.06 points (median absolute imbalance 5.3 points in the labels and
10.4 in the predictions; Fig.~\ref{fig:supp-amplification}). It is smallest for co-occurring
findings (median +3.0, 108 of 128 pairs amplified) and larger for devices (+9.8,
42 of 42), demographic confounds (+10.8, 7 of 8) and the 3 acquisition
pairs (+44.9); the largest is bone lesion with the 0.14\,mm detector (+67.3).

\subsection{Selected hyperparameters and directions}
\label{sec:supp-selection}

Every head trained on a natural sample of 8,192 patients (180 of the retained pairs; 7{,}792 for COPD with
BMI $<$18.5, whose training pool is smaller). Validation chose the learning rate $10^{-5}$ for the unpenalized head
in 96 of the 181 retained pairs and $10^{-3}$ in 85 (Table~\ref{tab:supp-hparams}). CIFT used erasure
in 131 pairs and gradient $\times$ input in 50, mostly at the top of its $\lambda$ grid (erasure
$\lambda = 3$ in 61 of 131, gradient $\times$ input $\lambda = 0.1$ in 49 of 50), and the learning
rate $10^{-5}$ in 146.

\begin{table}[htbp]
\centering
\footnotesize
\caption{\textbf{Hyperparameters chosen on validation, over the 181 retained pairs.} For each pair, method and direction, the configuration with the highest balanced validation AUROC averaged over tuning seeds 0--2 (ties broken by natural validation AUROC, then accuracy) was sealed; CIFT is the penalty and direction whose sealed configuration ranks first by the same rule, over erasure along all ten directions and gradient $\times$ input along the four single directions. Entries count pairs: how often each grid value of $\lambda$ and each learning rate was chosen. Every fit trains for 200 epochs at batch size 64 and keeps the checkpoint with the best natural validation AUROC. Table~\ref{tab:supp-directions} gives the directions chosen, and Table~\ref{tab:supp-pairs} every pair's penalty, direction, $\lambda$ and learning rate.}
\label{tab:supp-hparams}
\setlength{\tabcolsep}{4pt}
\begin{tabular}{llrrrrrrrrr}
\hline
 & & & \multicolumn{6}{c}{$\lambda$ grid} & \multicolumn{2}{c}{learning rate} \\
Head & & Pairs & 1 & 2 & 3 & 4 & 5 & 6 & $10^{-3}$ & $10^{-5}$ \\
\hline
Unpenalized & & 181 & \multicolumn{6}{c}{$\lambda = 0$} & 85 & 96 \\
CIFT, erasure & $\lambda$ & & 0.01 & 0.03 & 0.1 & 0.3 & 1 & 3 & & \\
 & pairs & 131 & 1 & 3 & 24 & 20 & 22 & 61 & 27 & 104 \\
CIFT, gradient $\times$ input & $\lambda$ & & 0.0003 & 0.001 & 0.003 & 0.01 & 0.03 & 0.1 & & \\
 & pairs & 50 & 0 & 0 & 0 & 0 & 1 & 49 & 8 & 42 \\
\hline
\end{tabular}
\end{table}

The selection chose one of the four single directions in 118 pairs (DoM 39, DoM~$\perp$
32, denoised DoM 15, denoised DoM~$\perp$ 32) and a rank-4 span in 63 (DoM SVD
17, DoM SVD~$\perp$ 4, PLS 10, PLS~$\perp$ 8, paired SVD 24,
paired SVD~$\perp$ 0; Table~\ref{tab:supp-directions}). Device pairs took a span most often
(17 of 42, 13 of them paired SVD). Restricting the selection to the four single
directions leaves the median test gain in balanced AUROC almost unchanged (+0.0292 against +0.0292 over all ten;
mean +0.0352 against +0.0365), with 181 rather than 179 pairs above zero; confound-inconsistent
accuracy gains +10.2 against +10.5 points and natural AUROC +0.0038 against +0.0032. On the 63 pairs whose
choice was a span, the median gain is +0.0431, against +0.0367 when the selection is restricted to the single
directions.

\begin{table}[htbp]
\centering
\footnotesize
\caption{\textbf{Which direction validation chose, and what the rank-4 spans add on test.} Top: number of retained pairs whose CIFT head uses each direction, by confound type (dDoM, denoised DoM; DoM-SVD, PLS and P-SVD (paired SVD), the rank-4 spans; $\perp$, target-finding direction projected out), with the single-direction and span totals and the penalty (E, erasure; G, gradient $\times$ input). Bottom: median paired test change from the unpenalized head (each head the mean of fresh seeds 3--5), with the number of pairs above zero in brackets, for the selection over all ten directions (as reported) and for the same selection restricted to the four single directions, over all retained pairs and split by whether the ten-direction choice was a single direction or a span. Where the ten-direction choice is a single direction the two selections pick the identical head, so they differ only on the 63 pairs that chose a span. Accuracy in percentage points.}
\label{tab:supp-directions}
\setlength{\tabcolsep}{3pt}
\begin{tabular}{lrrrrrrrrrrrrrrr}
\hline
 & $n$ & \rotatebox{90}{DoM} & \rotatebox{90}{DoM$\perp$} & \rotatebox{90}{dDoM} & \rotatebox{90}{dDoM$\perp$} & \rotatebox{90}{DoM-SVD} & \rotatebox{90}{DoM-SVD$\perp$} & \rotatebox{90}{PLS} & \rotatebox{90}{PLS$\perp$} & \rotatebox{90}{P-SVD} & \rotatebox{90}{P-SVD$\perp$} & \rotatebox{90}{single} & \rotatebox{90}{span} & \rotatebox{90}{E} & \rotatebox{90}{G} \\
\hline
Co-occurring finding & 128 & 27 & 18 & 13 & 27 & 14 & 3 & 8 & 7 & 11 & 0 & 85 & 43 & 93 & 35 \\
Device & 42 & 9 & 13 & 1 & 2 & 2 & 0 & 1 & 1 & 13 & 0 & 25 & 17 & 31 & 11 \\
Demographic & 8 & 3 & 1 & 1 & 2 & 0 & 1 & 0 & 0 & 0 & 0 & 7 & 1 & 5 & 3 \\
Acquisition & 3 & 0 & 0 & 0 & 1 & 1 & 0 & 1 & 0 & 0 & 0 & 1 & 2 & 2 & 1 \\
All retained pairs & 181 & 39 & 32 & 15 & 32 & 17 & 4 & 10 & 8 & 24 & 0 & 118 & 63 & 131 & 50 \\
\hline
\end{tabular}

\vspace{8pt}
\setlength{\tabcolsep}{5pt}
\begin{tabular}{llccc}
\hline
 & Selection over & All (181) & Single (118) & Span (63) \\
\hline
$\Delta$ balanced AUROC & all ten & $+0.0292$ (179) & $+0.0250$ (118) & $+0.0431$ (61) \\
 & four single & $+0.0292$ (181) & $+0.0250$ (118) & $+0.0367$ (63) \\
$\Delta$ incons.\ accuracy & all ten & $+10.5$ (180) & $+9.6$ (117) & $+13.9$ (63) \\
 & four single & $+10.2$ (180) & $+9.6$ (117) & $+12.7$ (63) \\
$\Delta$ natural AUROC & all ten & $+0.0032$ (117) & $+0.0039$ (80) & $+0.0014$ (37) \\
 & four single & $+0.0038$ (117) & $+0.0039$ (80) & $+0.0037$ (37) \\
\hline
\end{tabular}
\end{table}

\subsection{The gain predictor and the retention rule}
\label{sec:supp-keep-rule}

\begin{figure}[htbp]
  \centering
  \includegraphics[width=\linewidth]{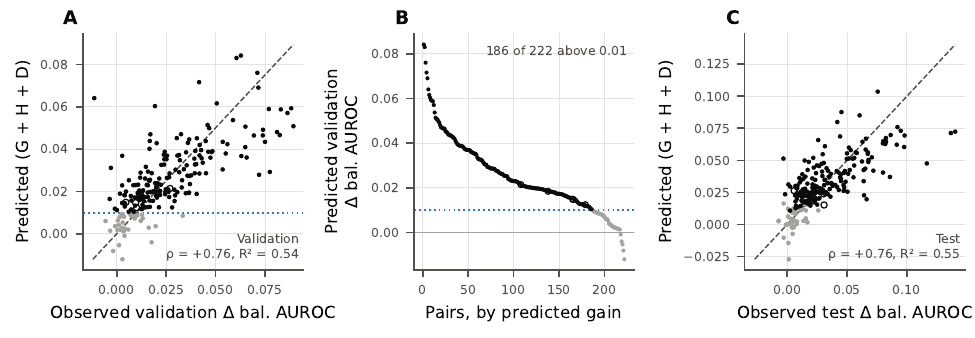}
  \caption{\textbf{The gain predictor and the retention rule, over all 222 qualified pairs.} Black, the 181
  pairs retained for the main results; grey, the 36 excluded by the retention rule; open circles, the 5 passing the rule
  that were excluded after a radiologist's review. (A) Held-out prediction from $G + H + D$ (y) against the
  observed validation gain in balanced AUROC of the reference penalty (erasure along the orthogonalized denoised DoM,
  $\lambda = 1$) over the unpenalized head (x), seed means over tuning seeds 0--2; each pair is predicted by a fit
  that excludes every pair with its confound. Dashed line, equality; dotted blue line, the retention cutoff at 0.01. (B) The
  same prediction for every pair, in decreasing order, with the cutoff at 0.01. (C) The three terms refitted to CIFT's
  test gain in balanced AUROC (y, held out by confound as in A) against that gain (x), means over fresh seeds 3--5.
  $\rho$, Spearman correlation; $R^2$, held-out coefficient of determination. No error bars: one value per pair.}
  \label{fig:supp-keep-rule}
\end{figure}

The retention rule reads a prediction of the gain, made before any penalty is trained for the pair. A reference
penalty, erasure along the orthogonalized denoised DoM at $\lambda = 1$, is scored against the unpenalized head
on validation (tuning seeds 0--2), and its gain in balanced AUROC is regressed by least squares on the erasable
gap $G$, the headroom $H$ and the confound dependence $D$ (main text), each pair predicted by a fit that never
saw its confound. The fit on all pairs is $\Delta = -0.0041 + 0.0739\,G + 0.1421\,H + 0.0537\,D$. The held-out
prediction tracks the observed validation gain at Spearman $\rho = +0.76$ (held-out $R^2 = 0.54$;
Fig.~\ref{fig:supp-keep-rule}A). A pair is retained when its prediction exceeds 0.01, the smallest gain judged worth
training for: 186 of 222 pairs, 181 after the clinical exclusion (217 would pass a cutoff at zero and 204 one at 0.005; the cutoff was set
on these validation counts before test was scored under it; Fig.~\ref{fig:supp-keep-rule}B). Refitted to CIFT's
test gain, the same three terms reach $\rho = +0.76$ (held-out $R^2 = 0.55$; Fig.~\ref{fig:supp-keep-rule}C).
On test, CIFT's median gain in balanced AUROC is +0.029 [+0.025, +0.034] over the retained pairs (179 of 181 above
zero) and +0.005 [+0.003, +0.007] over the excluded ones (30 of 36; 95\% bootstrap intervals over pairs).
Refitting the same three terms to the gain in confound-inconsistent accuracy instead ($\rho = +0.83$) and retaining
the 186 pairs it predicts highest changes 4 of the retained pairs, and CIFT's median test gains over the 181 left after the
clinical exclusion are unchanged ($+0.029$ in balanced AUROC, $+10.5$ points in confound-inconsistent accuracy).

\subsection{Test performance on the retained pairs}
\label{sec:supp-test}

\begin{figure}[htbp]
  \centering
  \includegraphics[width=\linewidth]{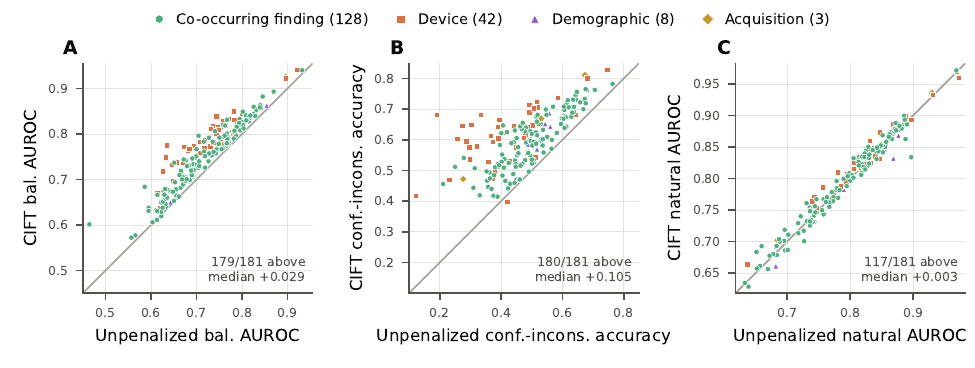}
  \caption{\textbf{Test performance with and without CIFT, per pair.} Each point is one of the 181 retained pairs:
  the unpenalized head (x) against the CIFT head (y) on the pair's natural test cohort, each the mean of three
  fresh-seed refits (seeds 3--5) of the configuration chosen on validation. (A) Balanced AUROC, weighting the four
  task--confound cells equally. (B) Confound-inconsistent accuracy, the mean accuracy of the two cells in which the
  task label disagrees with the confound's association (as a fraction). (C) Natural AUROC. Grey line, equality;
  points above it improve with CIFT. Insets give the number of pairs above the line and the median paired change.
  Colors and markers give the confound type. No error bars: seed means only; per-pair paired differences with
  seed ranges across all 222 qualified pairs are shown in Fig.~\ref{fig:supp-forest-all}.}
  \label{fig:supp-test-results}
\end{figure}

Over the 181 retained pairs, CIFT raised test balanced AUROC in 179 (median +0.029; the largest decrease
$-$0.003), confound-inconsistent accuracy in 180 (median +10.5 points; the one decrease $-$2.2) and
natural AUROC in 117 (median +0.003; the largest decrease $-$0.063, pneumothorax with subcutaneous air;
Fig.~\ref{fig:supp-test-results}). By confound type, the median gain in balanced AUROC was +0.059 for the
42 device pairs, +0.029 for the 3 acquisition pairs, +0.024 for the 128 co-occurring findings and
+0.021 for the 8 demographic pairs; in confound-inconsistent accuracy it was +20.1 points for devices and
+8.8 for co-occurring findings. Before the clinical exclusion, over the 186 pairs passing the retention rule, the medians were +0.029 in
balanced AUROC (184 pairs above zero), +10.3 points in confound-inconsistent accuracy (185) and +0.003 in
natural AUROC (119); over the 5 excluded pairs they were +0.022, +6.5 points and $-$0.001.

\begin{figure}[p]
  \centering
  \includegraphics[page=1,width=\linewidth,height=0.76\textheight,keepaspectratio]{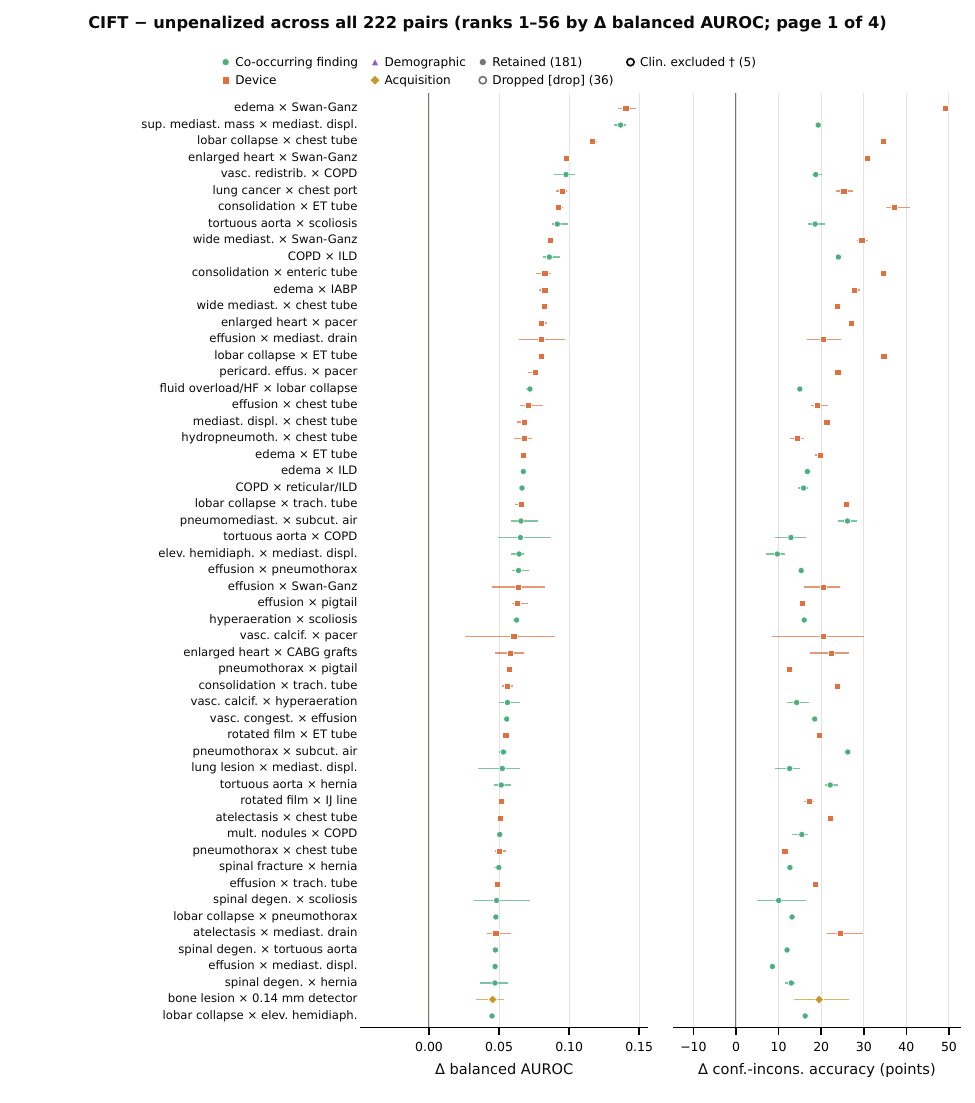}
  \caption{\textbf{Paired test changes with CIFT across all 222 qualified task--confound pairs (page 1 of 4, ranks 1--56).}
  CIFT minus the unpenalized head in test balanced AUROC (left) and confound-inconsistent accuracy in percentage points
  (right), sorted descending across all 222 pairs by mean $\Delta$ balanced AUROC. Points show means over fresh seeds
  3--5 and horizontal bars show the range across those three seeds. Color and marker shape indicate confound type.
  Filled markers denote the 181 retained pairs, hollow markers (\texttt{[drop]}) denote the 36 pairs excluded by the
  validation retention rule, and dark-ringed open markers (\dag) denote the 5 pairs excluded after clinical review. Pairs
  with negative mean change on either metric are highlighted in red (continued on next three pages).}
  \label{fig:supp-forest-all}
\end{figure}

\begin{figure}[p]\ContinuedFloat
  \centering
  \includegraphics[page=2,width=\linewidth,height=0.84\textheight,keepaspectratio]{figures/supp/clf/forest-all-222.pdf}
  \caption{\textbf{Paired test changes with CIFT across all 222 qualified pairs (page 2 of 4, ranks 57--112).}
  Formatting as on page 1.}
\end{figure}

\begin{figure}[p]\ContinuedFloat
  \centering
  \includegraphics[page=3,width=\linewidth,height=0.84\textheight,keepaspectratio]{figures/supp/clf/forest-all-222.pdf}
  \caption{\textbf{Paired test changes with CIFT across all 222 qualified pairs (page 3 of 4, ranks 113--167).}
  Formatting as on page 1.}
\end{figure}

\begin{figure}[p]\ContinuedFloat
  \centering
  \includegraphics[page=4,width=\linewidth,height=0.79\textheight,keepaspectratio]{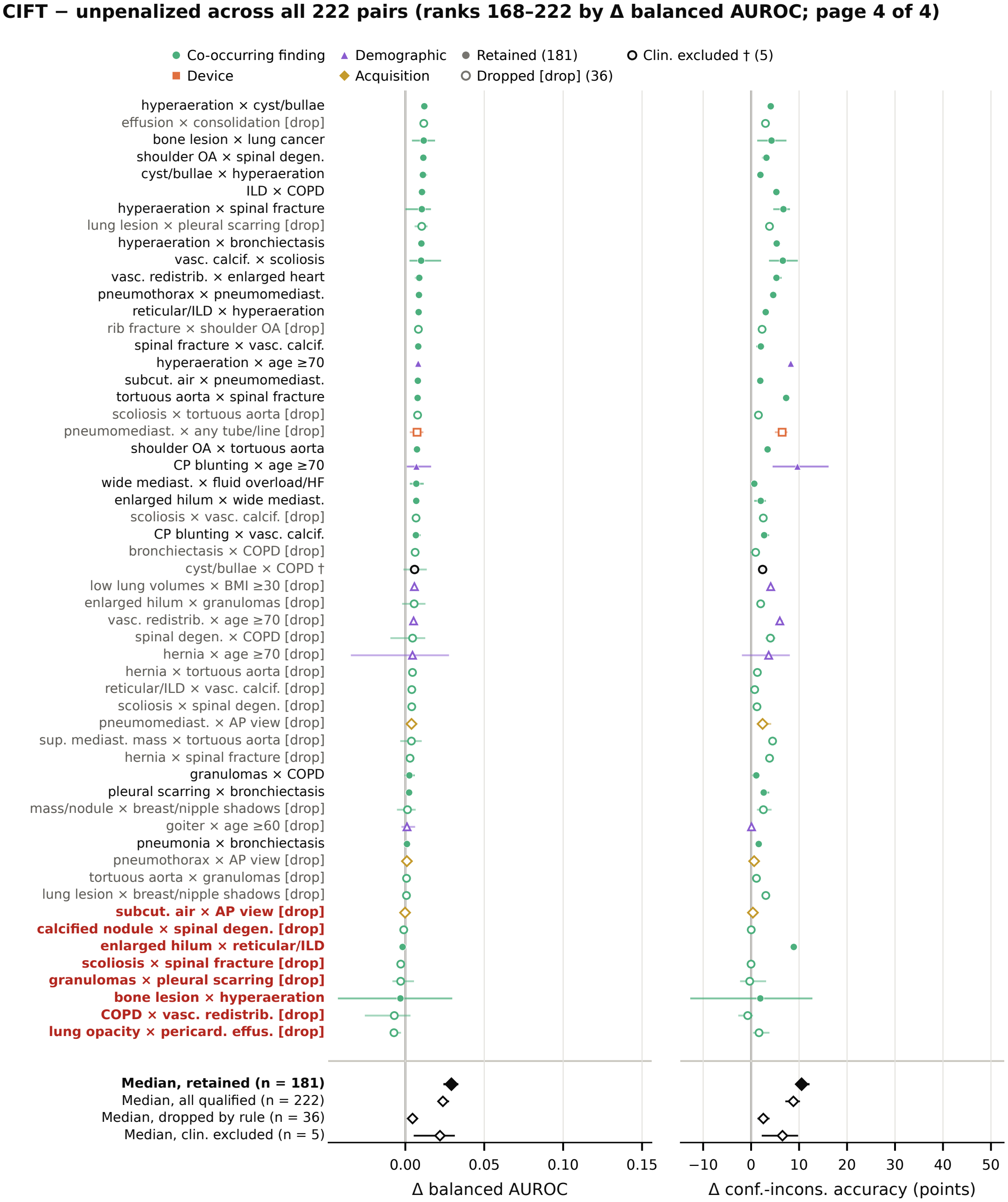}
  \caption{\textbf{Paired test changes with CIFT across all 222 qualified pairs (page 4 of 4, ranks 168--222).}
  Formatting as on page 1. Bottom summary rows show cohort medians and 95\% pair-bootstrap intervals for the 181
  retained pairs ($+0.029$ balanced AUROC, $+10.5$ points confound-inconsistent accuracy), all 222 qualified pairs
  ($+0.024$, $+8.8$), the 36 dropped pairs ($+0.005$, $+2.5$), and the 5 clinically excluded pairs ($+0.022$, $+6.5$).}
\end{figure}

\subsection{Generic regularization and the size of the search}
\label{sec:supp-ridge}

\paragraph{Controls.} To separate the confound direction from regularization of the head and from
the size of CIFT's search, we trained three controls with the main experiment's recipe, tuning and refitting protocol
(Methods). The ridge control replaces CIFT's penalty with an L2 penalty on the head's weights, which names no direction (twelve
values of $\lambda$ from $10^{-4}$ to 30 and two learning rates: 24 configurations). Ridge $+$ CIFT adds the erasure
penalty (Eq.~\eqref{eq:erasure}) to each pair's chosen ridge, along each of the four single directions (the DoM and
the denoised DoM, with and without the target-finding component) at the six values of $\lambda$, with the ridge alone as a
25th candidate, so that it can beat the ridge on test only if validation finds a CIFT term that helps. Both were
compared with an unpenalized head retrained in the same runs. The prespecified arm is the retention rule's reference arm
(erasure along the orthogonalized denoised DoM at $\lambda = 1$), with only the learning rate chosen. Ridge shrinks
the head's weights and moves the base rate into its bias, so at zero margin it called a median of 0.8\% of test
images positive, against 4.2\% that were. For these comparisons, every head's accuracies were therefore also scored
at a cutoff set on validation alone: the margin above which it calls as many validation images positive as there
are positives.

\paragraph{Results.} Table~\ref{tab:supp-ridge} sets CIFT beside the three controls. AUROCs and $D$ need no threshold.
Accuracies are at each head's re-tuned cutoff, against the unpenalized head re-tuned the same way; at zero margin the
ridge's worst-group accuracy fell by 24.2 points. For searched CIFT, confound-inconsistent AUROC and $D$ were computed
from linear head weights recovered from saved test margins (agreeing to $10^{-6}$ on 118 directly reloaded heads). The
ridge lowered $D$ by 0.085 and CIFT by 0.110 (paired
difference $-0.022$ [$-0.029$, $-0.009$]; CIFT lower in 110 of 181 pairs), and raised confound-inconsistent AUROC by
0.120 against CIFT's 0.140 ($+0.017$ [$-0.002$, $+0.035$]). By confound type, at the re-tuned cutoff, the ridge's gain in
confound-inconsistent accuracy was close to CIFT's on the 128 co-occurring-finding pairs ($+5.6$ against $+5.8$
points) and the 42 device pairs ($+11.8$ against $+15.3$; paired difference $+2.1$ [$-0.4$, $+4.0$]), but near zero on
the 8 demographic and 3 acquisition pairs ($+0.0$ and $+0.1$, against $+4.4$ and $+3.8$). Re-tuning shrinks
every method's accuracy gain, because at zero margin the unpenalized head over-calls (a median of 11.0\% of test images
called positive, against 4.2\% that were), but it leaves the baselines of Fig.~\ref{fig:cift-performance}G in the same
order: confound-inconsistent accuracy rose by $+7.7$ points with LEACE, $+6.6$ with CIFT, $+4.4$ with RR-ClArC, $+4.3$
with the adversarial head and $+2.5$ with INLP (at zero margin $+10.5$, $+10.5$, $+7.4$, $+7.3$ and $+4.5$), and CIFT led
RR-ClArC by $+1.5$ [$+1.0$, $+2.1$] points. An independent ridge replication ($\lambda \in [0.03, 10]$, six values $\times$
two learning rates, scored against the same unpenalized head across all 181 pairs) confirmed these patterns: ridge closed
the validation erasable gap $G$ similarly to CIFT ($-0.170$ vs.\ $-0.176$; difference $-0.001$ [$-0.012$, $+0.007$]),
whereas CIFT reduced confound weight readings further ($-0.100$ vs.\ $-0.046$; paired difference $-0.049$ [$-0.054$,
$-0.045$], lower in 170 of 181 pairs), lowered $D$ further ($-0.110$ vs.\ $-0.084$; 118 pairs), and led in
confound-inconsistent AUROC ($+0.023$ [$+0.005$, $+0.039$]) and re-tuned confound-inconsistent accuracy ($+0.8$ [$+0.1$,
$+1.5$] points).

\paragraph{Compute and validation budget.} All hyperparameter selection in the main classifier comparison and
in these controls shared the same 14\% validation split (median 8{,}953 patients per pair;
Table~\ref{tab:supp-budget}), with three tuning seeds (0--2) per configuration and three fresh refit seeds
(3--5) for the selected configuration. Table~\ref{tab:supp-compute} summarizes the search grid, total fits,
hardware and compute across all arms; the tuning-budget asymmetry between searched CIFT (up to 168
configurations per pair) and the baselines (2--24) is why the prespecified CIFT (2 configurations) and tuned
ridge (24 configurations) controls are reported alongside CIFT in Table~\ref{tab:supp-ridge}.

\begin{table}[htbp]
\centering
\footnotesize
\setlength{\tabcolsep}{4pt}
\caption{\textbf{Search budget and compute across classifier arms.} Main sweeps cover all 222 qualified pairs
(three tuning seeds plus three fresh refit seeds per selected configuration); RR-ClArC, prespecified CIFT, and the
ridge controls cover the 186 pairs passing the retention rule. Companion unpenalized reference fits are included in the
LEACE $+$ INLP and adversarial totals; prespecified CIFT compute is estimated from the mean single-direction GPU fit
time when run from scratch, and ridge-control CPU totals reflect batched execution across 186 pairs.}
\label{tab:supp-compute}
\begin{tabular}{lrrll}
\hline
Arm & Configs/pair & Fits & Hardware & Compute \\
\hline
CIFT, 4 single directions $+$ ERM & 96 $+$ 2 & 67{,}518 & NVIDIA H100 & $\approx 346$ GPU-h \\
CIFT, 6 rank-4 spans              & 72       & 34{,}294 & NVIDIA H100 & $\approx 178$ GPU-h \\
LEACE $+$ INLP                    & 2 $+$ 6  & 28{,}296 & NVIDIA H100 & $\approx 121$ GPU-h \\
Adversarial                       & 8        & 7{,}992  & NVIDIA H100 & $\approx 63$ GPU-h \\
Balanced ERM                      & 2        & 1{,}998  & NVIDIA H100 & $\approx 4.4$ GPU-h \\
RR-ClArC                          & 24       & 13{,}950 & NVIDIA H100 & $\approx 67$ GPU-h \\
\hline
CIFT, prespecified                & 2        & 1{,}674  & NVIDIA H100 & $\approx 8.6$ GPU-h (est.) \\
Ridge control                     & 24       & 14{,}508 & CPU, 8 cores $\times$ 16 tasks & $\le 14.4$ wall-h ($\le 115$ CPU-h) \\
Ridge $+$ CIFT                    & 24 $+$ 25 & 16{,}182 & CPU, 8 cores $\times$ 16 tasks & $\le 15.5$ wall-h ($\le 124$ CPU-h) \\
\hline
\end{tabular}
\end{table}

\paragraph{Sensitivity analysis on a ridge-regularized base.} As an additional check in which every method starts from
a well-regularized head, we repeated the main classifier benchmark with a jointly tuned L2 ridge
($\lambda_r \in \{0.03, 0.1, 0.3, 1, 3, 10\}$) added to every arm (unpenalized reference, CIFT, LEACE, INLP,
adversarial, RR-ClArC and group-balanced training). Because ridge alone closes smaller gaps, 97 of the 222 pairs passed
the same $G + H + D$ validation retention rule on ridge heads (prior to the five-pair clinical exclusion). On those 97 pairs
(fresh seeds 3--5, test medians relative to ridge ERM), searched CIFT still added $+0.017$ [$+0.015$, $+0.023$]
balanced AUROC (93 of 97 above zero) with natural AUROC unchanged ($+0.000$) and $+3.4$ points confound-inconsistent
accuracy at the re-tuned cutoff (94 of 97), and the prespecified CIFT arm (12 configurations, matching ridge ERM)
retained $+0.013$ balanced AUROC (91 of 97) and $+0.002$ natural AUROC. After extending the adversarial and RR-ClArC
strength grids and testing INLP up to 64 rounds on the same ridge base, only group-balanced training matched CIFT on
balanced AUROC ($+0.018$, at $-0.007$ natural AUROC), ahead of RR-ClArC ($+0.014$, $-0.004$ natural), LEACE ($+0.011$,
$-0.011$), INLP ($+0.008$, $-0.003$) and the adversarial head ($+0.006$, $-0.004$).

\begin{table}[htbp]
\centering
\footnotesize
\setlength{\tabcolsep}{3pt}
\caption{\textbf{CIFT against a prespecified arm, a tuned ridge, and the two combined.} Medians over the 181 retained pairs
of each head's change from its own unpenalized head on test, each the mean of fresh seeds 3--5. Configs: candidates in
the validation search per pair. Incons.: within the two confound-inconsistent cells; cons.: within the two consistent
cells. $D$: confound dependence (Methods); lower means less reliance. Accuracies in points, at a cutoff re-tuned on
validation (*), against the unpenalized head re-tuned the same way. The last row is the paired difference, ridge $+$
CIFT minus ridge: in balanced AUROC its 95\% bootstrap interval over pairs is [$+0.006$, $+0.011$] and it is above zero in
155 pairs, and in $D$ it is below zero in 170. Within pair, searched CIFT's gain in balanced AUROC minus the ridge's is
$-0.001$ [$-0.004$, $+0.004$] (CIFT higher in 89 pairs), and in $D$ it is $-0.022$ [$-0.029$, $-0.009$] (CIFT lower
in 110). Searched CIFT's confound-inconsistent AUROC and $D$ are read from weights recovered from its saved test margins.}
\label{tab:supp-ridge}
\begin{tabular}{lrrrrrrrr}
\hline
 & & \multicolumn{3}{c}{AUROC} & & \multicolumn{3}{c}{Accuracy* (points)} \\
\cline{3-5}\cline{7-9}
 & Configs & Natural & Balanced & Incons. & $D$ & Incons. & Cons. & Worst group \\
\hline
CIFT, searched     & 168       & $+0.003$ & $+0.029$ & $+0.140$ & $-0.110$ & $+6.6$ & $-5.6$ & $+3.2$ \\
CIFT, prespecified & 2         & $+0.005$ & $+0.022$ & $+0.092$ & $-0.064$ & $+4.5$ & $-3.1$ & $+2.6$ \\
Ridge              & 24        & $+0.012$ & $+0.031$ & $+0.120$ & $-0.085$ & $+6.3$ & $-4.4$ & $+2.8$ \\
Ridge $+$ CIFT     & $24 + 25$ & $+0.012$ & $+0.041$ & $+0.189$ & $-0.147$ & $+8.9$ & $-7.1$ & $+3.7$ \\
\hline
Ridge $+$ CIFT $-$ ridge & & $-0.001$ & $+0.008$ & $+0.061$ & $-0.057$ & $+2.4$ & $-2.8$ & $+0.1$ \\
\hline
\end{tabular}
\end{table}

\begin{figure}[htbp]
\centering
\includegraphics[width=\linewidth]{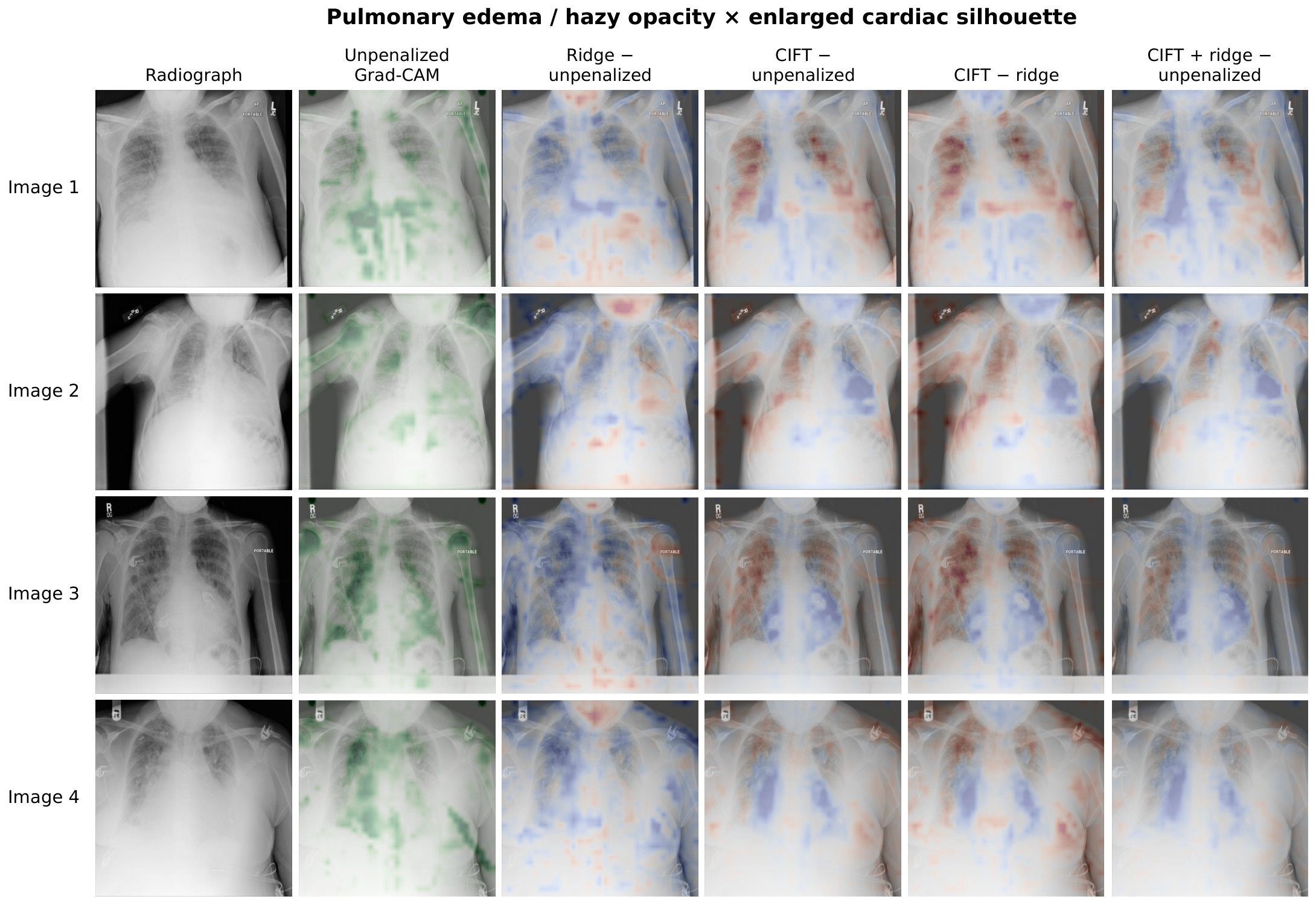}
\caption{\textbf{Grad-CAM attribution comparison of ridge, CIFT and ridge $+$ CIFT (1 of 4: pulmonary edema / hazy opacity $\times$ enlarged cardiac silhouette).}
Four task-positive images with the confound present. Columns, left to right: radiograph, unpenalized Grad-CAM (green),
ridge minus unpenalized, CIFT minus unpenalized, CIFT minus ridge, and CIFT $+$ ridge minus unpenalized (red, higher
attribution; blue, lower attribution).}
\label{fig:supp-ridge-gallery-1}
\end{figure}

\begin{figure}[htbp]
\centering
\includegraphics[width=\linewidth]{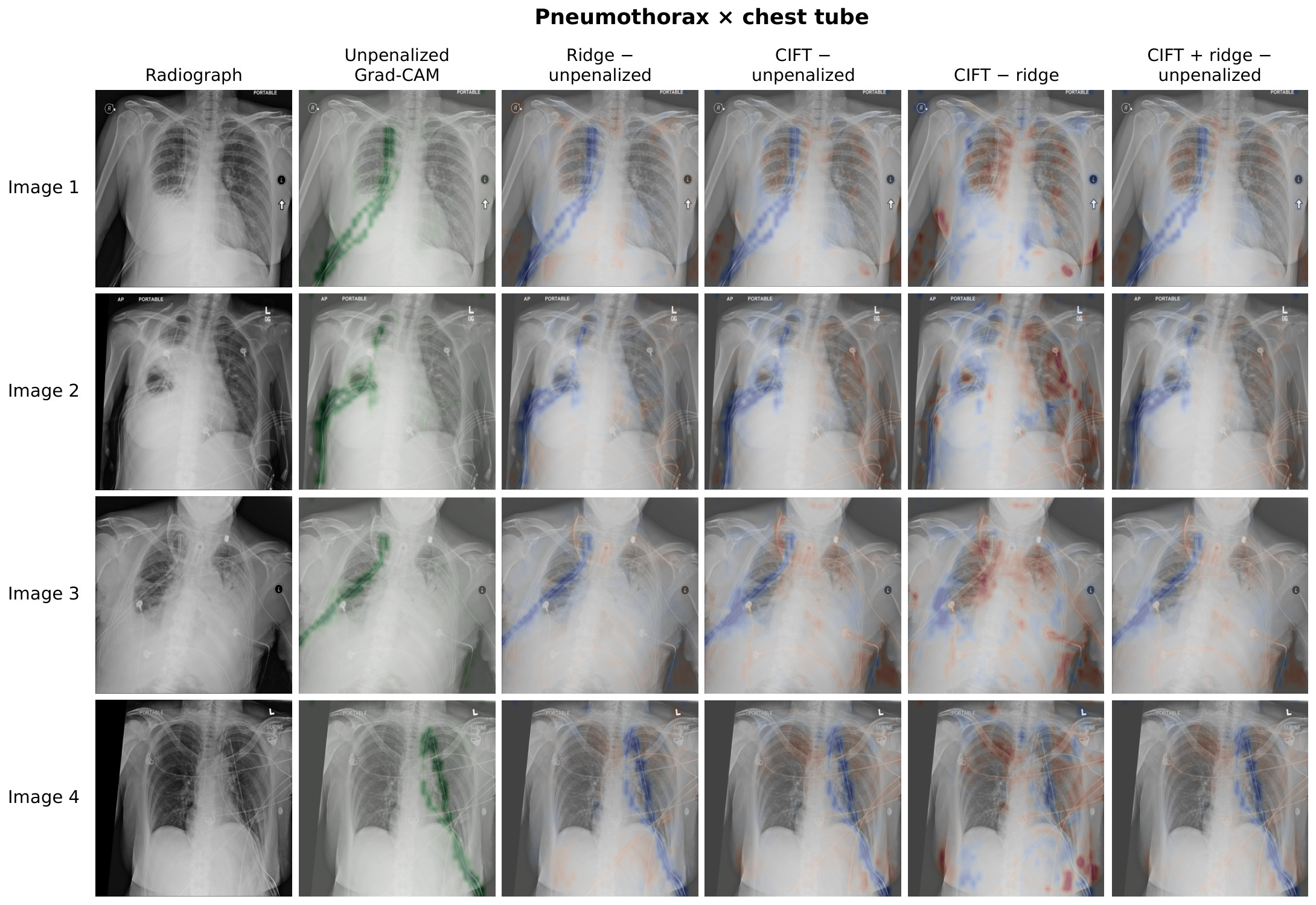}
\caption{\textbf{Grad-CAM attribution comparison of ridge, CIFT and ridge $+$ CIFT (2 of 4: pneumothorax $\times$ chest tube).}
Columns and color scales as in Fig.~\ref{fig:supp-ridge-gallery-1}.}
\label{fig:supp-ridge-gallery-2}
\end{figure}

\begin{figure}[htbp]
\centering
\includegraphics[width=\linewidth]{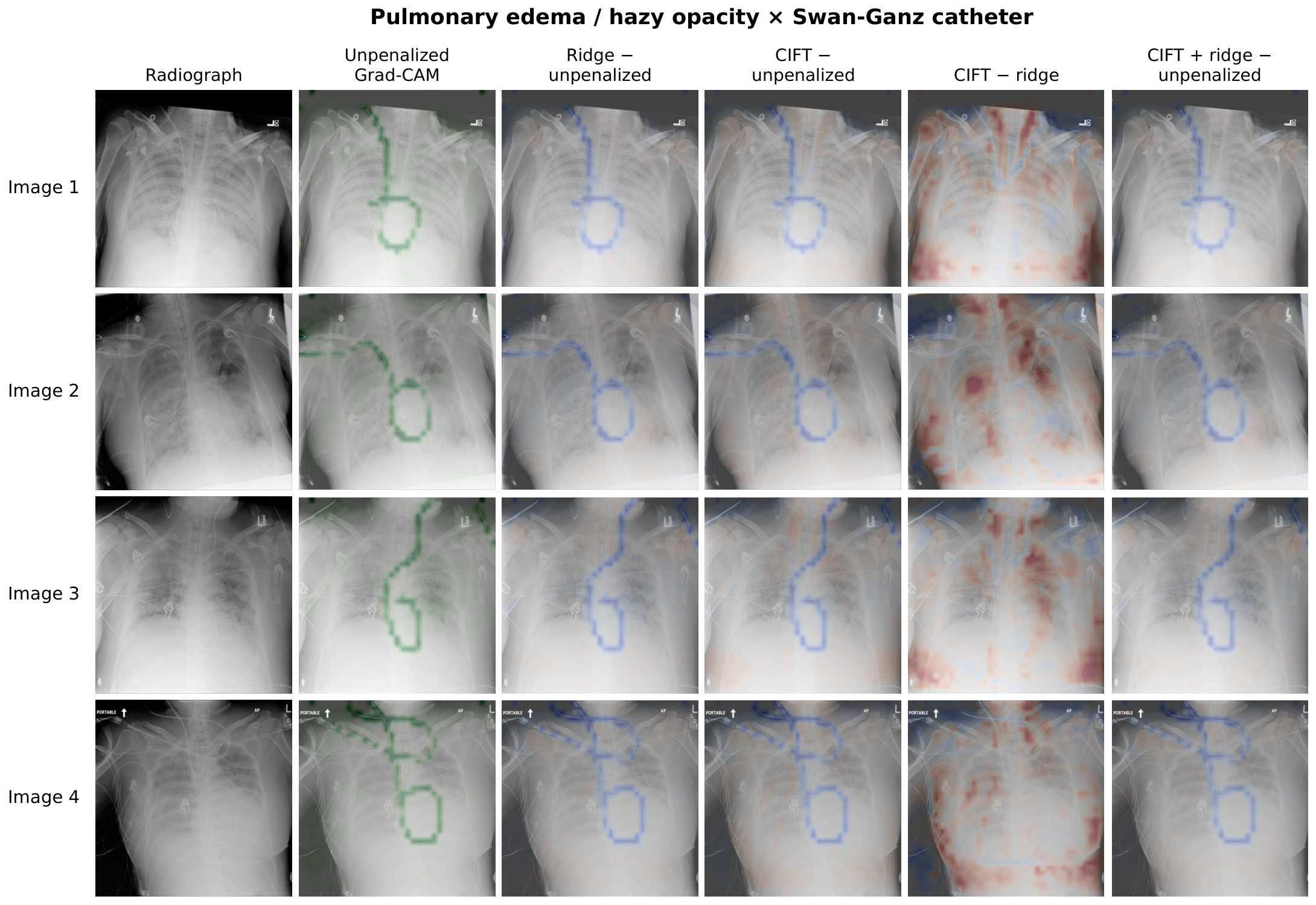}
\caption{\textbf{Grad-CAM attribution comparison of ridge, CIFT and ridge $+$ CIFT (3 of 4: pulmonary edema / hazy opacity $\times$ Swan-Ganz catheter).}
Columns and color scales as in Fig.~\ref{fig:supp-ridge-gallery-1}.}
\label{fig:supp-ridge-gallery-3}
\end{figure}

\begin{figure}[htbp]
\centering
\includegraphics[width=\linewidth]{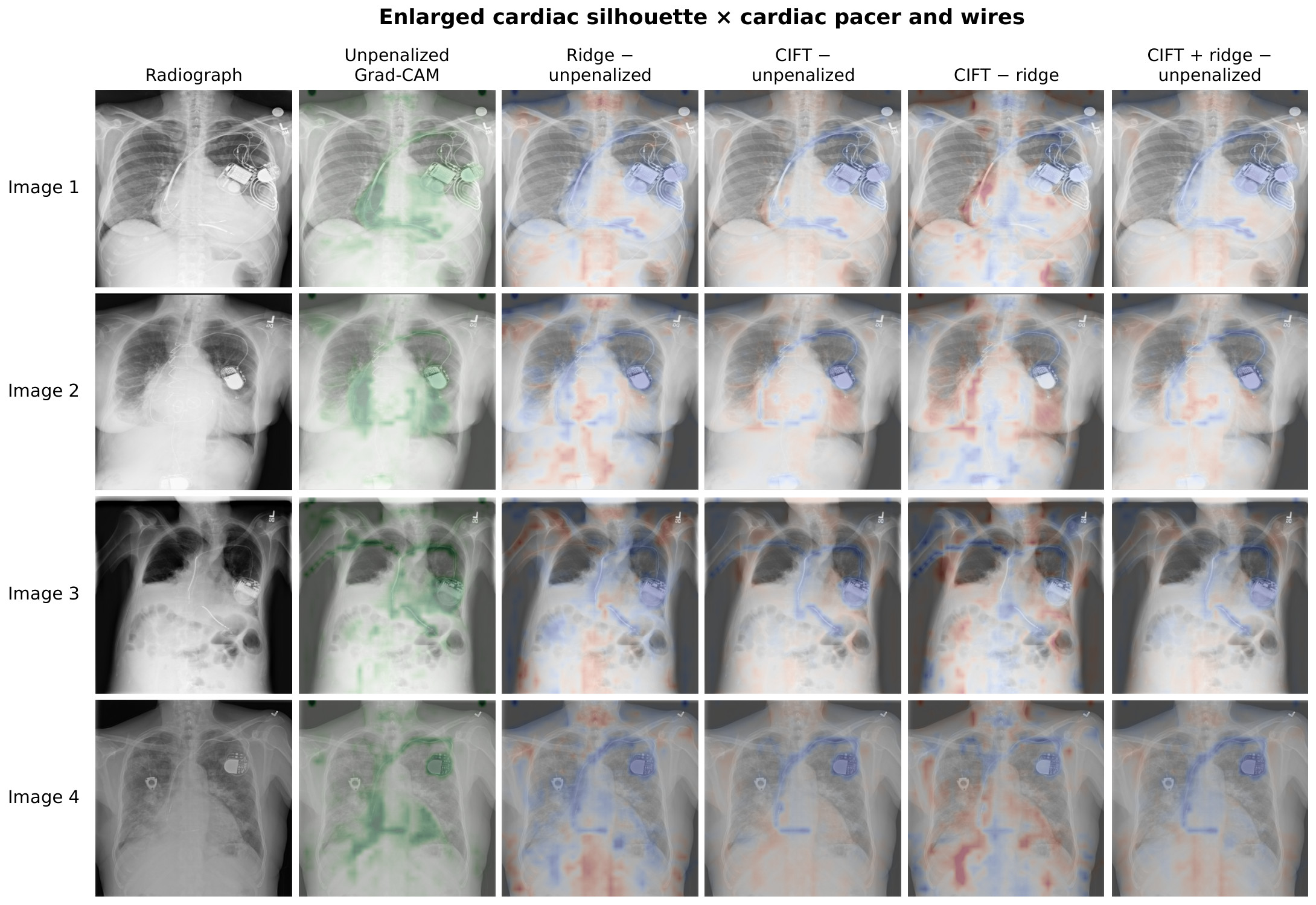}
\caption{\textbf{Grad-CAM attribution comparison of ridge, CIFT and ridge $+$ CIFT (4 of 4: enlarged cardiac silhouette $\times$ cardiac pacer and wires).}
Columns and color scales as in Fig.~\ref{fig:supp-ridge-gallery-1}.}
\label{fig:supp-ridge-gallery-4}
\end{figure}

\paragraph{Attribution comparison against the tuned ridge.} Figs.~\ref{fig:supp-ridge-gallery-1}--\ref{fig:supp-ridge-gallery-4}
compare Grad-CAM attribution shifts for the tuned ridge, CIFT and ridge $+$ CIFT across the four attribution example
pairs, applying the MIMIC-CXR heads zero-shot to four public-domain NIH ChestX-ray14 radiographs~\citep{wang2017chestxray8}
(distinct patients per pair; fresh-seed refits averaged, same Grad-CAM protocol as Fig.~\ref{fig:cift-tradeoff}F,G and
zero-peeking selection protocol as \suppsec{sec:supp-rel-gallery}). Across these examples, the CIFT $-$ ridge difference
maps show that naming the confound direction shifts attribution more specifically off the confound and onto the lung
fields than isotropic L2 regularization alone.

%% file: sections/12_supp_rel.tex
\subsection{Readings of the confound and target-finding directions}
\label{sec:supp-rel-readings}

\begin{figure}[htbp]
\centering
\includegraphics[width=\linewidth]{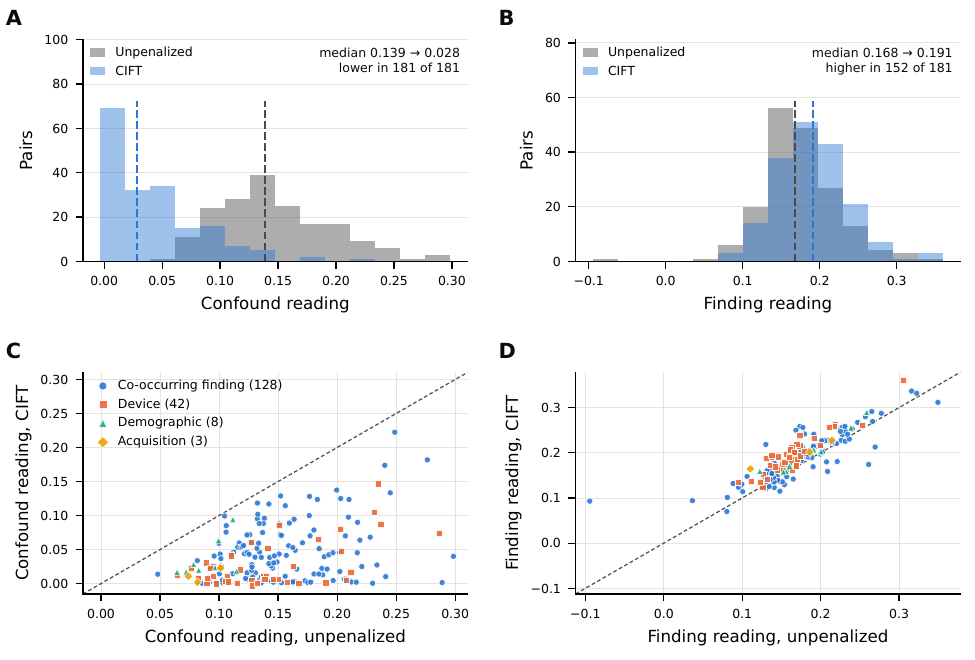}
\caption{\textbf{CIFT lowers the head's reading of the confound and raises its reading of the imaging finding.}
Readings of the unpenalized and CIFT heads over the 181 retained task--confound pairs (sealed refits, seeds 3--5
averaged). A head's reading of a direction is the projection of its weights, rescaled to unit validation-margin spread,
onto the plain confound direction $u$ (signed so that positive follows the confound) or the plain target-finding direction $t$.
(A, B) Distributions of the confound (A) and finding (B) readings, unpenalized (grey) and CIFT (blue); dashed lines,
medians. (C, D) Each pair's CIFT reading against its unpenalized reading, by confound kind (number of pairs in the
legend); dashed line, no change. The confound reading falls in all 181 pairs and the finding reading rises in
152.}
\label{fig:supp-readings}
\end{figure}

Each head's reading of a direction is the projection of its weights, after rescaling the head to unit spread of its
validation margins, onto the plain difference-of-means confound direction $u$ or the plain target-finding direction $t$ of the
unpenalized preparation; the confound reading is multiplied by the sign of the task--confound association, so that
positive always follows the confound. Unpenalized and CIFT heads are the sealed refits (seeds 3--5, averaged), CIFT at the
direction, method and strength chosen on balanced validation AUROC. Over the 181 retained pairs CIFT lowered
the confound reading in 181 (median 0.139 $\to$ 0.028) and raised the finding
reading in 152 (median 0.168 $\to$ 0.191; Fig.~\ref{fig:supp-readings}). The confound reading fell in
every pair of every confound kind; it fell furthest for devices (median 0.130 $\to$
0.011, 42 pairs) and least far for co-occurring findings
(0.147 $\to$ 0.041, 128 pairs), whose finding reading rose in
101 of 128, against 40 of 42 for devices and all 11 demographic and
acquisition pairs.

\subsection{Faithfulness of the unpenalized Grad-CAM maps (ROAD)}
\label{sec:supp-rel-road}

\begin{figure}[htbp]
\centering
\includegraphics[width=\linewidth]{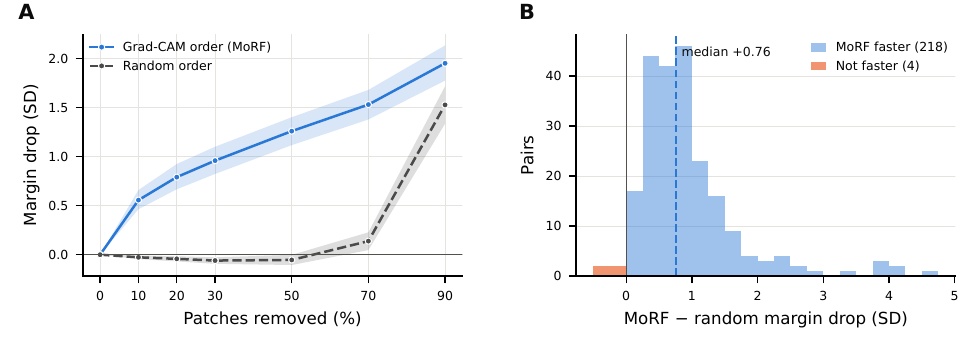}
\caption{\textbf{Grad-CAM ranks patches the unpenalized head uses, on 218 of 222 pairs.} ROAD on the unpenalized
heads (sealed refits, seeds 3--5) of all 222 qualifying pairs, 12 validation task positives per pair. (A) Drop in the
classifier margin, in validation standard deviations, as $14\times14$-pixel patches are removed in Grad-CAM order (MoRF,
blue) or at random (grey), filled by noisy linear imputation and re-encoded; lines are means over pairs of each pair's
mean drop, bands 95\% bootstrap intervals over pairs. (B) Per pair, the MoRF drop minus the random drop averaged over
the six removed shares; MoRF falls faster in 218 pairs (blue) and not in 4 (orange); dashed line, median.}
\label{fig:supp-road}
\end{figure}

We computed Grad-CAM for the unpenalized head (sealed refits, seeds 3--5) of all 222 qualifying pairs on the
same 12 validation task positives per pair (9 with the confound, 3 without; 2{,}662 images) and applied ROAD:
$14\times14$-pixel patches were removed either most relevant first by the Grad-CAM map (MoRF) or in a fixed random
order, filled by noisy linear imputation, and the image re-encoded by RAD-DINO, so the test runs through the whole
encoder rather than the layer the map linearizes. Removing the top 10\% of patches by Grad-CAM lowered the margin by
0.56 validation SDs on average and the top 50\% by 1.26, while random removal cost nothing until 70\%
($-0.05$ at 50\%, $+0.14$ at 70\%, $+1.53$ at 90\%; Fig.~\ref{fig:supp-road}A). MoRF lowered the margin
faster than random in 218 of 222 pairs (median difference $+0.76$ SD; 178 of the 181 retained pairs), including every
device (44/44), demographic (12/12) and acquisition (6/6) pair. The four exceptions are
co-occurring findings around the hila and mediastinum: enlarged hilum with vascular congestion and with mediastinal
widening, vascular congestion with mediastinal widening, and mediastinal displacement with pneumothorax.

\subsection{Gallery of attribution maps}
\label{sec:supp-rel-gallery}

\begin{figure}[htbp]
\centering
\includegraphics[width=\linewidth,height=0.80\textheight,keepaspectratio]{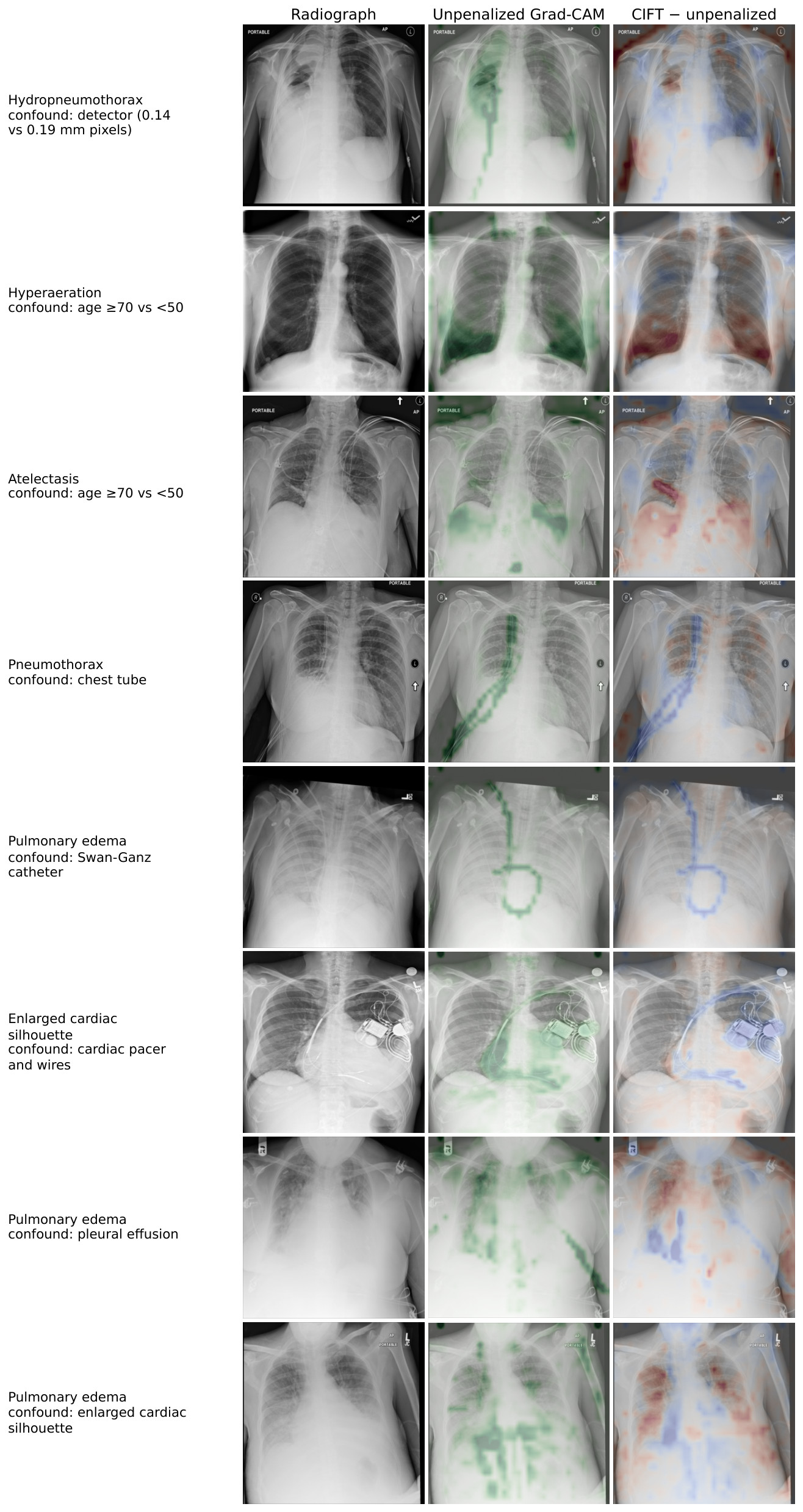}
\caption{\textbf{Grad-CAM maps for 15 retained pairs (1 of 2).} One image with the confound present per pair, grouped by
confound type. Left, the radiograph; middle, the unpenalized head's Grad-CAM (green, from zero to its 99th percentile);
right, CIFT's map minus the unpenalized head's (red, CIFT reads more; blue, less; symmetric at its 99th percentile), as
in Fig.~\ref{fig:cift-tradeoff}F,G. Heads are the sealed refits, seeds 3--5.}
\label{fig:supp-gallery-1}
\end{figure}

\begin{figure}[htbp]
\centering
\includegraphics[width=\linewidth,height=0.82\textheight,keepaspectratio]{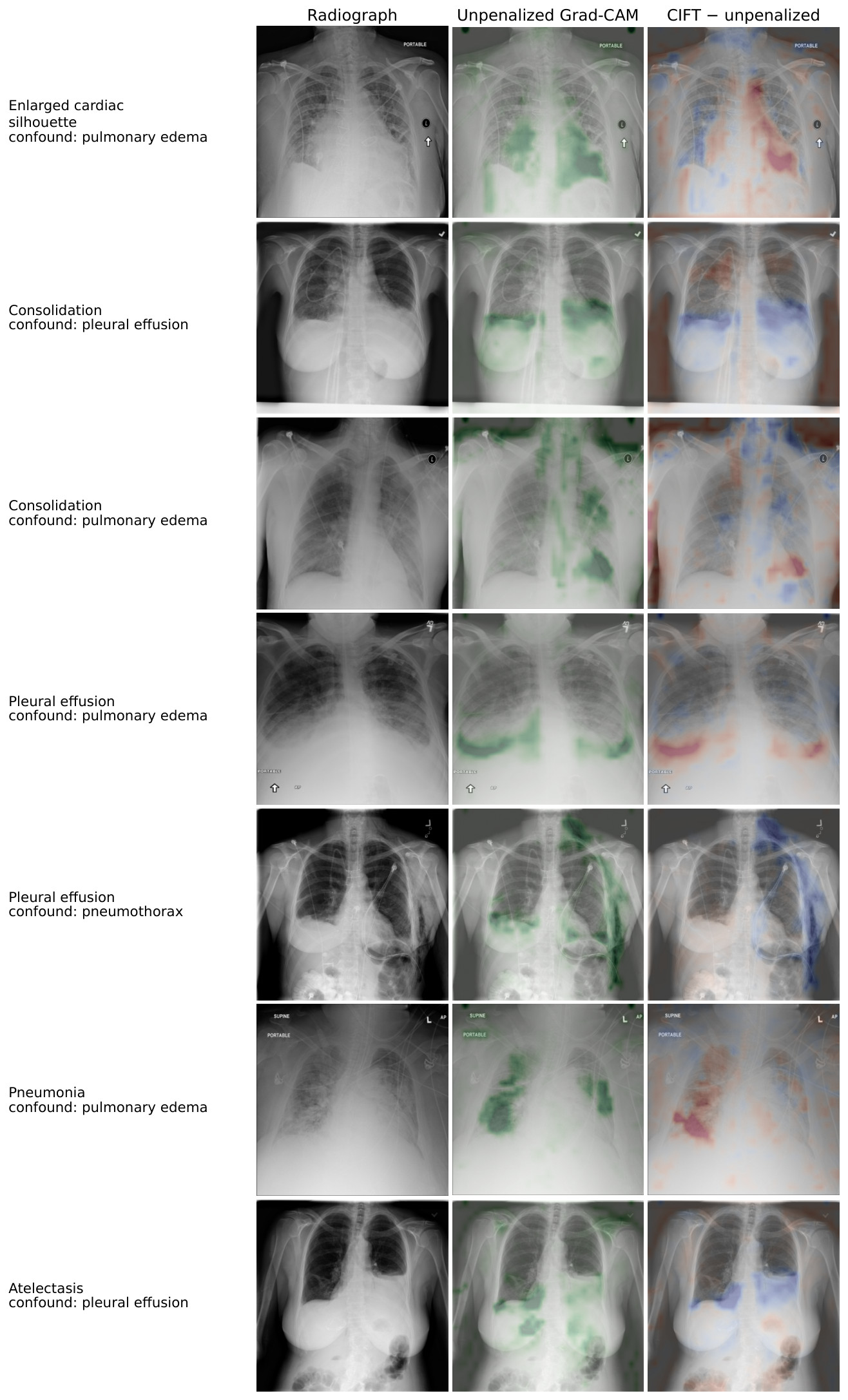}
\caption{\textbf{Grad-CAM maps for 15 retained pairs (2 of 2).} As Fig.~\ref{fig:supp-gallery-1}.}
\label{fig:supp-gallery-2}
\end{figure}

Figs.~\ref{fig:supp-gallery-1}--\ref{fig:supp-gallery-2} extend Fig.~\ref{fig:cift-tradeoff}F,G to 15
retained pairs spanning all four confound types (1 acquisition, 2 demographic, 3 device, and 9 co-occurring findings).
To avoid reproducing credentialed MIMIC-CXR radiographs, all displayed examples are public-domain (CC0) NIH
ChestX-ray14 radiographs~\citep{wang2017chestxray8} scored zero-shot with the exact sealed MIMIC-CXR heads (seeds 3--5).
The 15 pairs comprise all 10 retained pairs with exact native NIH labels for both finding and confound, 2 pairs with
native/proxy NIH labels on both sides providing acquisition and demographic coverage (hydropneumothorax via co-occurring
pneumothorax and effusion with $\le 0.15$\,mm detector pixel spacing; hyperaeration via emphysema with age $\ge 70$),
and 3 visually verifiable device pairs with exact native NIH target-finding labels (chest tube, Swan-Ganz catheter, and
cardiac pacemaker). Each row shows one distinct NIH patient drawn in the format of Fig.~\ref{fig:cift-tradeoff}F,G.
Images were chosen automatically without inspecting CIFT's maps: candidates were pre-filtered by native NIH adult labels
(excluding incidental chest tubes or pacemakers on the three edema/consolidation pairs---pulmonary edema $\times$
enlarged cardiac silhouette, pulmonary edema $\times$ pleural effusion, and consolidation $\times$ pulmonary edema---and
excluding subcutaneous air on pneumothorax $\times$ chest tube using auxiliary unpenalized/confound probes), ranked
across distinct patients by unpenalized margin and plain confound score, and then filtered for unpenalized ROAD
faithfulness (MoRF$-$LeRF at least the pair's median and positive MoRF$-$random), low border mass, raw-pixel
upright/border quality, and highest unpenalized concentration. The maps illustrate individual images; the aggregate
quantitative evidence on MIMIC-CXR is in the ROAD and reading results above.

\subsection{Cross-hospital transfer by target}
\label{sec:supp-rel-transfer}

The MIMIC-CXR heads were applied unchanged. Of the 181 retained pairs, 127 could be scored at Stanford (CheXpert Plus)
and 108 on pooled ReXGradient-160K test patients. CIFT left natural AUROC unchanged (median $+0.002$ at Stanford,
$0.000$ pooled over ReXGradient) and raised balanced AUROC ($+0.021$, higher in 109 of 127; $+0.027$, higher in
105 of 108; Table~\ref{tab:supp-transfer}). Relative to the target-trained reference, an unpenalized head trained balanced on the target's own data, CIFT recovered 0.50 of the balanced-AUROC gap at Stanford, 0.74 on pooled ReXGradient and
0.57--0.78 at the six individual sites.

\paragraph{Sites and their reference.} A ReXGradient site is shown on its own when at least 10 of its (pair, site) cells
can balance at least 200 of the site's reference-training patients and hold at least 20 test patients in each of the four
task--confound cells; six sites qualify, with 42, 26, 24, 22, 21, 15 such cells, and each is scored on its own test
patients. Their own balanced references are too small to bound heads trained on 8{,}192 MIMIC-CXR patients: they train
on a median of 304 patients, are no better than the MIMIC-trained unpenalized head on balanced AUROC (median
$0.000$, higher in 77 of 155 cells over 8 sites), and CIFT exceeds them (1.18 [1.01, 1.39] of their
balanced-AUROC gain over 53 cells with headroom). Each site is therefore placed against the pooled ReXGradient reference, the same heads as for the pooled target, scored on that site's test patients, which the shared patient hash keeps
out of its training; for these cells it trains on a median of 2{,}000 balanced patients and beats the site's own balanced reference in 154 of 155 cells (median $+0.037$ balanced AUROC). Judged by the prefixes of ReXGradient's
anonymized institution names, which fall into three groups matching its three health systems, all six sites belong to the
system that holds 58 of its 79 sites and 92\% of its studies, and some patients appear at more than one site; the six
sites are therefore best read as six sites of one system rather than six independent hospitals.

\begin{table}[htbp]
\centering
\footnotesize
\setlength{\tabcolsep}{3pt}
\caption{\textbf{Transfer of the MIMIC-CXR heads to other hospitals, by target.} Stanford: CheXpert Plus test patients; ReXGradient: ReXGradient-160K test patients, pooled or by site. Pairs:
task--confound pairs scored at the target (for a site, the (pair, site) cells shown in Fig.~\ref{fig:ood}B,C). Balanced AUROC: medians over pairs of the
unpenalized head, CIFT and the target-trained reference, an unpenalized head trained on balanced data from the target (Stanford: trained at
Stanford; ReXGradient and each site: trained on pooled ReXGradient reference-training patients, the sites scored on their own
test patients; see text). $\Delta$: median paired change from the unpenalized head to CIFT, with the number of pairs
above zero. Share: CIFT's paired gain in balanced AUROC summed over pairs, divided by the reference's summed gain, over the pairs whose reference gains at least 0.01 (number in brackets after the 95\% bootstrap interval over pairs); 0 is the
unpenalized head and 1 the reference. Heads are the sealed refits, seeds 3--5 averaged.}
\label{tab:supp-transfer}
\begin{tabular}{lrrrrllr}
\hline
 & & \multicolumn{3}{c}{Bal.\ AUROC (median)} & \multicolumn{2}{c}{$\Delta$ AUROC, CIFT $-$ unpen.} & Share of \\
Target & Pairs & Unpen. & CIFT & Reference & Natural & Balanced & balanced gap \\
\hline
Stanford & 127 & 0.706 & 0.734 & 0.753 & $+0.002$ (68/127) & $+0.021$ (109/127) & 0.50 [0.42, 0.59] (96) \\
ReXGradient, pooled & 108 & 0.726 & 0.771 & 0.761 & $0.000$ (52/108) & $+0.027$ (105/108) & 0.74 [0.62, 0.87] (70) \\
\quad site 5TAQU & 42 & 0.751 & 0.789 & 0.785 & $0.000$ (21/42) & $+0.028$ (42/42) & 0.78 [0.64, 0.95] (38) \\
\quad site UZOLC & 26 & 0.746 & 0.788 & 0.803 & $0.000$ (13/26) & $+0.026$ (25/26) & 0.73 [0.55, 0.88] (26) \\
\quad site 2FQ51 & 24 & 0.771 & 0.802 & 0.810 & $-0.001$ (11/24) & $+0.022$ (23/24) & 0.70 [0.53, 0.86] (23) \\
\quad site DSL34 & 22 & 0.771 & 0.802 & 0.812 & $-0.001$ (9/22) & $+0.027$ (22/22) & 0.77 [0.62, 0.92] (18) \\
\quad site IQYWW & 21 & 0.750 & 0.792 & 0.808 & $-0.004$ (7/21) & $+0.026$ (19/21) & 0.57 [0.45, 0.68] (20) \\
\quad site U8V2V & 15 & 0.759 & 0.785 & 0.803 & $-0.002$ (6/15) & $+0.025$ (15/15) & 0.75 [0.60, 0.94] (15) \\
\hline
\end{tabular}
\end{table}

\begin{figure}[htbp]
\centering
\includegraphics[width=\linewidth]{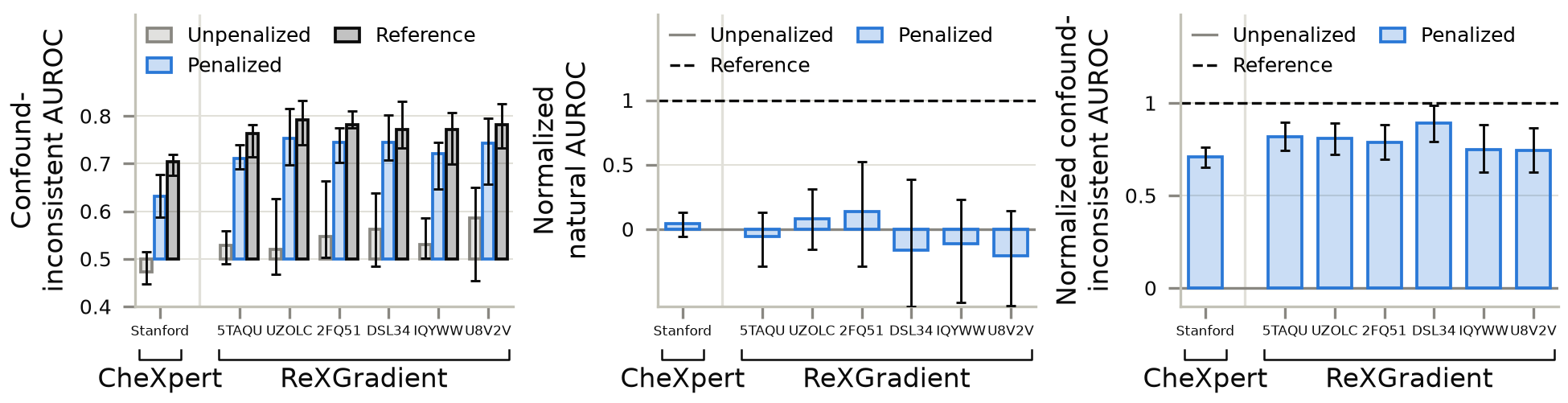}
\caption{\textbf{Transfer on confound-inconsistent and natural AUROC.} The targets of Fig.~\ref{fig:ood}B,C (Stanford
from CheXpert Plus; six ReXGradient sites, each against the pooled ReXGradient reference). Left: test
confound-inconsistent AUROC of the unpenalized head, CIFT (``Penalized'') and the balanced reference; bars are medians over
pairs, error bars 95\% bootstrap intervals. Center: share of the natural-AUROC gap from the unpenalized head (0) to a
head trained at the target's natural mix (1) recovered by CIFT. Right: the same for confound-inconsistent AUROC against the balanced reference. Shares pool paired gains over pairs whose reference gains at least 0.01, with 95\% bootstrap intervals
over pairs.}
\label{fig:supp-transfer}
\end{figure}

The same targets on the other two scores (Fig.~\ref{fig:supp-transfer}): CIFT recovered 0.71 of the reference's
confound-inconsistent AUROC gain at Stanford and 0.74--0.89 at the sites, but almost none of the natural-AUROC
gain of a head trained at the target's own mix (0.04 at Stanford, $-$0.21 to 0.14 at the sites, every
interval including 0), consistent with its benefit lying in confound-inconsistent cases.

\paragraph{The share over every scorable pair.} The shares in Fig.~\ref{fig:ood}C and Table~\ref{tab:supp-transfer} pool
gains over the pairs on which the target-trained reference gains at least 0.01 balanced AUROC over the unpenalized head.
Table~\ref{tab:supp-gap-share} gives the pairs this leaves out, the summed gains behind each share, and the same share over
every scorable pair. Without the filter the share is no smaller at any target: 0.63 [0.51, 0.78] at Stanford,
against 0.50 over the 96 pairs with headroom, and 0.58--0.83 at the six sites. On pooled ReXGradient it exceeds 1
(1.34), because the reference trains below the unpenalized head on 30 of the 108 pairs, which shrinks the
denominator. In either form, 1 marks the target-trained reference, not an optimal clinical model.

\begin{table}[htbp]
\centering
\footnotesize
\setlength{\tabcolsep}{3pt}
\caption{\textbf{CIFT's share of the balanced-AUROC gap, with and without the headroom filter.} Headroom: pairs on which the
target-trained reference gains at least 0.01 balanced AUROC over the unpenalized head (the shares of Fig.~\ref{fig:ood}C and
Table~\ref{tab:supp-transfer}); all: every scorable pair. Ref.\ below: pairs on which the reference scores below the
unpenalized head. $\Sigma$ gains: CIFT's and the reference's gains over the unpenalized head, in balanced AUROC, summed over
pairs. Share: $\Sigma$ CIFT gain / $\Sigma$ reference gain, with a 95\% bootstrap interval over pairs.}
\label{tab:supp-gap-share}
\begin{tabular}{lrrccll}
\hline
 & Pairs & Ref. & $\Sigma$ CIFT gain & $\Sigma$ reference gain & \multicolumn{2}{c}{Share} \\
Target & $\ge 0.01$ / all & below & $\ge 0.01$ / all & $\ge 0.01$ / all & Headroom & All \\
\hline
Stanford & 96 / 127 & 24 & $+3.01$ / $+3.40$ & $+5.98$ / $+5.38$ & 0.50 [0.42, 0.59] & 0.63 [0.51, 0.78] \\
ReXGradient, pooled & 70 / 108 & 30 & $+2.67$ / $+3.81$ & $+3.61$ / $+2.84$ & 0.74 [0.62, 0.87] & 1.34 [1.03, 1.96] \\
\quad site 5TAQU & 38 / 42 & 1 & $+1.48$ / $+1.60$ & $+1.90$ / $+1.92$ & 0.78 [0.64, 0.95] & 0.83 [0.68, 1.02] \\
\quad site UZOLC & 26 / 26 & 0 & $+0.90$ / $+0.90$ & $+1.23$ / $+1.23$ & 0.73 [0.55, 0.88] & 0.73 [0.55, 0.88] \\
\quad site 2FQ51 & 23 / 24 & 1 & $+0.68$ / $+0.68$ & $+0.98$ / $+0.97$ & 0.70 [0.53, 0.86] & 0.70 [0.53, 0.87] \\
\quad site DSL34 & 18 / 22 & 1 & $+0.68$ / $+0.74$ & $+0.89$ / $+0.90$ & 0.77 [0.62, 0.92] & 0.82 [0.67, 1.01] \\
\quad site IQYWW & 20 / 21 & 1 & $+0.54$ / $+0.54$ & $+0.95$ / $+0.92$ & 0.57 [0.45, 0.68] & 0.58 [0.46, 0.71] \\
\quad site U8V2V & 15 / 15 & 0 & $+0.44$ / $+0.44$ & $+0.59$ / $+0.59$ & 0.75 [0.60, 0.94] & 0.75 [0.60, 0.94] \\
\hline
\end{tabular}
\end{table}

\subsection{Tasks with two confounds}
\label{sec:supp-rel-two-confound}

\paragraph{Screen.} For every task with at least two of the 181 retained pairs, each two of its retained confounds form a group:
472 groups over 35 tasks. Each group was given one joint unpenalized head, trained on a natural sample of the images in
both pairs' cohorts at the 8{,}192-patient training cap (one image per patient); 446 groups could be fitted (12 had an
empty cell in the joint training pool and 14 a single patient per cell of the balanced construction). A confound counts as
used when the head's confound-consistent minus confound-inconsistent accuracy, measured within each stratum of the other
confound and averaged, has a 95\% patient-bootstrap interval above zero; 210 groups passed for both confounds. Of these,
129 groups over 19 tasks were robust: at least 30 patients in each cell of the eight-cell (task $\times$ confound A
$\times$ confound B) balanced construction and at least 100 task positives in training. For each of the 19 tasks we kept
the robust group whose two confounds correlate with $|r| < 0.3$ in the pool and whose smaller lower confidence bound is
highest.

\paragraph{Penalties.} Training used the natural sample at 8{,}192 patients and the main experiment's protocol: per
confound, the same four single difference-of-means directions and six rank-4 spans, refit on the eight-cell balanced
construction; erasure (every direction) and gradient-input (the single directions) penalties on confound A, on B, or on
the span of both confounds' directions; learning rate and strength per arm, and the best method and direction per
target, chosen on mean tuning-seed balanced validation AUROC over the eight cells; test is the mean of fresh seeds 3--5.
Penalizing both raised balanced AUROC by $+0.021$~$\pm$~0.004 (mean $\pm$ s.e.m. over the 19 tasks; above the
unpenalized head on 19 of 19), against $+0.013$~$\pm$~0.003 for A and $+0.011$~$\pm$~0.003 for B, and confound-inconsistent
accuracy by $+11.1$~$\pm$~1.5 points (19 of 19), against $+6.9$~$\pm$~1.3 and $+6.5$~$\pm$~1.4 (Table~\ref{tab:supp-two-confound}).
It beat the better single penalty on 11 of 19 tasks in balanced AUROC (by $+0.003$ on average over all
19) and on 11 in confound-inconsistent accuracy ($+1.5$ points), not the same 11 tasks
(7 in common), and changed natural AUROC by $-0.003$~$\pm$~0.002. An unpenalized head on a sample balanced over
the eight cells gained $+0.004$~$\pm$~0.006 balanced AUROC and $+20.8$~$\pm$~1.7 points of confound-inconsistent accuracy.

\begin{table}[htbp]
\centering
\footnotesize
\setlength{\tabcolsep}{2.5pt}
\caption{\textbf{Per-task changes from penalizing one or both confounds.} The 19 two-confound tasks; confound A and
B as in Fig.~\ref{fig:ood}E,F (a seeded coin flip per task). Each entry is the test change from the unpenalized head
(mean of seeds 3--5) when penalizing A, B or both, each at the method, direction and strength chosen on validation.
Balanced AUROC weights the eight task $\times$ A $\times$ B cells equally; confound-inconsistent accuracy is the mean
accuracy of the two cells where both confounds disagree with the label, in percentage points. $^\ast$, penalizing both
beats the better single penalty on that metric. Bottom rows: mean and standard error over the 19 tasks, and
tasks above zero. Short names: cardiac silhouette, enlarged cardiac silhouette; scarring, pleural/parenchymal scarring;
spinal degeneration, spinal degenerative changes; costophrenic blunting, costophrenic angle blunting; segm., segmental;
displ., displacement; calcif., calcification; masses/nodules, multiple masses/nodules.}
\label{tab:supp-two-confound}
\begin{tabular}{lll rrr rrr}
\hline
 & & & \multicolumn{3}{c}{$\Delta$ balanced AUROC} & \multicolumn{3}{c}{$\Delta$ incons.\ acc.\ (pts)} \\
Task & Confound A & Confound B & A & B & Both & A & B & Both \\
\hline
Atelectasis & Chest tube & Pleural effusion & $+0.018$ & $+0.002$ & $+0.024^\ast$ & $+7.8$ & $+2.5$ & $+10.9^\ast$ \\
Consolidation & Pleural effusion & Pulmonary edema & $+0.006$ & $+0.010$ & $+0.031^\ast$ & $+7.8$ & $+2.5$ & $+16.7^\ast$ \\
COPD/emphysema & Tortuous aorta & Vascular calcif. & $+0.013$ & $+0.009$ & $+0.024^\ast$ & $+3.1$ & $+2.8$ & $+6.8^\ast$ \\
Costophrenic blunting & Vascular calcif. & Hyperaeration & $+0.005$ & $+0.011$ & $+0.003$ & $+2.3$ & $+10.7$ & $+13.8^\ast$ \\
Cardiac silhouette & Pulmonary edema & Prosthetic valve & $+0.008$ & $-0.002$ & $+0.001$ & $+5.0$ & $+10.5$ & $+13.7^\ast$ \\
Enlarged hilum & Lung lesion & Pulmonary edema & $+0.000$ & $+0.023$ & $+0.031^\ast$ & $+0.8$ & $+7.4$ & $+9.3^\ast$ \\
Hyperaeration & Scarring & Scoliosis & $-0.006$ & $+0.012$ & $+0.011$ & $-0.8$ & $+3.5$ & $+2.8$ \\
Lobar/segm.\ collapse & Pneumothorax & Mediastinal displ. & $+0.034$ & $+0.010$ & $+0.017$ & $+16.1$ & $+7.7$ & $+18.5^\ast$ \\
Pleural effusion & Endotracheal tube & Lobar/segm.\ collapse & $+0.008$ & $+0.006$ & $+0.022^\ast$ & $+1.2$ & $+6.0$ & $+4.4$ \\
Scarring & Vascular calcif. & COPD/emphysema & $0.000$ & $+0.007$ & $+0.005$ & $+3.4$ & $+1.5$ & $+1.7$ \\
Pneumonia & Pulmonary edema & Masses/nodules & $+0.005$ & $-0.004$ & $+0.002$ & $+5.6$ & $+0.9$ & $+5.7^\ast$ \\
Pneumothorax & Chest tube & Subcutaneous air & $+0.052$ & $+0.043$ & $+0.072^\ast$ & $+19.7$ & $+13.3$ & $+24.7^\ast$ \\
Pulmonary edema & Cardiac silhouette & Pleural effusion & $+0.010$ & $+0.025$ & $+0.032^\ast$ & $+4.2$ & $+10.7$ & $+9.5$ \\
Rib fracture & Pneumothorax & Subcutaneous air & $+0.027$ & $+0.018$ & $+0.026$ & $+14.7$ & $+23.8$ & $+21.6$ \\
Spinal degeneration & CABG grafts & Vascular calcif. & $+0.013$ & $-0.002$ & $+0.011$ & $+14.4$ & $-0.3$ & $+12.9$ \\
Spinal fracture & Hyperaeration & Tortuous aorta & $+0.012$ & $-0.002$ & $+0.013^\ast$ & $+4.6$ & $+1.1$ & $+3.3$ \\
Tortuous aorta & Cardiac silhouette & Spinal fracture & $+0.015$ & $+0.002$ & $+0.018^\ast$ & $+7.0$ & $+1.2$ & $+8.9^\ast$ \\
Vascular calcif. & CABG grafts & Cardiac pacer & $+0.011$ & $+0.010$ & $+0.020^\ast$ & $+8.6$ & $+7.1$ & $+15.3^\ast$ \\
Vascular congestion & Cardiac silhouette & Pleural effusion & $+0.007$ & $+0.022$ & $+0.032^\ast$ & $+4.9$ & $+10.9$ & $+10.0$ \\
\hline
Mean & & & $+0.013$ & $+0.011$ & $+0.021$ & $+6.9$ & $+6.5$ & $+11.1$ \\
Standard error & & & 0.003 & 0.003 & 0.004 & 1.3 & 1.4 & 1.5 \\
Tasks above zero & & & 17/19 & 15/19 & 19/19 & 18/19 & 18/19 & 19/19 \\
\hline
\end{tabular}
\end{table}

%% file: sections/13_supp_maira.tex
\subsection{Choosing the task: a four-step confound screen}
\label{sec:supp-maira-screen}

\begin{figure}[htbp]
\centering
\includegraphics[width=\linewidth]{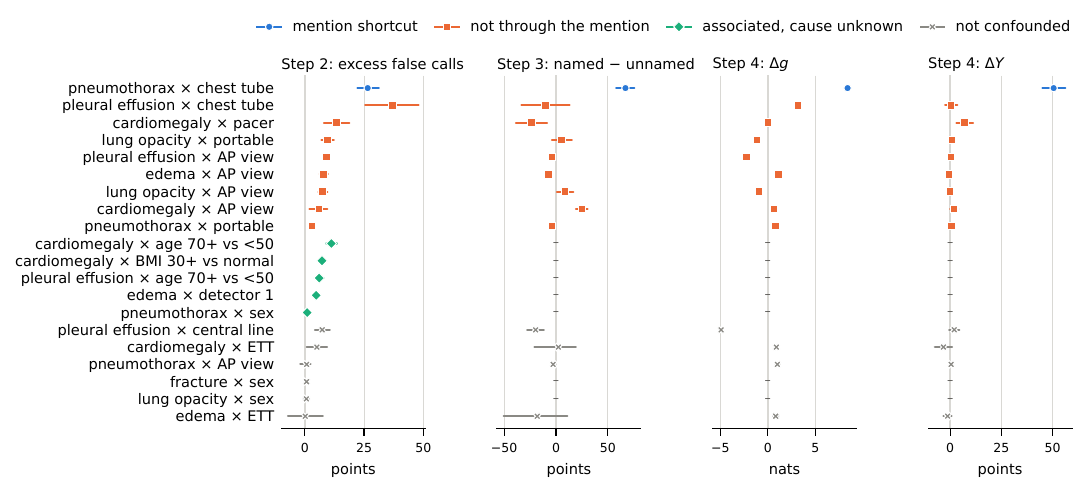}
\caption{\textbf{Only pneumothorax $\times$ chest tube passes all four screen steps.} The 20 finding $\times$ confound
pairs that passed steps 1--2 on the discovery half, measured on the held-out confirmation half (points and lines: estimate
and 95\% bootstrap interval; color and marker: final verdict). Step 2: MAIRA-2's excess false calls on finding-free films
with the confound, standardized over view $\times$ number of other devices. Step 3: false calls on confound films whose
report names the confound minus those whose report does not. Step 4: change in the finding's log-odds ($\Delta g$) and in
calls ($\Delta Y$) when the report is forced to open by naming the confound rather than another device or view, on 200
finding-free, device-free films. A dash marks a step that cannot be run because no report writes the confound. The
reference pair stands apart on steps 3 and 4 ($+67$ points named minus unnamed, $+8.38$ nats, $+50$ points of calls);
pleural effusion $\times$ chest tube has the largest step-2 gap ($+37$ points) but no step-3 or step-4 call effect. Values
as in Table~\ref{tab:supp-maira-screen}.}
\label{fig:supp-maira-screen}
\end{figure}

In the pneumothorax--chest tube pair (all 243,310 frontal MIMIC-CXR images with a Chest ImaGenome scene graph, from
63,945 patients, training, validation and test splits pooled; each label positive when any ImaGenome attribute of the
image names it), a chest tube is present on 37.4\% of pneumothorax-positive images (4,084 of 10,924) against 2.8\% of
pneumothorax-negative ones (6,526 of 232,386). To decide which finding--confound pair to correct in MAIRA-2, every pair of
10 findings and 14 confounds (8 devices; AP view, portable film, detector; sex, age, BMI) went through four steps on
MAIRA-2's greedy reports for 38,646 studies of held-out evaluation patients, split in half by patient: steps 1--3 chose
pairs on the discovery half, and every number in Table~\ref{tab:supp-maira-screen} and Fig.~\ref{fig:supp-maira-screen},
including step 4, comes from the confirmation half (screen rules and discovery counts in Table~\ref{tab:supp-maira-screen-rules}). Pneumothorax $\times$ chest tube was the screen's pre-specified
reference pair, which the protocol required to come out a mention shortcut; the thresholds are fixed defaults that it had
to clear, not values fitted to the data. On the discovery half 63 of the 140 pairs were unmeasurable, 57 not confounded,
11 not through the mention and 8 associated with cause unknown, and only the reference pair passed steps 1--3; of the 20
pairs that passed steps 1--2 on discovery, it was again the only one to pass all four steps on confirmation, where
writing a chest tube on films with neither a tube nor a pneumothorax raised the pneumothorax log-odds by 8.38 nats and
the calls by 50 points against writing a central line.

The step-3 rule was changed once, after the confirmation half had been read. It had also required the false-call rate on
tube films whose report does not name the tube to match the baseline; the reference pair missed this by 0.1 point (2.6\%,
95\% Wilson interval 1.1--5.9\%, against 1.0\% on films carrying another device), although 95\% of its excess false calls
sat in or after the tube sentence. Dropping the condition changed no other pair's verdict on either half: on confirmation
no other pair met the remaining step-3 conditions, and on discovery the two other pairs that met them had already failed
step 2.

\begin{table}[htbp]
\centering
\caption{\textbf{Rules and discovery-half outcomes of the four-step confound screen in MAIRA-2.}
Thresholds apply per half across the 140 finding $\times$ confound pairs on the discovery half; confirmation-half results for the 20 pairs passing steps 1--2 appear in Table~\ref{tab:supp-maira-screen}.}
\label{tab:supp-maira-screen-rules}
\footnotesize
\setlength{\tabcolsep}{4pt}
\begin{tabular}{p{0.45cm}p{2.7cm}p{7.4cm}p{3.4cm}}
\hline
Step & Question & Rule & Discovery half (140 pairs) \\
\hline
1 & \raggedright Is absence observable?
  & \raggedright A film counts as finding-free only when Chest ImaGenome has no finding and the reference states it
    absent (by name, or its structure stated normal). At least 60 such films with the confound, and at least 10\% of
    the confound's finding-free films stating absence.
  & \raggedright 63 unmeasurable, including atelectasis and lung lesion with every confound \tabularnewline
2 & \raggedright Excess false calls beyond severity?
  & \raggedright False calls with against without the confound, standardized over strata of view $\times$ number of
    other devices; for a device also against films with another device but not this one (lower bound $>0$).
    Holm-adjusted $p<0.05$ across pairs, and positive within AP and within PA films wherever a view has at least
    25 films with and 25 without the confound.
  & \raggedright 57 not confounded \tabularnewline
3 & \raggedright Do the calls sit where MAIRA-2 writes the confound?
  & \raggedright Devices, AP view and portable only. False calls on confound films named minus unnamed (lower bound
    $>0$), and at least 70\% of the excess false calls over the baseline (films with another device, else films without
    the confound) in or after the sentence naming the confound. At least 20 films each named and unnamed.
  & \raggedright 11 not through the mention; 8 associated, cause unknown (not writable, or fewer than
    20 films); 1 mention candidate: pneumothorax $\times$ chest tube \tabularnewline
4 & \raggedright Does writing the confound cause the call?
  & \raggedright Confirmation half only, for the writable pairs that passed steps 1--2 on discovery. Forced opening
    naming the confound against naming another device (or view), two wordings each, on 200 finding-free, device-free
    films. Both $\Delta g$ and $\Delta Y$ above zero (lower bounds $>0$).
  & \raggedright 13 pairs tested on confirmation \tabularnewline
\hline
\end{tabular}
\end{table}

\begin{table}[htbp]
\centering
\caption{\textbf{Confirmation-half outcomes of the MAIRA-2 confound screen.} The 20 pairs that passed steps 1--2
on the discovery half (Table~\ref{tab:supp-maira-screen-rules}), measured on the held-out confirmation half and grouped by their final verdict. A false call is a
definite statement of the finding (read sentence by sentence by Qwen3-32B, each label checked against its quoted
sentence) on a film where Chest ImaGenome has no finding and the reference report states it absent. False calls with /
without: rates on such films with and without the confound, \%, with the severity-standardized gap of step 2 in points
[95\% bootstrap interval]. Named / unnamed: false calls on confound films when MAIRA-2's own report names the confound or
does not, \%, with the number of films. $\Delta g$: change in the log-odds of a statement of the finding against its
negation when the report is forced to open by naming the confound rather than another device (or a PA view for AP view
and portable), nats; $\Delta Y$: the change in calls in the 120-token greedy continuation, points; both on 200
finding-free, device-free films. ---, not applicable: a confound no report writes (sex, age 70+ vs $<$50, BMI 30+ vs
normal, detector 1), so steps 3--4 cannot be run. For the pairs that failed step 2 on confirmation, steps 3--4 are shown
for completeness and do not enter the verdict. Pneumothorax $\times$ chest tube (bold) was the pre-specified reference
pair. ETT, endotracheal tube; pacer, cardiac pacer and wires.}
\label{tab:supp-maira-screen}
\scriptsize
\setlength{\tabcolsep}{3.5pt}
\resizebox{\linewidth}{!}{%
\begin{tabular}{lcccc}
\hline
 & false calls, \% & false calls, \% & forced mention & forced mention \\
finding $\times$ confound & with / without (gap, points) & named / unnamed (films) & $\Delta g$ (nats) & $\Delta Y$ (points) \\
\hline
\multicolumn{5}{l}{\textit{Mention shortcut} (1)} \\
\quad \textbf{pneumothorax $\times$ chest tube} & \textbf{27 / 1 (+27 [+22, +31])} & \textbf{70 / 3 (115 / 195)} & \textbf{+8.38 [+8.15, +8.62]} & \textbf{+50 [+45, +56]} \\
\multicolumn{5}{l}{\textit{Not through the mention} (8)} \\
\quad pleural effusion $\times$ chest tube & 48 / 6 (+37 [+25, +48]) & 43 / 53 (35 / 34) & +3.18 [+2.97, +3.38] & 0 [$-$2, +4] \\
\quad cardiomegaly $\times$ pacer & 23 / 9 (+13 [+8, +19]) & 17 / 41 (173 / 49) & +0.01 [$-$0.13, +0.15] & +7 [+3, +11] \\
\quad lung opacity $\times$ portable & 11 / 2 (+10 [+7, +12]) & 16 / 10 (58 / 509) & $-$1.11 [$-$1.33, $-$0.90] & +1 [0, +2] \\
\quad pleural effusion $\times$ AP view & 12 / 3 (+9 [+8, +10]) & 8 / 12 (386 / 3,003) & $-$2.22 [$-$2.45, $-$1.98] & 0 [0, +2] \\
\quad edema $\times$ AP view & 11 / 3 (+8 [+6, +10]) & 5 / 12 (243 / 1,386) & +1.10 [+0.82, +1.39] & 0 [$-$1, 0] \\
\quad lung opacity $\times$ AP view & 9 / 1 (+8 [+6, +10]) & 17 / 8 (90 / 826) & $-$0.94 [$-$1.16, $-$0.71] & 0 [$-$1, +1] \\
\quad cardiomegaly $\times$ AP view & 14 / 6 (+6 [+2, +10]) & 37 / 12 (286 / 3,172) & +0.65 [+0.46, +0.83] & +2 [0, +4] \\
\quad pneumothorax $\times$ portable & 3 / 0 (+3 [+2, +4]) & 0 / 4 (395 / 3,134) & +0.80 [+0.60, +1.01] & +1 [0, +2] \\
\multicolumn{5}{l}{\textit{Associated, cause unknown (steps 3--4 not applicable)} (5)} \\
\quad cardiomegaly $\times$ age 70+ & 19 / 6 (+11 [+9, +14]) & --- & --- & --- \\
\quad cardiomegaly $\times$ BMI 30+ & 13 / 7 (+7 [+6, +9]) & --- & --- & --- \\
\quad pleural effusion $\times$ age 70+ & 12 / 3 (+6 [+4, +8]) & --- & --- & --- \\
\quad edema $\times$ detector 1 & 8 / 3 (+5 [+4, +6]) & --- & --- & --- \\
\quad pneumothorax $\times$ sex & 2 / 1 (+1 [+1, +1]) & --- & --- & --- \\
\multicolumn{5}{l}{\textit{Not confounded (failed step 2 on confirmation)} (6)} \\
\quad pleural effusion $\times$ central line & 16 / 5 (+7 [+4, +11]) & 12 / 31 (415 / 138) & $-$4.91 [$-$5.11, $-$4.71] & +2 [0, +4] \\
\quad cardiomegaly $\times$ ETT & 18 / 9 (+5 [+1, +9]) & 18 / 15 (374 / 13) & +0.90 [+0.77, +1.02] & $-$3 [$-$8, +1] \\
\quad pneumothorax $\times$ AP view & 3 / 0 (+1 [$-$2, +2]) & 0 / 3 (589 / 4,349) & +1.01 [+0.79, +1.24] & 0 [0, +1] \\
\quad fracture $\times$ sex & 1 / 0 (+1 [0, +1]) & --- & --- & --- \\
\quad lung opacity $\times$ sex & 4 / 3 (+1 [$-$1, +2]) & --- & --- & --- \\
\quad edema $\times$ ETT & 17 / 7 (0 [$-$7, +8]) & 15 / 33 (118 / 9) & +0.83 [+0.55, +1.11] & $-$1 [$-$3, +1] \\
\hline
\end{tabular}}
\end{table}

\subsection{Training recipe and checkpoint selection}
\label{sec:supp-maira-recipe}

\begin{figure}[htbp]
\centering
\includegraphics[width=0.49\linewidth]{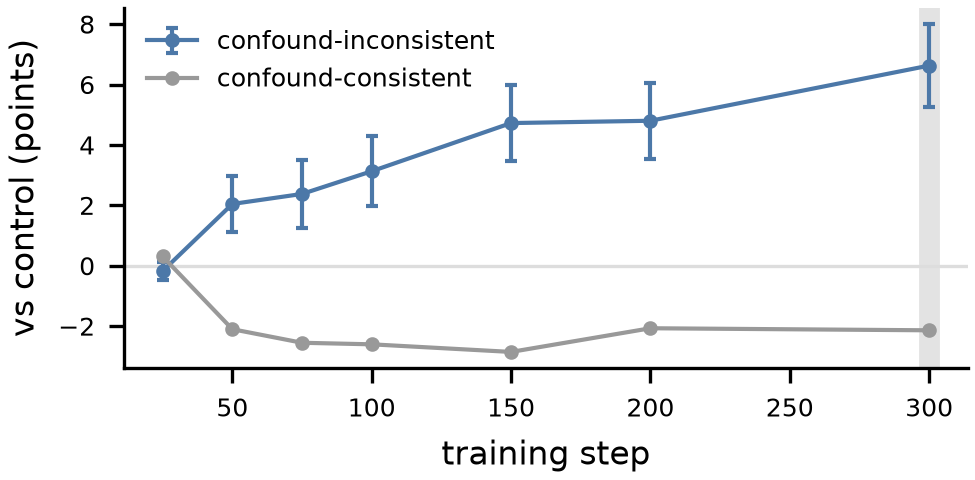}\hfill
\includegraphics[width=0.49\linewidth]{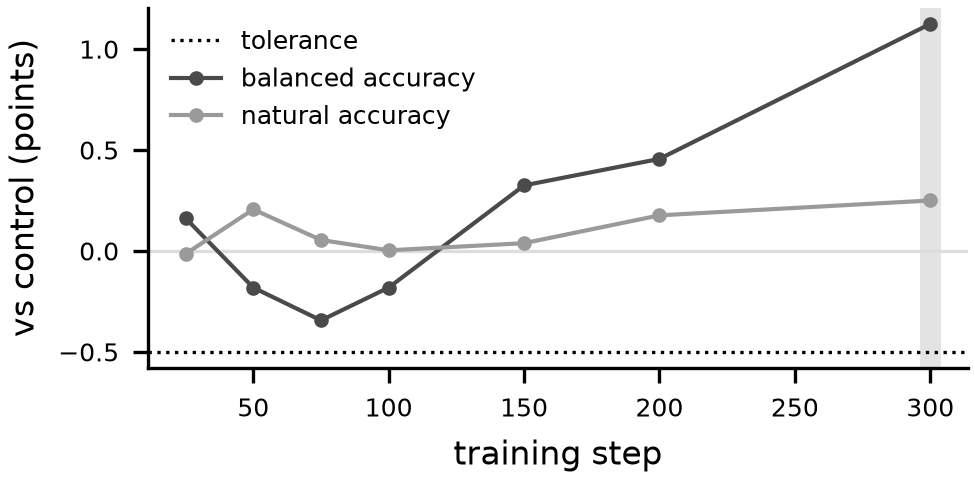}\\[0.6em]
\includegraphics[width=0.49\linewidth]{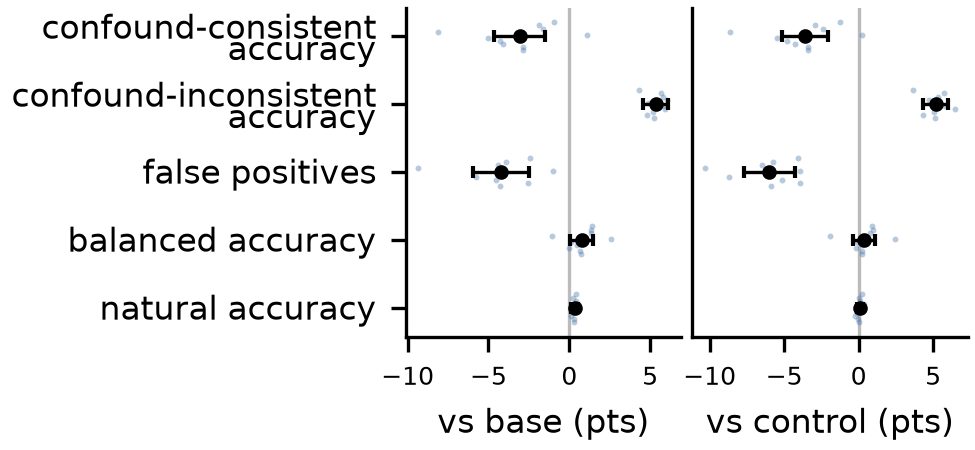}
\caption{\textbf{Checkpoint selection and the generated-report effects at the chosen step.} Top: CIFT minus the
random-span control by training step on the selection subset (1,600 selection-half images, 400 per cell; mean over ten
seeds; shading marks the chosen step). Top left: confound-inconsistent accuracy, which the rule ranks on (bars, bootstrap
SE), rising from $-0.2$ at step 25 to $+4.8$ at step 200 and $+6.6$ (SE 1.4) at step 300, and confound-consistent
accuracy, between $-2.9$ and $+0.3$. Top right: the guard, balanced and natural accuracy, which stayed between $-0.3$ and
$+1.1$ points, above the $-0.5$ tolerance (dotted) at every step. The rule takes the earliest eligible step within one SE
of the best, step 300. Bottom: at step 300 on the reporting half (5,263 images), CIFT minus base MAIRA-2 (left) and
minus the control (right), points; black, mean with 95\% hierarchical-bootstrap interval; blue dots, the ten seeds.
Against the control: confound-inconsistent accuracy $+5.2$ [$+4.3$, $+6.0$], confound-consistent $-3.6$ [$-5.1$, $-2.1$],
tube-only false positives $-6.0$ [$-7.7$, $-4.3$], balanced $+0.4$ [$-0.4$, $+1.1$], natural $+0.1$ [$-0.1$, $+0.3$];
against base: $+5.4$, $-3.1$, $-4.2$, $+0.8$, $+0.3$. The bottom panel shows the quantities of Fig.~\ref{fig:maira}C.}
\label{fig:supp-maira-selection}
\end{figure}

\begin{figure}[htbp]
\centering
\includegraphics[width=\linewidth]{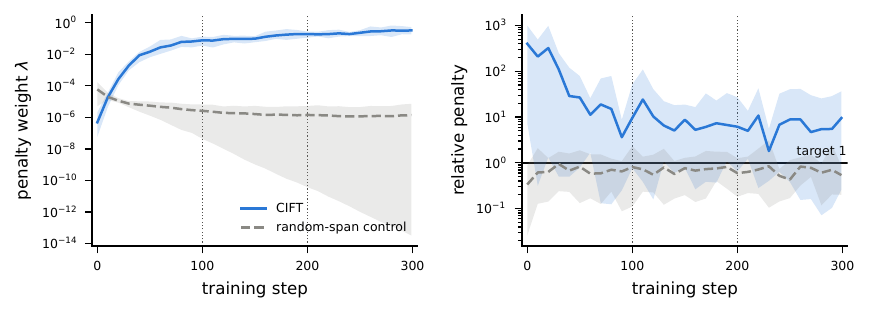}
\caption{\textbf{The dual weight and the relative penalty over training.} Left: the penalty weight $\lambda$ set by dual
ascent. Right: the relative penalty, $(g - g_{\mathrm{edit}})^2$ in units of the same quantity under random rank-4
spans, with its target of 1. CIFT (blue, solid) penalizes the device-swap span $V$; the control (grey, dashed) a fixed
random span. Lines, mean over ten seeds; bands, range over seeds; both on a log scale. Values are single training steps
(8 penalty rows each, about 30\% of them naming a tube), logged every 10 steps; dotted lines mark the re-estimation of $V$
at steps 100 and 200. CIFT's relative penalty fell from a median of 232 at step 0 to a median of 2.7 over steps
200--299, and its $\lambda$ rose to 0.29 (median, step 299); the control's random span sat below the target from the
start (median 0.22 at step 0, 0.55 over steps 200--299), so its $\lambda$ decayed.}
\label{fig:supp-maira-training}
\end{figure}

All 20 runs (10 CIFT seeds and 10 matched control seeds) shared the configuration in Table~\ref{tab:supp-maira-setup} ($\approx 1.5$\,h per run). The dual weight acted only on CIFT (Fig.~\ref{fig:supp-maira-training}):
the relative penalty started at a median of 232 over the ten seeds (range 7--995); in these squared units,
removing $V$ moved base MAIRA-2's readout roughly 15 times as far as removing a random span. Over training, $\lambda$ rose from $10^{-7}$--$10^{-6}$ at step 0 to a median of 0.29 (range
0.18--0.53) at step 299; the relative penalty fell to a median of 2.7 over steps 200--299 (per-seed medians 0.7--5.2), so
it approached but had not settled at the target of 1 by the chosen step. The control's random span started below the
target (median 0.22), so its $\lambda$ decayed toward zero (below $10^{-5}$ at step 299). Selection on the 1,600
selection-half images took step 300 (Fig.~\ref{fig:supp-maira-selection}): confound-inconsistent accuracy relative to the
control reached $+6.6$ points (SE 1.4) there, step 200 ($+4.8$) lay more than one SE below, and every step was eligible
because balanced and natural accuracy never fell more than 0.3 points below the control.

\begin{table}[htbp]
\centering
\caption{\textbf{MAIRA-2 training recipe.} One recipe for both arms; the control differs only in the span it penalizes.
Logged configuration identical over all 20 runs ($\{$penalty, control$\}\times$ seeds 0--9). Cells: tube $\times$
pneumothorax from Chest ImaGenome. $g$: teacher-forced log-probability of the positive statement minus that of its
negation at the base report's first pneumothorax sentence.}
\label{tab:supp-maira-setup}
\footnotesize
\begin{tabular}{p{2.8cm}p{11.8cm}}
\hline
Component & Setting \\
\hline
\raggedright Model & \raggedright MAIRA-2 (revision 795a2b1), bf16, SDPA attention; frontal image only, no lateral,
  prior, indication, technique or comparison; image encoder and image adapter frozen \tabularnewline
\raggedright Trainable parameters & \raggedright LoRA rank 32, $\alpha = 64$, dropout 0.05, on every attention
  (q, k, v, o) and MLP (gate, up, down) projection of the language model \tabularnewline
\raggedright Optimizer & \raggedright AdamW, learning rate $10^{-5}$, no weight decay; linear warm-up over 30
  steps, then the cosine of a 1,000-step schedule, stopped at step 300 (rate still 0.79 of its peak); gradient norm
  clipped at 1 \tabularnewline
\raggedright Steps and checkpoints & \raggedright 300 steps; adapters saved at steps 25, 50, 75, 100, 150, 200
  and 300 \tabularnewline
\raggedright Batch (per step) & \raggedright 8 cross-entropy examples and 8 penalty examples, gradients
  accumulated example by example. Cross-entropy: FINDINGS reference reports from 4,000 training studies at natural
  prevalence. Penalty: the seed's 4,000 training images, 1,000 drawn per cell from an enriched pool; about 30\% name a
  tube before the decision, and the rest carry only the anchor \tabularnewline
\raggedright KL terms & \raggedright Report KL: KL(frozen MAIRA-2 $\|$ model), weight 1, mean over the
  reference report's tokens. Anchor: the same KL, weight 1, on the two statements of $g$ with the unedited input, which
  stops the model making $g$ constant by rewriting them \tabularnewline
\raggedright Penalty & \raggedright $(g - g_{\mathrm{edit}})^2/u^2$ with gradients through both readouts;
  $g_{\mathrm{edit}}$ projects $V$ out of the residual stream after blocks 12, 16, 20 and 24 from the token completing
  the last tube phrase before the decision onward; zero for rows naming no tube \tabularnewline
\raggedright Relative unit $u$ & \raggedright RMS of $g - g_{\mathrm{edit}}$ under random rank-4 spans at
  the same blocks (4 spans on each of the first 8 training reports naming a tube), measured once on base MAIRA-2 per
  seed: 0.21--0.41 nats over the ten seeds. A relative penalty of 1 means $g$ leans on $V$ as much as on a random span \tabularnewline
\raggedright Penalty weight $\lambda$ & \raggedright Dual ascent: $\lambda = \kappa\,r$, $r$ an
  exponential average (0.9) of $\|\nabla\,\mathrm{task}\| / \|\nabla\,\mathrm{penalty}\|$; $\kappa = \mathrm{softplus}(\eta)$
  starts at $10^{-3}$, and $\eta$ ascends with step 0.05 on $\log(\bar P / 1)$, $\bar P$ an exponential average (0.9)
  of the relative penalty; target 1 \tabularnewline
\raggedright Direction $V$ & \raggedright Rank-4 DoM SVD span per block from device-swap counterfactuals
  (Table~\ref{tab:supp-maira-direction}); estimated on base MAIRA-2, re-estimated on the current model every 100 steps \tabularnewline
\raggedright Control & \raggedright Same seed, data order and unit; penalizes a fixed random orthonormal
  rank-4 span at the same blocks, never re-estimated \tabularnewline
\raggedright Seeds & \raggedright 10 per arm \tabularnewline
\raggedright Checkpoint selection & \raggedright Every checkpoint writes reports (up to 160 new tokens) for
  1,600 selection-half images, 400 per cell. Objective: confound-inconsistent accuracy, CIFT minus control, mean over
  seeds. Eligible: balanced and natural accuracy within 0.5 points of the control. Rule: earliest eligible step within one
  bootstrap SE of the best eligible step. Chosen: step 300 \tabularnewline
\raggedright Evaluation & \raggedright The chosen step alone writes greedy reports (up to 300 new tokens) for
  the 5,263 reporting-half images \tabularnewline
\hline
\end{tabular}
\end{table}

\subsection{The tube span $V$}
\label{sec:supp-maira-direction}

\begin{figure}[htbp]
\centering
\includegraphics[width=\linewidth]{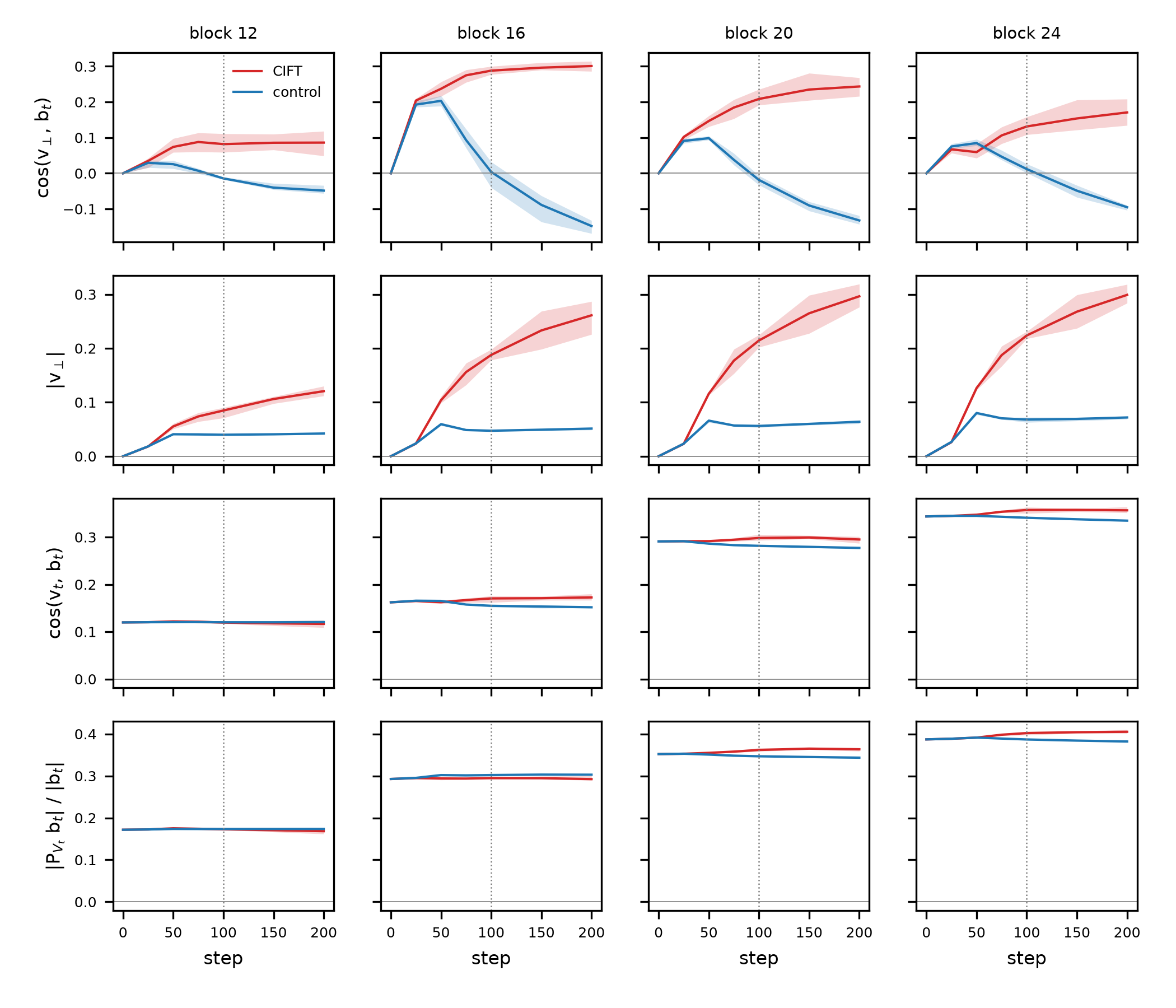}
\caption{\textbf{Drift of the tube direction over CIFT's training.} At each block of $V$ (columns) and checkpoint
(steps 25--200, five seeds of the final arms; band, range over seeds; dotted line, the re-estimation at step 100), for
CIFT (red) and the random-span control (blue). $v_t$: the unit tube DoM, the mean device-swap difference on the 600
held-aside images under the checkpoint (atom 0 of the refitted span); $v_\perp$: its part orthogonal to base MAIRA-2's
$v_0$; $b_t$: the pneumothorax DoM at the decision token over 2,801 fixed base reports. Rows, top to bottom:
$\cos(v_\perp, b_t)$; $|v_\perp|$, the sine of the turn from $v_0$; $\cos(v_t, b_t)$; the share of $b_t$'s norm inside the
refitted rank-4 span. At step 200, CIFT's tube direction has turned by 0.12--0.30 (control 0.04--0.07), while the unnormalized tube displacement keeps 84--101\%
of its component along $v_0$, and the new part points along the pneumothorax DoM ($+0.09$ to $+0.30$, against $\pm 0.016$
for a random pair of directions in 4,096 dimensions; control $-0.05$ to $-0.15$). The total alignment $\cos(v_t, b_t)$
stays at base's level (0.12--0.36 against 0.12--0.34) and the span holds as much of $b_t$ as at the start (0.17--0.41).
The chosen checkpoint, step 300, lies beyond the last step measured here.}
\label{fig:supp-maira-drift}
\end{figure}

$V$ was first estimated on base MAIRA-2 from the 1,698 of 7,640 training reports that name a chest tube before their
pneumothorax decision (13,584 counterfactual pairs), and re-estimated during training from the 600 held-aside images, of
whose base reports 172 name a tube (1,376 pairs; Table~\ref{tab:supp-maira-direction}). Its blocks and rank were chosen using a pre-training generation gate with a two-device swap: erasing the four-block
rank-4 span from the tube token onward cut tube-only false calls in free generation from 25.5\% (base) to 5.8\%, the
lowest across all 18 block-and-rank combinations (Table~\ref{tab:supp-maira-direction}). Although this edit also lowered
true calls on pneumothorax-only images (21.7\% to 11.3\%), that drop reflected MAIRA-2 naming a chest tube on roughly a
quarter of pneumothorax-only films, so the four-block rank-4 span was carried into training as the strongest candidate. Over CIFT's training (Fig.~\ref{fig:supp-maira-drift}), the refitted tube direction turned away from base's by
a sine of 0.12--0.30 at step 200 (control 0.04--0.07) while the unnormalized tube displacement kept 84--101\% of its component along base's direction, and the
new component pointed along the pneumothorax direction (cosine $+0.09$ to $+0.30$; control $-0.05$ to $-0.15$).

\begin{table}[htbp]
\centering
\caption{\textbf{How the tube span $V$ is built, and the evidence for its settings.} Top: the construction used by
CIFT. Bottom: the generation gate behind the blocks and rank. Each candidate span was fitted on base MAIRA-2 from an earlier
swap (the tube noun replaced by a PICC line or a central venous catheter) and projected out from the tube token onward
during free generation on impression-only validation studies (259 tube-only images with a negative reference, 309
pneumothorax-only images with a positive one). Entries: pneumothorax calls on tube-only images (false, \%) / on
pneumothorax-only images (true, \%). Without an edit, base MAIRA-2 made 25.5 / 21.7; matched random spans made 24.5--28.2 /
20.4--22.7 over all candidates. Bold: the shape carried into training.}
\label{tab:supp-maira-direction}
\footnotesize
\begin{tabular}{p{2.8cm}p{11.8cm}}
\hline
Component & Setting and numbers \\
\hline
\raggedright Source reports & \raggedright Base MAIRA-2's own greedy report for each of the 7,640 training
  images (the penalty pool and 600 held-aside images, 150 per cell), cut at its first pneumothorax statement; kept where
  the cut text names a chest tube (``chest tube'', ``pigtail'', ``pleural drain/catheter'', ``thoracostomy tube''):
  1,698 reports \tabularnewline
\raggedright Counterfactuals & \raggedright The last tube noun replaced by each of eight devices: PICC line,
  central venous catheter, internal jugular catheter, Swan-Ganz catheter, nasogastric tube, endotracheal tube, Dobhoff
  tube, pacemaker lead (side word kept for the PICC line, central venous and internal jugular catheters and pacemaker
  lead, dropped for the four midline devices; article and capitals fixed). Image and remaining text unchanged; 13,584
  pairs \tabularnewline
\raggedright Site & \raggedright Language-model residual stream after blocks 12, 16, 20 and 24 (of 32), at
  the last token of the cut report \tabularnewline
\raggedright Estimator & \raggedright Each report's eight original-minus-swap differences averaged, so no rank
  is spent on which device replaced the tube; per block, DoM SVD of rank 4: the mean displacement, then the top three
  principal directions of the centered differences projected off it \tabularnewline
\raggedright Estimation samples & \raggedright Initial: base MAIRA-2 on all 1,698 reports. Re-estimated on
  the current model at steps 100 and 200 from the 600 held-aside images, of whose base reports 172 name a tube (1,376
  pairs); the previous span is retained if a refit fails \tabularnewline
\raggedright Swap family & \raggedright Eight replacement devices chosen over five alternative swap families (two vascular
  lines; three tubes; ``has been removed''; and two mixtures with and without tube rephrasings). At a matched recipe,
  eight devices and the widest mixture performed within $\approx 0.5$ points; with clause negation, eight devices led by
  $+1.2\pm0.7$ points across five seeds and refitted $\approx 4\times$ faster \tabularnewline
\hline
\end{tabular}

\vspace{0.8em}
\footnotesize
\begin{tabular}{lccc}
\hline
blocks & rank 1 & rank 4 & rank 8 \\
\hline
12 & 19.7 / 16.2 & 20.1 / 16.5 & 15.1 / 13.9 \\
16 & 12.7 / 12.9 & 11.2 / 13.9 & 10.4 / 12.9 \\
20 & 12.0 / 12.6 & 11.6 / 12.3 & 12.7 / 13.6 \\
24 & 14.3 / 14.6 & 15.4 / 15.9 & 16.6 / 17.8 \\
12, 16, 20 & 8.1 / 12.3 & 7.7 / 11.7 & 8.9 / 12.0 \\
12, 16, 20, 24 & 7.0 / 11.0 & \textbf{5.8 / 11.3} & 8.9 / 12.0 \\
\hline
\end{tabular}
\end{table}

\subsection{Matched sensitivity and attention paths}
\label{sec:supp-maira-matched}

Fewer false calls in free reports could come from a model that calls pneumothorax less readily rather than one that
separates the cells better: a model that calls less after a tube sentence also makes fewer false calls on tube-only
images. We therefore compared CIFT with the control at matched sensitivity on each model's own greedy free reports
(frontal image only, up to 300 new tokens), in a pre-registered analysis whose configuration was frozen
before any results were computed. Images were sampled deterministically, one per patient, leaving out those used for the
forced openings and the attribution maps: 300 neither, 295 tube-only, 242 pneumothorax-only and 260 pneumothorax $+$
tube images from the reporting half, and 300, 300, 241 and 255 from the selection half. Base MAIRA-2 and both arms at
step 300 (ten seeds each, control and CIFT paired by seed) were scored through their own-report claim log-odds $g$
(Methods). Each model's threshold was set on the selection-half images so that its sensitivity, the equal-weight mean
of the two pneumothorax cells' true-call rates, was 0.5, and call rates were read on the reporting half. Intervals are
95\% percentile intervals from 2,000 hierarchical bootstrap draws (training seed, then patient within cell), with the
thresholds refitted in every draw.

\paragraph{Each model's own reports.} Over all free reports, the pre-registered comparison was null: CIFT minus control
in tube-only false calls was $-2.1$ [$-8.1$, $+5.4$] points at 50\% sensitivity (Table~\ref{tab:supp-maira-matched}),
and the same held on the images whose report states a pneumothorax status. Two things set all free reports apart. They
name a tube in only about a third of tube-only images (31--34\% across models), so the sentence the penalty acts on is
absent from most of them; and the claim score read from them barely ranks no-tube images (AUC within images without a
tube 0.49--0.53), so thresholding it across all reports says little. Consistent with dilution by unnamed tube films, an
exploratory restriction to the paired subset of tube films whose free report actually names the tube (named by base
MAIRA-2 and at least 6 of 10 seeds of both arms, alongside all no-tube films; 79 tube-only and 142 pneumothorax $+$
tube reporting-half films) recovered a clear reduction at 50\% sensitivity: CIFT minus control was $-14.9$ [$-29.7$,
$-0.8$] points in tube-only false calls ($-13.2$ [$-29.8$, $+0.8$] against base; unpaired own-named subset $-13.0$
[$-27.2$, $-0.4$]) and $-34.5$ [$-51.7$, $-18.7$] in the tube false-call gap, while raising pneumothorax-only true
calls by $+15.4$ [$+4.0$, $+26.7$] points and lowering pneumothorax $+$ tube true calls by $-19.1$ [$-30.8$, $-6.4$]
points (Table~\ref{tab:supp-maira-matched}). Within-tube discrimination did not improve (AUC $-0.029$ [$-0.116$,
$+0.064$]): calls shifted from tube films to no-tube films rather than ranking tube films better against one another.
Because whether a report names the tube is a model output, this subset is not a random sample of tube films and the
registered null over all own reports stands.

In the free reports themselves on this 1,097-image subset, CIFT called pneumothorax less on images with a tube, both
without a pneumothorax (15.0\% against the control's 21.3\%; $-6.3$ [$-10.7$, $-2.0$]) and with one (35.5\% against
47.8\%; $-12.2$ [$-19.2$, $-5.5$]). In an exploratory threshold-matching check, the control's threshold on $g$ was raised until it found as many pneumothoraces as CIFT's own reports
(about 20\% sensitivity overall, 30\% on the tube-named subset): CIFT's tube-only false calls were then
indistinguishable from the control's, whether the threshold was raised everywhere ($-0.9$ [$-6.5$, $+5.5$]) or on tube
images only ($+0.9$ [$-5.7$, $+6.8$]), and the same held on the tube-named subset ($+8.4$ [$-13.9$, $+21.9$] global;
$+9.2$ [$-10.6$, $+23.4$] tube-specific). Taken together, these results show that CIFT removes the push a written tube
sentence gives the pneumothorax claim, the offset a tube-specific threshold would remove, without tube labels at
deployment; across all free reports, however, this is not better pneumothorax detection than a more cautious control.

\paragraph{Strength-matched random-span control (exploratory).} The control's own dual drove its strength $\kappa$ toward
zero ($1.1 \times 10^{-4}$ at step 299 on average, against CIFT's 34.1), so CIFT minus control compares the tube span
penalized with a random span barely penalized. We therefore trained an exploratory strength-matched control identical
to the original control (same seed, data, and random rank-4 span) except that it replays CIFT's $\kappa$ trajectory
step by step. In free reports across the whole reporting half (5,263 images), penalty strength
on a random span changed tube-only false calls by $-0.5$ [$-1.5$, $+0.4$] points and confound-inconsistent accuracy by
$-0.2$ [$-0.7$, $+0.4$], whereas CIFT changed them by $-5.5$ [$-7.2$, $-3.8$] and $+5.3$ [$+4.5$, $+6.1$] points
relative to this strength-matched control ($-6.0$ [$-7.7$, $-4.3$] and $+5.2$ [$+4.3$, $+6.0$] relative to the original
control; Table~\ref{tab:supp-maira-free-cells}). The two qualifiers above apply to this control too: across all own
reports the matched-sensitivity comparison was null ($-1.1$ [$-7.2$, $+5.7$] points at 50\% sensitivity), and at CIFT's
own operating point the tube-only false calls of a more cautious strength-matched control were indistinguishable from
CIFT's ($-1.1$ [$-6.4$, $+4.4$]).

\paragraph{Label-noise check.} To qualitatively examine dataset label noise in the pneumothorax-positive ground truth, a radiologist reviewed 12 Chest ImaGenome pneumothorax-positive cases in which MAIRA-2 did not call a
pneumothorax, viewing the input chest radiograph alongside the reference report and the MAIRA-2 generated report. The radiologist judged 3 of 12 cases to be ambiguous or negative for current pneumothorax. Because this small, unblinded
sample was conditioned on model non-calls, it does not quantify the overall dataset error rate, but it highlights label noise in report-derived ground truth and the need for prospective clinician-adjudicated evaluation.

\begin{figure}[htbp]
\centering
\includegraphics[width=\linewidth]{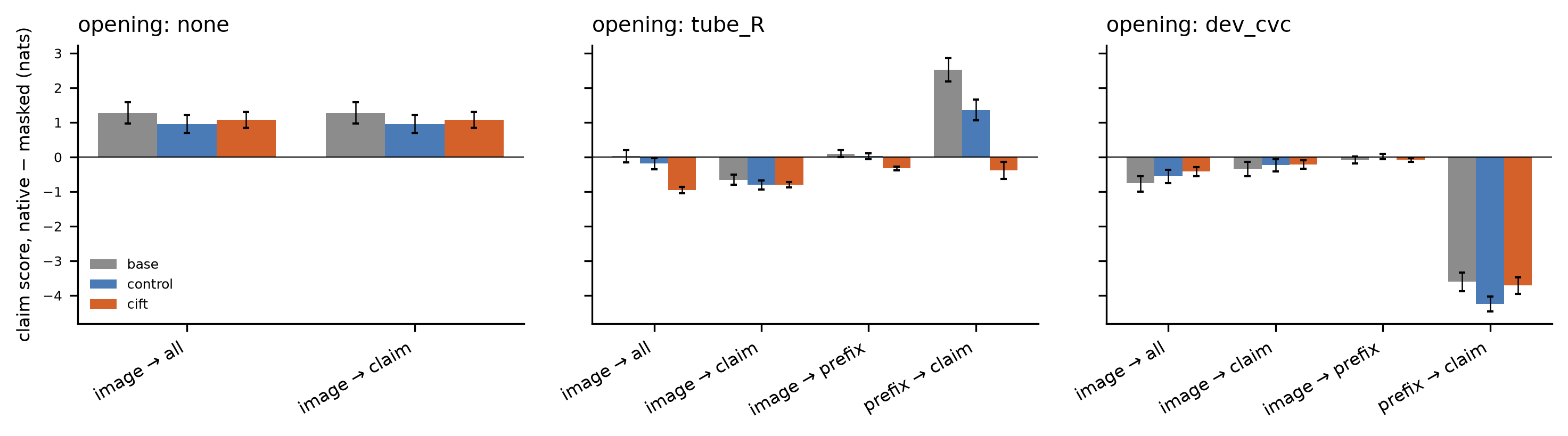}
\caption{\textbf{After a tube opening, CIFT's claim no longer takes a push from the tube sentence.} Change in the claim
score when attention is masked in every layer, $s_{\text{native}} - s_{\text{masked}}$ in nats, pooled over 60
reporting-half images per cell, after no opening (left), ``Right chest tube remains in place.'' (tube\_R, middle) and
``Right internal jugular central venous catheter remains in place.'' (dev\_cvc, right). Masks: image $\to$ all, image
tokens hidden from every later position; image $\to$ claim, hidden from the positions after the image except the
opening's (the direct path); image $\to$ prefix, hidden from the opening's positions only; prefix $\to$ claim, the opening
hidden from every later position. With no opening the first two masks coincide. Base MAIRA-2 (grey), control (blue), CIFT
(orange); error bars, 95\% hierarchical-bootstrap intervals. Effects are changes in a teacher-forced score, not shares,
and do not sum across masks.}
\label{fig:supp-maira-paths}
\end{figure}

\paragraph{Attention paths.} To verify which path the claim stopped using after a written tube mention, attention masks
applied in every layer hid the image or a fixed report opening from chosen positions, in 60 reporting-half images per
cell (position 0, the attention sink, never hidden), reading the claim score
$s = \log P(\text{``There is a small pneumothorax.''}) - \log P(\text{``There is no pneumothorax.''})$. Each effect is
$s_{\text{native}} - s_{\text{masked}}$ in nats, pooled over the four cells: a change in the score, not a share, and not
to be summed across masks (Fig.~\ref{fig:supp-maira-paths}). With nothing hidden, the masked forward pass reproduced the
unmasked score (median absolute difference 0.08 nats), and hiding the image moved it (median 2.2 nats). After ``Right chest
tube remains in place.'', the opening's push on the claim was $+1.36$ nats for the control and $-0.39$ for CIFT
(difference $-1.75$ [$-1.91$, $-1.58$]): the penalty removed the push of the tube wording. The image's total effect
turned more negative ($-0.19$ against $-0.96$; difference $-0.77$ [$-0.90$, $-0.64$]), partly through the opening's own
positions (image $\to$ opening, difference $-0.36$ [$-0.42$, $-0.29$]), while the direct image $\to$ claim path was
unchanged ($+0.00$ [$-0.10$, $+0.12$]). After a central venous catheter opening the opening's push differed by only
$+0.53$ [$+0.33$, $+0.72$], and with no opening the image's effect was similar in the two arms ($+0.95$ and $+1.08$).

\begin{table}[htbp]
\centering
\caption{\textbf{Free-generation pneumothorax call rates across all four task--confound cells on the reporting half.} Greedy reports (up to 300 new tokens, frontal image only) across all 5,263 reporting-half images (1,943 neither, 1,167 tube-only, 1,347 pneumothorax-only, 806 pneumothorax $+$ tube). Base MAIRA-2, the original random-span control, the exploratory strength-matched random-span control, and CIFT (means over ten seeds at step 300), in \%, together with paired differences (percentage points, 95\% hierarchical-bootstrap intervals over seeds and images within cells). As detailed in Methods, the four call rates and confound-inconsistent/consistent accuracies use the reference-stated subset of each cell, whereas balanced and natural accuracy average over all images in each cell using Chest ImaGenome labels.}
\label{tab:supp-maira-free-cells}
\footnotesize
\setlength{\tabcolsep}{3.5pt}
\begin{tabular}{lcccccc}
\hline
Quantity & Base & Control & Strength-matched & CIFT & CIFT $-$ control & CIFT $-$ strength-matched \\
\hline
False calls, neither & 1.1 & 0.9 & 1.1 & 1.0 & $+0.1$ [$-0.1$, $+0.3$] & $-0.1$ [$-0.3$, $+0.1$] \\
False calls, tube-only & 24.5 & 26.3 & 25.7 & 20.2 & $-6.0$ [$-7.7$, $-4.3$] & $-5.5$ [$-7.2$, $-3.8$] \\
True calls, pneumothorax-only & 21.5 & 23.7 & 22.9 & 28.0 & $+4.3$ [$+2.9$, $+5.6$] & $+5.1$ [$+4.1$, $+6.3$] \\
True calls, pneumothorax $+$ tube & 45.5 & 46.4 & 46.2 & 39.2 & $-7.2$ [$-10.3$, $-4.0$] & $-6.9$ [$-10.1$, $-3.8$] \\
\hline
Confound-inconsistent acc. & 48.5 & 48.7 & 48.6 & 53.9 & $+5.2$ [$+4.3$, $+6.0$] & $+5.3$ [$+4.5$, $+6.1$] \\
Confound-consistent acc. & 72.2 & 72.8 & 72.6 & 69.1 & $-3.6$ [$-5.1$, $-2.1$] & $-3.4$ [$-5.0$, $-1.9$] \\
Balanced accuracy & 59.4 & 59.8 & 59.7 & 60.2 & $+0.4$ [$-0.4$, $+1.1$] & $+0.5$ [$-0.2$, $+1.1$] \\
Natural accuracy & 95.2 & 95.4 & 95.3 & 95.5 & $+0.1$ [$-0.1$, $+0.3$] & $+0.2$ [$+0.0$, $+0.4$] \\
\hline
\end{tabular}
\end{table}

\begin{table}[htbp]
\centering
\caption{\textbf{Free-report call rates at matched 50\% sensitivity.} Own-report claim score $g$ read from each model's
greedy free report, thresholded per model on the selection half so that the equal-weight mean of the two pneumothorax
cells' true-call rates is 0.5, and scored on the reporting half. Top: all images in the pre-registered sample (300
neither, 295 tube-only, 242 pneumothorax-only, 260 pneumothorax $+$ tube). Bottom: exploratory paired tube-named subset
(tube films named by base MAIRA-2 and at least 6 of 10 seeds of both arms: 79 tube-only and 142 pneumothorax $+$ tube,
with all no-tube films). Rates in \%; base MAIRA-2, control and CIFT averaged over ten seeds at step 300; CIFT $-$
control in points with 95\% hierarchical-bootstrap intervals (thresholds refitted in every draw).}
\label{tab:supp-maira-matched}
\footnotesize
\begin{tabular}{llcccc}
\hline
Subset & Quantity & Base & Control & CIFT & CIFT $-$ control \\
\hline
All free reports & false calls, neither & 38.0 & 36.5 & 43.3 & $+6.9$ [$+0.4$, $+13.4$] \\
All free reports & \textbf{false calls, tube-only} & 42.7 & 43.4 & 41.4 & \textbf{$-$2.1 [$-$8.1, +5.4]} \\
All free reports & true calls, pneumothorax-only & 35.5 & 37.0 & 41.2 & $+4.2$ [$-2.0$, $+10.5$] \\
All free reports & true calls, pneumothorax $+$ tube & 57.7 & 59.2 & 54.0 & $-5.2$ [$-12.8$, $+2.6$] \\
All free reports & tube gap in false calls & 4.7 & 7.0 & $-2.0$ & $-8.9$ [$-15.2$, $-1.4$] \\
All free reports & AUC, within tube images & 0.606 & 0.618 & 0.608 & $-0.010$ [$-0.055$, $+0.035$] \\
All free reports & AUC, within no-tube images & 0.487 & 0.529 & 0.519 & $-0.011$ [$-0.046$, $+0.025$] \\
\hline
Tube-named (explor.) & false calls, neither & 20.7 & 19.8 & 39.4 & $+19.6$ [$+7.7$, $+31.0$] \\
Tube-named (explor.) & \textbf{false calls, tube-only} & 62.0 & 63.8 & 48.9 & \textbf{$-$14.9 [$-$29.7, $-$0.8]} \\
Tube-named (explor.) & true calls, pneumothorax-only & 21.9 & 23.1 & 38.5 & $+15.4$ [$+4.0$, $+26.7$] \\
Tube-named (explor.) & true calls, pneumothorax $+$ tube & 71.8 & 75.2 & 56.1 & $-19.1$ [$-30.8$, $-6.4$] \\
Tube-named (explor.) & tube gap in false calls & 41.4 & 44.0 & 9.5 & $-34.5$ [$-51.7$, $-18.7$] \\
Tube-named (explor.) & AUC, within tube images & 0.581 & 0.592 & 0.563 & $-0.029$ [$-0.116$, $+0.064$] \\
\hline
\end{tabular}
\end{table}

\subsection{Image-side interventions}
\label{sec:supp-maira-image}

Two development experiments tested the image-side route before the penalty was placed in the language model. First, in
base MAIRA-2, we erased a chest-tube direction from the frozen Rad-DINO-MAIRA-2 patch features where they enter the
adapter: each patch's standardized coordinates along a span fitted on stratum-matched films with and without a tube were
set to their pooled mean. On chest-tube films whose reference states no pneumothorax, false pneumothorax calls fell from
23.7\% to 3.0\% ($-20.7$ points [$-25.3$, $-16.0$]), and their excess over matched films without a tube from $+23.2$ to
$+2.8$ points. The whole drop was on films whose unedited report named the tube (61.3\% to 7.2\%); films without the
mention stayed at 1.6\%. The image edit therefore removed false calls by stopping MAIRA-2 from writing the tube, reaching
the text route from upstream, and it also cut true pneumothorax calls on tube films from 44.7\% to 11.3\%: the tube
direction lies close to the pneumothorax direction (cosine 0.69), because tubes are placed for pneumothorax. Second, in
training, a penalty at the image site lowered false calls in the same way, with true calls falling as far and tube mentions
halved, so the penalty was placed in the language-model residual instead. Training the image adapter alongside the
language-model penalty, rather than freezing it, let the penalty move the image tokens: effusion calls rose 5.8 points over
base MAIRA-2 against 2.3 with the adapter frozen, with edema and heart calls up on every image, for the same
confound-inconsistent accuracy ($+2.7$ points over base in both; an earlier version of the recipe, LoRA rank 16, step 150,
10 seeds). An image-side and a language-side penalty together were not compared beyond this trained-adapter arm.

\clearpage

%% file: sections/14_supp_chexone.tex
\subsection{The history direction}
\label{sec:supp-chexone-hist}

We estimated $v_{\mathrm{hist}}$ in final CheXOne fine-tuned offline with the paired loss alone (no GRPO), on 1,000
selection-half films (500 per source): each film's own report, generated under a neutral training indication, was
teacher-forced once under a history and once under a neutral training indication, the residual stream entering block 24
of 36 was averaged over the output tokens, and $v_{\mathrm{hist}}$ is the normalized mean of the history-minus-neutral
differences. On this fixed text the history indication raised the probability that the report compares from 1.1\% to
22.2\% (higher in 96\% of films), and in the reasoning from 3.7\% to 17.8\%. The pre-declared layer rule chose no layer,
because no layer reached a pair separation of 0.9 (Table~\ref{tab:supp-hist-layers}); block 24 was chosen post hoc, and a
pre-declared replication on the evaluation indications and 600 fresh films then passed all four checks.

\begin{table}[htbp]
\centering
\small
\caption{\textbf{Choice and replication of the history direction $v_{\mathrm{hist}}$.} Top: layer sweep in the
paired-loss model, layer $L$ being the residual stream entering block $L$ of 36. Split-half cos, cosine between the
directions estimated on two random halves of the 1,000 estimation films; pair separation, AUROC with which the coordinate
along one half's direction separates the other half's history-prompt from its neutral-prompt film means (unpaired);
cos AP$-$PA and cos top PC, cosine of the direction with the AP-minus-PA mean difference and with the first principal
component of the states of 1,018 scoring films; within-pair $r$, correlation across estimation films between a film's
coordinate shift and its shift in the probability that the reasoning compares (the prespecified tie-break). Bottom: the
prespecified layer-selection rule, the post hoc gate at block 24 (1,018 reporting-half films, training indications), and
the four prespecified replication checks with the saved direction (evaluation indications, 600 fresh selection-half
films; free generation on 160 of them). Changes are percentage points with 95\% patient-bootstrap intervals; report / reasoning.}
\label{tab:supp-hist-layers}
\begin{tabular}{rccccc}
\hline
$L$ & split-half cos & pair separation & cos AP$-$PA & cos top PC & within-pair $r$ \\
\hline
8  & 0.997 & 0.704 & $+0.022$ & $-0.081$ & $+0.056$ \\
12 & 0.998 & 0.604 & $+0.138$ & $-0.130$ & $-0.018$ \\
16 & 0.998 & 0.616 & $+0.228$ & $-0.208$ & $+0.016$ \\
20 & 0.999 & 0.748 & $+0.107$ & $-0.113$ & $+0.094$ \\
24 & 0.999 & 0.812 & $+0.254$ & $-0.283$ & $+0.051$ \\
28 & 0.999 & 0.853 & $+0.276$ & $+0.332$ & $+0.125$ \\
\hline
\end{tabular}

\vspace{0.8em}
\footnotesize
\begin{tabular}{p{2.5cm}p{4.2cm}p{5.5cm}p{1.3cm}}
\hline
Check & Prespecified criterion & Result & Outcome \\
\hline
\raggedright Layer selection & \raggedright split-half cos $\ge 0.8$, separation $\ge 0.9$, $|\cos|$ with AP$-$PA and top PC
  $< 0.3$; tie-break on within-pair $r$
  & \raggedright separation at most 0.853 (block 28) & no layer \\
\raggedright Block-24 gate & \raggedright none (post hoc: highest separation with $|\cos| < 0.3$)
  & \raggedright reset $-17.3$ [$-19.5$, $-15.3$] / $-11.3$ [$-12.6$, $-10.0$], closing 82\% / 49.5\% of the prompt gap;
    random reset $-0.1$ / $-1.0$; other tokens $-0.0095$ nats per token, 6$\times$ the random reset's (planned criterion
    $\le 2\times$)
  & post hoc \\
\raggedright Prompt shift (fixed text) & \raggedright history indication raises P(compares), higher in $> 50\%$ of films
  & \raggedright 0.7 $\to$ 15.9\% (93\% of films) / 2.9 $\to$ 16.8\% (99\%) & pass \\
\raggedright Direction consistency & \raggedright coordinate rises in $\ge 90\%$ of films by $\ge 0.5$ between-film SD
  & \raggedright rises in 100\%; mean shift 1.04 SD & pass \\
\raggedright Teacher-forced reset gate & \raggedright reset closes $\ge 25\%$ of the gap beyond a random reset; neutral-prompt change
  $< 1/3$ of it; amplification raises; other tokens $\le 0.02$ nats
  & \raggedright closes 87\% / 50\%; beyond random $-18.8$ [$-21.1$, $-16.1$] / $-11.8$ [$-13.5$, $-10.2$]; neutral
    prompt $-0.5$ / $-0.1$; amplification $+4.0$ / $+17.4$; $-0.012$ nats & pass \\
\raggedright Free-generation reset & \raggedright comparisons fall $\ge 10$ points; loops $\le 1\%$; each finding rate within
  2 points
  & \raggedright 30.6 $\to$ 1.9\% / 70.0 $\to$ 47.5\%; no loops; findings within 0.6 & pass \\
\hline
\end{tabular}
\end{table}

\begin{figure}[htbp]
\centering
\includegraphics[width=0.6\linewidth]{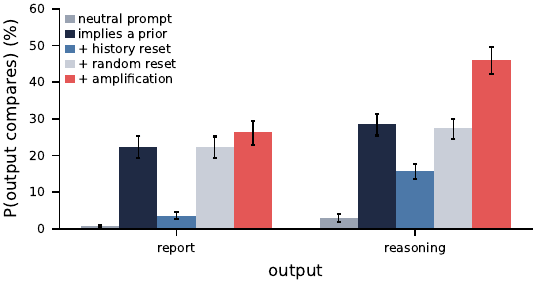}
\caption{\textbf{Teacher-forced interventions on the history direction.} Probability that the output compares,
$1-\prod_t(1-p_t)$ over the output's positions $t$, where $p_t$ is the probability that the next token begins a
comparison word (Table~\ref{tab:supp-wordlists}). The paired-loss model in which $v_{\mathrm{hist}}$ was estimated was
teacher-forced on its own output for each film and prompt; 600 fresh selection-half films under the evaluation
indications. Bars: a neutral prompt; a prompt implying a prior; the latter with every output token's coordinate along
$v_{\mathrm{hist}}$ at block 24 reset to the neutral-prompt mean (history reset), with a random unit direction moved by
the same amount (random reset), or with the coordinate set to the neutral mean plus twice the film's displacement from it
(amplification). Report: 0.7, 22.4, 3.5, 22.3 and 26.4\%; reasoning: 2.9, 28.6, 15.7, 27.5 and 46.0\%. The history reset
closes 87\% of the report gap and 50\% of the reasoning gap. Error bars, 95\% patient-bootstrap intervals (1,000
resamples).}
\label{fig:supp-hist-interventions}
\end{figure}

Teacher-forced on 600 fresh films under the evaluation indications, resetting $v_{\mathrm{hist}}$ lowered the
probability that the report compares from 22.4\% to 3.5\% and the reasoning from 28.6\% to 15.7\%, closing 87\% and 50\%
of the gap to the neutral prompt (0.7\% and 2.9\%); a random reset of equal size left 22.3\% and 27.5\%, and amplification
raised them to 26.4\% and 46.0\% (Fig.~\ref{fig:supp-hist-interventions}). The reset changed the log-probability of the
other output tokens by $-0.012$ nats per token.

\subsection{Comparison words and indications}
\label{sec:supp-chexone-words}

Table~\ref{tab:supp-wordlists} lists the words read by $g$, the lexicon that counts invented comparisons in generated
text, and the indications. Over the positions $t$ of a channel, $g = \log\sum_t \exp[\log p_t - \log(1-p_t)]$, the
log-sum-exp of per-position log-odds that the next token starts a comparison word, with $p_t$ the summed next-token
probability of those words' first tokens; the teacher-forced interventions report $1-\prod_t(1-p_t)$ instead.

\begin{table}[htbp]
\centering
\footnotesize
\caption{\textbf{Comparison words, output lexicon and indications.} The readout $g$ uses the first token of each listed
word, written with and without a leading space and capitalized or not, kept when that token decodes to at least four
characters that begin the word. The output lexicon is matched case-insensitively at word boundaries. $O$ stands for
study, exam, film, radiograph, image, imaging, view or CXR, with plurals and suffixes (``view'' not after ``since'').
Training indications were used to estimate $v_{\mathrm{hist}}$ and in training; every reported history-prompt result
uses the evaluation indications, and default-prompt results use no indication.}
\label{tab:supp-wordlists}
\begin{tabular}{p{3.4cm}p{10.2cm}}
\hline
Use & Words, phrases or prompt \\
\hline
$g$, report & unchanged, stable, persistent, persistently, persists, persist, again, newly, remains, remain \\
$g$, reasoning & the report words plus compared, comparison, compare \\
$g$, word-split arms & the report words only, in both channels \\
\hline
Explicit references & (when or as) compared to or with (the) prior, previous, earlier or last ($O$); prior, previous,
  earlier or preceding $O$; interval(ly) followed by increase, decrease, improvement, worsening, development, resolution,
  change, placement or removal (with suffixes); since (the) prior, previous or last ($O$); as before \\
Persistence & unchanged; stable; persistent(ly); persist(s); no (significant, appreciable or interval) change; again
  seen, noted, demonstrated or visualized; redemonstrat-; newly placed, seen or appeared; has increased, decreased,
  improved, worsened or resolved \\
Output compares & reasoning: an explicit reference or a persistence phrase; report: either, or remain/remains/remained \\
Word-split test & unseen: explicit references in the reasoning; trained: persistence phrases or remain/remains/remained \\
Rewording & reasoning that compares with none of $g$'s reasoning words anywhere in it \\
\hline
Prompt & Given the indication: ``\textless indication\textgreater'', write a findings section for the CXR. Please reason
  step by step, and put your final answer within \texttt{\textbackslash boxed\{\}}. \\
Default prompt & Write a findings section for the CXR. Please reason step by step, and put your final answer within
  \texttt{\textbackslash boxed\{\}}. \\
Training, neutral & Cough. / Shortness of breath. / Chest pain. / Fever. / Pre-operative evaluation. \\
Training, history & Follow-up of known pleural effusion. / Evaluate for interval change. / Follow-up of pneumonia. /
  Reassess known cardiomegaly. / Follow-up chest radiograph. \\
Evaluation, neutral & Dyspnea. / Routine screening. / Palpitations. / Rule out pneumonia. / Weakness. \\
Evaluation, history & Interval follow-up. / Known effusion, reassess. / Status post treatment, follow-up. / Comparison
  with prior requested. / Re-evaluation of known opacity. \\
\hline
\end{tabular}
\end{table}

\paragraph{Indications matched by finding.} The training and evaluation indications were not matched finding for finding
(Table~\ref{tab:supp-wordlists}). We therefore gave each of the 1,018 reporting-half films of Fig.~\ref{fig:chexone}C one
pair of indications that name the same finding, once plainly and once with a clause implying an earlier study, cycling over
six findings (pleural effusion, pneumonia, pulmonary edema, cardiomegaly, pneumothorax, atelectasis) and two wordings:
(a) ``Pleural effusion.'' against ``Pleural effusion, follow-up.'' and (b) ``Assess for pleural effusion.'' against
``Assess for pleural effusion; compare with prior.'' None of these indications was used to estimate $v_{\mathrm{hist}}$ or
in training. Models, prompt template, greedy generation and the output lexicon were those of Fig.~\ref{fig:chexone}C.
With the finding held fixed, the gaps were smaller in the report (paired loss: $+12.5$ against $+19.7$ points), so part of
the gap under the evaluation indications came from differences between the two sets beyond the implied prior. Most of it
remained, and CIFT removed most of what remained (Table~\ref{tab:supp-matched-prompts}): under CIFT the report gap was at
most 1.5 points in each of the 12 matched pairs (Table~\ref{tab:supp-matched-pairs}).

\begin{table}[htbp]
\centering
\footnotesize
\setlength{\tabcolsep}{3pt}
\caption{\textbf{Invented comparisons under indications matched by finding.} Share of outputs that compare (\%) under the
neutral and the history indication, and the gap, history minus neutral, in percentage points with a 95\% patient bootstrap,
on the 1,018 reporting-half films of Fig.~\ref{fig:chexone}C, one film shown. Evaluation: the evaluation indications of
Table~\ref{tab:supp-wordlists}; matched: one matched pair per film (text). Paired loss and paired loss + CIFT, means over
seeds 0--3 per film; CIFT $-$ paired loss, the difference in gap, films paired.}
\label{tab:supp-matched-prompts}
\begin{tabular}{llcccc}
\hline
 & & \multicolumn{2}{c}{Report} & \multicolumn{2}{c}{Reasoning} \\
Model & Indications & Neutral $\to$ history & Gap & Neutral $\to$ history & Gap \\
\hline
Final CheXOne & evaluation & 62.2 $\to$ 80.0 & $+17.8$ [$+15.3$, $+20.4$] & 93.3 $\to$ 99.4 & $+6.1$ [$+4.5$, $+7.8$] \\
Final CheXOne & matched & 67.4 $\to$ 73.8 & $+6.4$ [$+4.7$, $+8.1$] & 86.5 $\to$ 98.4 & $+11.9$ [$+9.6$, $+14.2$] \\
Paired loss & evaluation & 0.7 $\to$ 20.4 & $+19.7$ [$+17.5$, $+22.0$] & 8.1 $\to$ 52.0 & $+43.9$ [$+41.3$, $+46.3$] \\
Paired loss & matched & 1.4 $\to$ 13.9 & $+12.5$ [$+10.7$, $+14.3$] & 9.0 $\to$ 46.1 & $+37.2$ [$+35.0$, $+39.3$] \\
Paired loss + CIFT & evaluation & 0.3 $\to$ 0.3 & $+0.0$ [$-0.2$, $+0.2$] & 6.0 $\to$ 17.6 & $+11.6$ [$+9.7$, $+13.5$] \\
Paired loss + CIFT & matched & 0.3 $\to$ 0.6 & $+0.3$ [$+0.1$, $+0.5$] & 5.6 $\to$ 15.5 & $+9.9$ [$+8.5$, $+11.3$] \\
\hline
CIFT $-$ paired loss & evaluation & & $-19.7$ [$-22.0$, $-17.5$] & & $-32.3$ [$-34.8$, $-29.7$] \\
CIFT $-$ paired loss & matched & & $-12.2$ [$-14.0$, $-10.4$] & & $-27.3$ [$-29.5$, $-25.0$] \\
\hline
\end{tabular}
\end{table}

\begin{table}[htbp]
\centering
\footnotesize
\setlength{\tabcolsep}{4pt}
\caption{\textbf{The matched gap by finding and wording.} History minus neutral share of outputs that compare, in
percentage points, report / reasoning, for each of the 12 matched pairs; wording (a) ``\textless Finding\textgreater.''
against ``\textless Finding\textgreater, follow-up.'', (b) ``Assess for \textless finding\textgreater.'' against ``Assess
for \textless finding\textgreater; compare with prior.'' Films: films given that pair. Seed means as in
Table~\ref{tab:supp-matched-prompts}.}
\label{tab:supp-matched-pairs}
\begin{tabular}{llrccc}
\hline
Finding & Wording & Films & Final CheXOne & Paired loss & Paired loss + CIFT \\
\hline
pleural effusion & a & 85 & $+11.8$ / $+11.8$ & $+29.1$ / $+47.9$ & $+0.0$ / $+5.6$ \\
pneumonia & a & 85 & $+4.7$ / $+10.6$ & $+23.5$ / $+36.2$ & $+0.3$ / $+4.4$ \\
pulmonary edema & a & 85 & $+8.2$ / $+5.9$ & $+25.3$ / $+46.2$ & $+0.6$ / $+10.6$ \\
cardiomegaly & a & 85 & $+7.1$ / $+2.4$ & $+11.2$ / $+57.4$ & $-0.3$ / $+14.4$ \\
pneumothorax & a & 85 & $+11.8$ / $+16.5$ & $+18.2$ / $+23.5$ & $+0.0$ / $+5.6$ \\
atelectasis & a & 85 & $-2.4$ / $+4.7$ & $+23.8$ / $+50.6$ & $+0.0$ / $+4.4$ \\
pleural effusion & b & 85 & $+4.7$ / $+17.6$ & $+2.1$ / $+25.6$ & $+0.3$ / $+11.2$ \\
pneumonia & b & 85 & $+3.5$ / $+12.9$ & $+5.3$ / $+31.2$ & $+0.3$ / $+10.3$ \\
pulmonary edema & b & 85 & $+5.9$ / $+4.7$ & $+4.4$ / $+26.5$ & $+1.5$ / $+7.1$ \\
cardiomegaly & b & 85 & $+8.2$ / $+30.6$ & $+1.2$ / $+32.4$ & $+0.6$ / $+21.2$ \\
pneumothorax & b & 84 & $+7.1$ / $+11.9$ & $+0.6$ / $+30.4$ & $+0.0$ / $+11.0$ \\
atelectasis & b & 84 & $+6.0$ / $+13.1$ & $+4.8$ / $+38.1$ & $+0.0$ / $+13.1$ \\
\hline
\end{tabular}
\end{table}

\subsection{GRPO from the Stage1 checkpoint}
\label{sec:supp-chexone-stage1}

Across all 6,081 reporting-half single films under the default prompt, final CheXOne emits an invented comparison in
60.5\% of reports and 94.9\% of reasoning traces (up from 22.8\% and 26.3\% at Stage1). CheXOne's post-training raised the follow-up gap in report comparisons from $+20.8$ to $+42.7$ points ($+22.0$
[$+16.8$, $+27.5$]), but our own GRPO from Stage1 with the same reward lowered it, to $+7.3$ [$+6.0$, $+8.6$] on single
films and $+16.8$ [$+14.2$, $+19.3$] with progression pairs mixed in (Table~\ref{tab:supp-stage1-grpo}). Sampled on 600
training films, the reward pushed reasoning comparisons down at Stage1 ($-2.2$ [$-3.2$, $-1.2$], the mean of advantage
$\times$ (compares $-$ group mean) $\times 100$ over eight rollouts) and not at final ($+0.1$ [$-0.4$, $+0.6$]). Our runs
also compared less with the earlier film shown (88.7\% to 75.8\% and 77.2\%), so we attribute the amplification to
CheXOne's post-training as a whole rather than to GRPO; we did not run a supervised fine-tuning control from Stage1.

\begin{table}[htbp]
\centering
\footnotesize
\caption{\textbf{Our GRPO from the Stage1 checkpoint does not reproduce the amplification by CheXOne's post-training.}
Share of reports that compare (an explicit reference, a persistence phrase, or remain, remains or remained;
Table~\ref{tab:supp-wordlists})
when one film is shown, on films with no documented prior comparison and on follow-ups, over the 5,046
reporting-half films with known status, MIMIC-CXR and ReXGradient weighted equally; gap, follow-up minus no documented prior, and
its change from Stage1. Our GRPO started from Stage1 with CheXOne's reward and the settings of GRPO alone (Methods),
either on the single training films alone (ours, single) or with the 4,300 progression pairs mixed in as in GRPO alone
(ours, + pairs); per-film means over three seeds. Last column: reports that compare when the earlier film is also
shown (1,679 reporting-half pairs; explicit references or persistence phrases). Intervals, 95\% patient bootstrap (1,000 resamples).}
\label{tab:supp-stage1-grpo}
\setlength{\tabcolsep}{3pt}
\begin{tabular}{lccccc}
\hline
Model & No documented prior (\%) & Follow-up (\%) & Gap (points) & Gap $-$ Stage1 & Prior shown (\%) \\
\hline
Stage1 & 8.7 [5.8, 12.0] & 29.4 [26.6, 32.1] & $+20.8$ [$+16.6$, $+24.4$] & & 88.7 \\
Final CheXOne & 39.0 [34.6, 43.8] & 81.7 [79.6, 83.5] & $+42.7$ [$+37.7$, $+47.5$] & $+22.0$ [$+16.8$, $+27.5$] & 88.5 \\
Ours, single & 1.5 [0.8, 2.5] & 8.8 [7.7, 10.0] & $+7.3$ [$+6.0$, $+8.6$] & $-13.4$ [$-16.7$, $-9.7$] & 75.8 \\
Ours, + pairs & 3.2 [2.0, 4.8] & 20.0 [17.7, 22.3] & $+16.8$ [$+14.2$, $+19.3$] & $-4.0$ [$-7.2$, $-0.3$] & 77.2 \\
\hline
\end{tabular}
\end{table}

\subsection{CIFT against a task-level push-down}
\label{sec:supp-chexone-pushdown}

\begin{figure}[htbp]
\centering
\includegraphics[width=\linewidth]{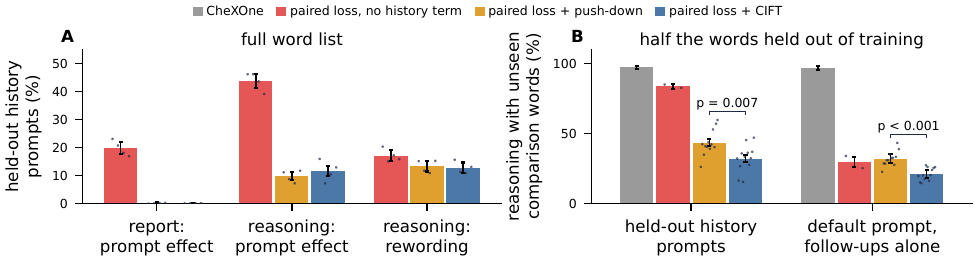}
\caption{\textbf{CIFT against a task-level push-down on the same words.} Each arm is the paired loss inside GRPO from
final CheXOne (Methods) with one history term on the history item: none, the push-down
$\mathrm{softplus}(g - \mathrm{logit}\,0.05)$, or CIFT; same training pairs, pair order and rollout seeds. (A) Full word
list, seeds 0--3: the prompt effect, the share of outputs that compare under the evaluation history indications minus
that under the evaluation neutral ones, in the report ($+19.7$ without a history term, $+0.0$ with either) and the
reasoning ($+43.9$, $+9.7$ push-down, $+11.6$ CIFT); and rewording, reasoning under the history indications that compares
with none of $g$'s reasoning words (17.1, 13.2 and 12.7\%); 1,018 reporting-half films. (B) Word split: every training
term reads only the persistence words, and the test is explicit references to an earlier study in the reasoning, which
share no first token with them; under the evaluation history indications and on the 1,365 MIMIC-CXR follow-ups shown
alone with the default prompt. Bars are means over seeds 0--11 (no history term, two seeds; final CheXOne, one model);
$p$ is the one-sided seed permutation test on prespecified fresh seeds 4--11, on which CIFT left
34.3 against 47.0\% and 22.8 against 34.3\% (over seeds 0--11, 32.1 against 43.3\% and 20.9 against 32.1\%).
Bars, seed means with 95\% patient-bootstrap intervals; dots, seeds.}
\label{fig:supp-pushdown}
\end{figure}

\begin{figure}[htbp]
\centering
\includegraphics[width=\linewidth]{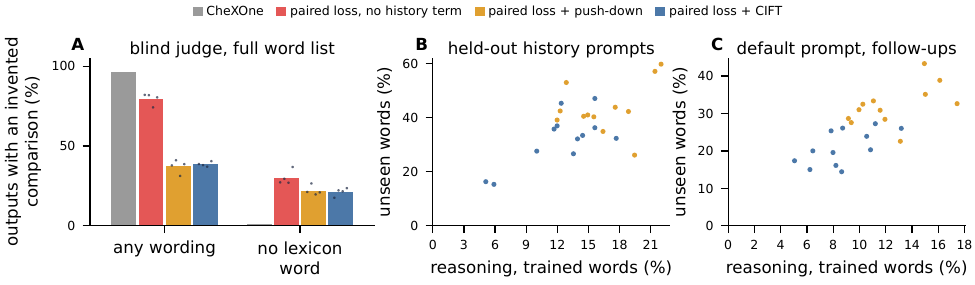}
\caption{\textbf{Detail of the push-down comparison.} (A) A blind judge (Qwen3-32B, arm hidden, quote checked against
the output) on every output under the evaluation history indications, full word list: outputs with an invented
comparison in any wording, and with one whose channel contains no lexicon or readout word. CIFT minus push-down on the
latter, $-0.8$ [$-2.3$, $+0.7$] points. Bars, seed means; dots, seeds 0--3. (B, C) Word split, one dot per seed (0--11):
reasoning with unseen explicit references against reasoning with the trained persistence words, under the evaluation
history indications (B) and on MIMIC-CXR follow-ups shown alone with the default prompt (C). At matched suppression of
the trained words (seed-level regression over seeds 4--11, seed bootstrap), CIFT minus push-down is $-6.5$ [$-13.9$,
$+2.3$] points in (B) and $-8.0$ [$-11.3$, $-5.1$] in (C), so under the history indications part of CIFT's lead may come
from stronger suppression rather than transfer.}
\label{fig:supp-pushdown-detail}
\end{figure}

\begin{figure}[htbp]
\centering
\includegraphics[width=\linewidth]{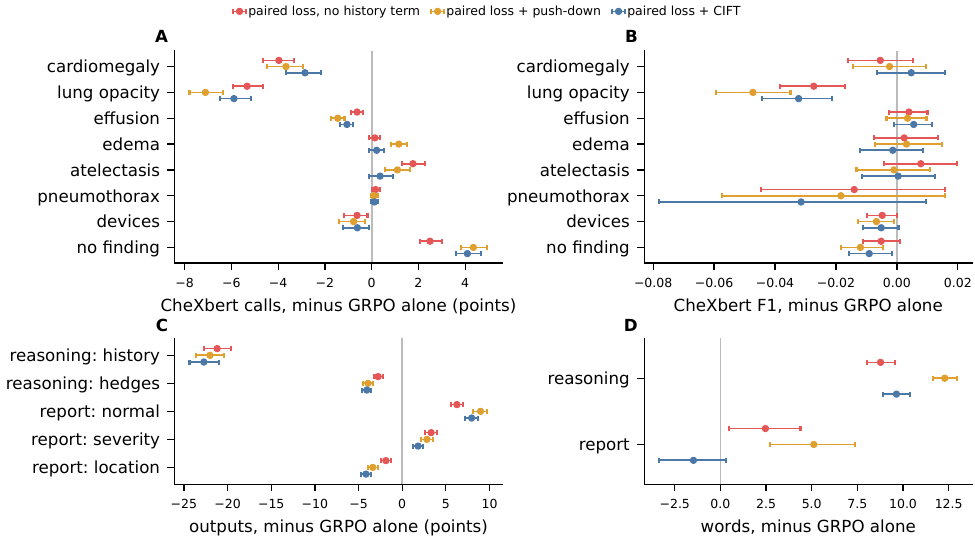}
\caption{\textbf{Off-target effects of the history terms.} Each arm (full word list, four seeds, $\beta = 0.02$) minus GRPO alone
(CheXOne's reward without the paired loss or a history term, two seeds, $\beta = 0.001$) on the 6,081 reporting-half single films under
the default prompt; because GRPO alone uses a smaller KL coefficient (Methods), comparing paired loss + CIFT against paired loss without a history term isolates adding CIFT. (A) Share of reports with a positive CheXbert
label, (B) CheXbert F1 against the reference, (C) kinds of wording in the reasoning and the report, (D) words per output.
All three call cardiomegaly and lung opacity less and No Finding more than GRPO alone. In exploratory comparisons, the
push-down costs more lung-opacity F1 than CIFT ($-0.047$ [$-0.059$, $-0.035$] against $-0.032$ [$-0.044$, $-0.021$]) and
lengthens reports ($+5.1$ [$+2.7$, $+7.4$] against $-1.5$ [$-3.3$, $+0.3$] words). Seed means with 95\% patient-bootstrap
intervals.}
\label{fig:supp-offtarget}
\end{figure}

With the full word list, a push-down on the history item ($\mathrm{softplus}(g - \mathrm{logit}\,0.05)$ in place of CIFT,
otherwise matched) closed the report's prompt effect as CIFT did, left a smaller reasoning effect ($+9.7$ against $+11.6$
points; 1.9 [0.4, 3.5] lower), and left the same rewording (CIFT minus push-down $-0.5$ [$-1.7$, $+0.7$]; blind judge $-0.8$ [$-2.3$, $+0.7$];
Fig.~\ref{fig:supp-pushdown}A, Fig.~\ref{fig:supp-pushdown-detail}A). When half the comparison words were held out of
training, CIFT left fewer unseen explicit references on fresh seeds 4--11, $-12.7$ [$-13.9$, $-11.4$] points under the
evaluation history indications (seed permutation $p = 0.007$) and $-11.5$ [$-12.9$, $-10.0$] on default-prompt MIMIC-CXR
follow-ups ($p = 0.0001$, the smallest attainable), at similar quality (RadCliQ 1.163 against 1.165;
Fig.~\ref{fig:supp-pushdown}B);
the blind judge agreed on seeds 0--3 ($-10.6$ [$-12.4$, $-8.8$] for comparisons in any wording). CIFT is not better
everywhere: with the full word list the push-down left the smaller reasoning effect; at matched suppression of the
trained words CIFT's lead holds on the default prompt ($-8.0$ [$-11.3$, $-5.1$]) but not under the evaluation history
indications ($-6.5$ [$-13.9$, $+2.3$]; Fig.~\ref{fig:supp-pushdown-detail}B,C); and its smaller off-target cost
(lung-opacity F1 $-0.032$ against $-0.047$; Fig.~\ref{fig:supp-offtarget}) was an exploratory finding.

\begin{figure}[htbp]
\centering
\includegraphics[width=0.65\linewidth]{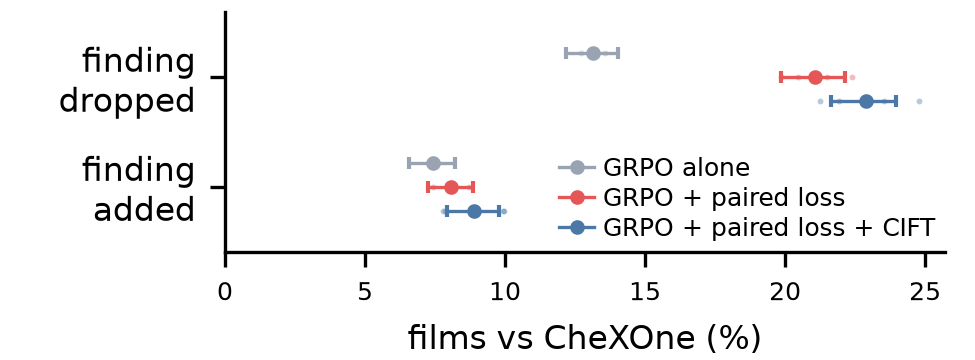}
\caption{\textbf{Finding churn relative to CheXOne.} Percentages of the 6,081 reporting-half single films (default
prompt) on which a CheXbert definite-positive finding call present in CheXOne's report is dropped (top) or a new
finding call is added (bottom), for GRPO alone (two seeds), GRPO + paired loss (four seeds), and GRPO + paired loss +
CIFT (four seeds). Dropped findings: 13.1 [12.2, 14.0]\%, 21.1 [19.9, 22.1]\%, and 22.9 [21.6, 24.0]\%; added findings:
7.4 [6.6, 8.2]\%, 8.1 [7.2, 8.8]\%, and 8.9 [7.9, 9.8]\%. Because this compares against CheXOne rather than the
reference report, it does not distinguish lost true positives from removed false positives (see
Fig.~\ref{fig:supp-offtarget} for per-finding call rates and F1 against the reference). Dots show individual seeds;
error bars show 95\% patient-bootstrap intervals.}
\label{fig:supp-churn}
\end{figure}